\documentclass{article}
\usepackage{iclr2027_conference,times}

\usepackage{amsmath,amsfonts,bm}

\def\eqref#1{equation~\ref{#1}}

\def\1{\bm{1}}

\DeclareMathAlphabet{\mathsfit}{\encodingdefault}{\sfdefault}{m}{sl}
\SetMathAlphabet{\mathsfit}{bold}{\encodingdefault}{\sfdefault}{bx}{n}

\newcommand{\E}{\mathbb{E}}

\newcommand{\R}{\mathbb{R}}

\DeclareMathOperator*{\argmin}{arg\,min}

\usepackage{hyperref}
\usepackage{url}
\usepackage{amsmath,amssymb,amsthm}
\usepackage{booktabs}
\usepackage{graphicx}
\usepackage{multirow}
\usepackage[table]{xcolor}
\usepackage{natbib}
\usepackage{algorithm}
\usepackage{algorithmic}

\theoremstyle{plain}
\newtheorem{theorem}{Theorem}[section]
\newtheorem{proposition}[theorem]{Proposition}
\newtheorem{lemma}[theorem]{Lemma}
\newtheorem{corollary}[theorem]{Corollary}

\theoremstyle{definition}

\newtheorem{example}[theorem]{Example}

\theoremstyle{remark}

\newcommand{\Let}{\triangleq}
\newcommand{\tr}{\operatorname{tr}}

\title{SIEVE: Estimate-Aware Clustering in the Query-Induced Space for Sparse Attention}

\author{Bao Nguyen$^{1}$, Dimitris Tsaras$^{2,3}$, Hieu Trung Nguyen$^{1}$, Ruifeng She$^{4}$, \\
\textbf{Xiaojin Fu$^{2}$, Mingxuan Yuan$^{2}$} \\
$^{1}$The Chinese University of Hong Kong \quad $^{2}$Huawei Leibniz Research Center \\
$^{3}$Hong Kong University of Science and Technology \\
$^{4}$University of Illinois Urbana-Champaign \\
\texttt{\{nbnguyen,thnguyen\}@se.cuhk.edu.hk}, \\
\texttt{dimitris.tsaras@gmail.com}, \texttt{rshe2@illinois.edu}, \\
\texttt{fuxiaojin32@hotmail.com}, \texttt{yuan.mingxuan@huawei.com}
}

\iclrfinalcopy
\begin{document}

\maketitle

\begin{abstract}
Sparse attention uses only a small part of the KV cache at each decoding step, while cluster-based indices rank and estimate groups of keys through their centroids. Existing methods cluster keys by angular similarity, even though attention depends on the inner products between keys and decoding queries. Keys that are close in angle can therefore induce very different logits, causing important keys to be diluted in both retrieval and estimation. We introduce SIEVE, which clusters keys in the score space induced by the query distribution. Its objective minimizes residual logit error under a robust query-induced metric and places additional weight on keys that are likely to become important retrieval targets. We show that this objective controls the errors of the attention estimate and the probability that important keys are not retrieved. On long-context benchmarks, SIEVE outperforms training-free sparse-attention baselines at equal budget and remains close to full attention while using only a small fraction of the KV cache. On long-reasoning benchmarks, it shows no significant difference from full attention in mean accuracy and retains more multi-sample coverage than the sparse baselines. Code is available at \url{https://github.com/nguyenngocbaocmt02/SIEVE}.
\end{abstract}

\section{Introduction}
\label{sec:intro}

Large language models now read and reason over contexts of hundreds of thousands of tokens~\citep{liu2024lost}. To avoid recomputing the past, a Transformer stores each processed token's key and value in memory~\citep{vaswani2017attention}. This Key--Value (KV) cache grows with the context, and every decoding step reads all of it, so at long context it dominates inference memory and latency~\citep{tang2024quest}. Once the cache exceeds accelerator memory, it must be offloaded to CPU memory, whose link to the accelerator has a bandwidth about $60$ times lower than that of accelerator memory~\citep{chen2025retroinfer}.

Sparse attention makes offloading practical. For a given query, a small subset of tokens dominates the attention output~\citep{zhang2023h2o,tang2024quest}, so each decoding step can load only this subset and attend to it exactly~\citep{sun2024shadowkv,liu2025clusterkv,chen2025retroinfer}. This turns decoding into a search problem: finding the tokens with the largest logits without scoring the whole cache. Cluster-based indices answer it with a partition of the keys~\citep{liu2025clusterkv,chen2025retroinfer}. The clusters are ranked by the logits of their centroids, and the top ones are loaded. RetroInfer further estimates the attention of the next clusters from their centroids and sizes, without loading them~\citep{chen2025retroinfer}. The centroid thus stands in for every key of its cluster, both in the ranking and in the estimate.

Existing indices build this partition from the angular distance between keys, a choice inherited from vector search that ignores the queries reading the index. The index must preserve the logit each query assigns to each key, and the angle between two keys says little about it. The angular distance discards the norm of the keys, to which the logit is linear, and weighs all directions equally. The queries of a head, in contrast, place most of their energy on a few directions: the mean query direction alone carries about $64\%$ of it. We show in Section~\ref{sec:method-limits} that this mismatch dilutes the strongest key of a cluster. The cluster is ranked as if this key had the average logit of the cluster, so it can be excluded in favor of weaker clusters, and the estimate averages the value of this key with those of its neighbors. The fault lies in the geometry of the partition, not in the index.

We therefore introduce SIEVE, short for \mbox{S}parse \mbox{I}ndexing with \mbox{E}stimate-aware \mbox{VE}ctor clustering. SIEVE keeps the index and changes the geometry of its partition: two keys belong together when the queries cannot tell their logits apart. SIEVE clusters the keys under the second moment of the queries, which measures the average squared error of each logit, and guards against the error of estimating this moment by minimizing the worst case over nearby second moments, which admits a closed form. It then reweights the keys that the index must retrieve, along the direction of the queries that attend to them, so that the strongest keys are not diluted. SIEVE operates during index construction, so it adds no cost at decoding time and produces an index that existing retrieval and estimation procedures read as is.

\textbf{Contributions.}
Our contributions are threefold:
\begin{itemize}
    \setlength{\itemsep}{0pt}
    \setlength{\parskip}{0pt}
    \item We identify how angular clustering dilutes dominant keys, impairing both retrieval and attention estimation, and we bound the resulting errors, from the estimate of each cluster and the probability that an important key is not retrieved to the error of the attention output.
    \item We introduce SIEVE, a clustering objective that combines a robust query-induced metric with a target term that protects important keys.
    \item SIEVE achieves the best sparse scores on RULER and LongBench across the evaluated settings, matches full attention on AIME-25 and GPQA Diamond, and retains more of the coverage of long reasoning than the sparse baselines. Ablations confirm the role of each component.
\end{itemize}

This paper unfolds as follows: Section~\ref{sec:related} reviews the related work, and Section~\ref{sec:prelim} describes sparse attention with cluster-based indices. Sections~\ref{sec:method} and~\ref{sec:experiments} present SIEVE and the numerical results.

\section{Related Work} 
\label{sec:related}

\textbf{KV cache compression} bounds the cache by evicting the tokens judged unimportant, using attention sinks and a recent window~\citep{xiao2024efficient}, accumulated or recent attention scores~\citep{zhang2023h2o,liu2023scissorhands,oren2024transformers,li2024snapkv}, budgets allocated across layers and heads~\citep{cai2024pyramidkv,feng2026ada}, the diversity of keys~\citep{park2026keydiff}, a model of future queries~\citep{devoto2025expected}, or the readout leverage that the query distribution induces on each token~\citep{nguyen2026quill}. Eviction is irreversible, whereas the tokens that matter change from one decoding step to the next~\citep{tang2024quest}. Quantization~\citep{liu2024kivi} reduces the size of every token and is orthogonal to our work.

\textbf{KV cache retrieval} keeps the whole cache and selects, at every step, the tokens that the current query needs. Quest~\citep{tang2024quest}, InfLLM~\citep{xiao2024infllm}, and ShadowKV~\citep{sun2024shadowkv} score blocks of consecutive tokens, InfiniGen~\citep{lee2024infinigen} predicts the tokens from the previous layer, MagicPIG~\citep{chen2025magicpig} samples them with locality-sensitive hashing, and PQCache~\citep{zhang2025pqcache} searches them individually with a vector index. Blocks mix important and unimportant tokens in one unit, and token-level search needs one index entry per token. Cluster-based indices group tokens by content instead.

\textbf{Cluster-based indices} are closest to our work. ClusterKV~\citep{liu2025clusterkv} and RetroInfer~\citep{chen2025retroinfer} partition the keys by cosine distance and rank the clusters by their centroid logits, and RetroInfer also estimates the clusters that it does not load. ParisKV~\citep{qi2026pariskv} instead assigns the keys to fixed directions on the unit sphere. All three group keys by direction and ignore the queries. SIEVE derives the partition from the queries, and existing retrieval and estimation procedures read its index as is.

\textbf{Score-aware quantization} for inner product search measures errors in inner products rather than in vectors. ScaNN~\citep{guo2020accelerating} penalizes the error along each datapoint more than the error across it, norm-explicit quantization~\citep{dai2020norm} encodes the norms separately, and query-aware quantization~\citep{zhang2023query} replaces uniform queries by samples of the actual ones. These losses only need to rank the top results, since the other points are discarded. In a cluster-based index, the clusters that are not retrieved still enter the estimate, so our objective penalizes every key, whitens the metric by the queries, and gates its anisotropic term by key's importance.

\section{Preliminaries}
\label{sec:prelim}

\subsection{Full Attention and KV Cache}
\label{sec:prelim-full}

We consider one attention head at a decoding step. Let $k_1, \ldots, k_n \in \R^d$ and $v_1, \ldots, v_n \in \R^{d_v}$ denote the keys and values of the $n$ previous tokens, stored in the key-value (KV) cache, and let $q \in \R^d$ denote the query of the current token, rescaled by $\frac{1}{\sqrt{d}}$ so that $\langle q, k_i \rangle$ is the attention logit of token $i$. The attention output is
\begin{equation} \label{eq:exact-output}
o(q) = \frac{N(q)}{Z(q)}, \qquad N(q) \Let \sum_{i=1}^{n} e^{\langle q, k_i \rangle} v_i, \qquad Z(q) \Let \sum_{i=1}^{n} e^{\langle q, k_i \rangle}.
\end{equation}
Every decoding step reads all $n$ key-value pairs and performs little arithmetic on each, so its latency is bound by memory bandwidth and grows linearly with $n$~\citep{tang2024quest}.

\subsection{Sparse Attention with an Offloaded Cache}
\label{sec:prelim-sparse}

When the cache exceeds accelerator memory, it is offloaded to CPU memory, whose link to the accelerator has about $60$ times less bandwidth than accelerator memory~\citep{chen2025retroinfer}, so the whole cache cannot be transferred at every step. Sparse attention transfers only a small subset: for a given query, few tokens dominate the attention output, and these tokens change from one step to the next~\citep{zhang2023h2o,tang2024quest}, as we also measure in Appendix~\ref{app:sparsity}.

The steady tokens $\mathcal{D} \subseteq \{1, \ldots, n\}$ reside on the accelerator and are attended at every step~\citep{chen2025retroinfer}. They comprise $n_{\mathrm{sink}}$ initial tokens known as attention sinks~\citep{xiao2024efficient}, a window of $n_{\mathrm{win}}$ recent tokens, and the pending tokens $\mathcal{P}$, generated during decoding and not yet indexed. The other tokens form the indexed region $\mathcal{X} = \{1, \ldots, n\} \setminus \mathcal{D}$ in CPU memory. At each step, a set $\mathcal{S}(q) \subseteq \mathcal{X}$ of at most $B$ tokens is loaded to the accelerator, where $B$ is the retrieval budget, and attention is computed exactly over $\mathcal{D} \cup \mathcal{S}(q)$. Scoring every token of $\mathcal{X}$ would cost as much as full attention, so $\mathcal{S}(q)$ is selected from a compact summary of $\mathcal{X}$ kept on the accelerator, which we call the \emph{index}~\citep{liu2025clusterkv}. The index is built after prefill and extended during decoding, so that it also serves long generations: the generated tokens that leave the recent window join $\mathcal{P}$, and every $n_{\mathrm{flush}}$ generated tokens, $\mathcal{P}$ is indexed and appended to $\mathcal{X}$. Figure~\ref{fig:system}a shows this layout.

\subsection{Cluster-Based Indices}
\label{sec:prelim-cluster}

A cluster-based index partitions $\mathcal{X}$ into clusters $C_1, \ldots, C_m$ by $k$-means under the cosine distance~\citep{liu2025clusterkv,chen2025retroinfer}, which ClusterKV prefers because outlier channels of large magnitude make Euclidean distances unstable~\citep{liu2025clusterkv}. RetroInfer runs spherical $k$-means on centered keys within segments of the context~\citep{chen2025retroinfer}. Each cluster $C_j$ of size $n_j$ is represented by the mean of its keys, $c_j = \frac{1}{n_j} \sum_{i \in C_j} k_i$, and its tokens are stored contiguously in CPU memory. At each step, the clusters are ranked by their centroid logits $\langle q, c_j \rangle$ and loaded in this order until $B$ tokens are reached, which gives $\mathcal{S}(q)$. At every flush, the pending tokens are clustered as a new segment.

\begin{figure}[t]
\centering
\begin{minipage}[b]{0.38\linewidth}
\centering
\includegraphics[width=\linewidth]{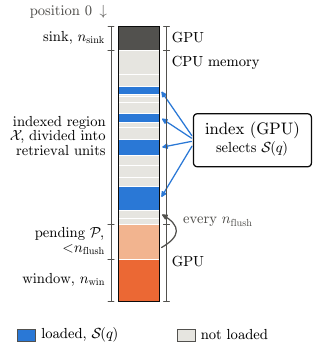}\\[-2pt]
{\small (a)}
\end{minipage}\hfill
\begin{minipage}[b]{0.58\linewidth}
\centering
\includegraphics[width=\linewidth]{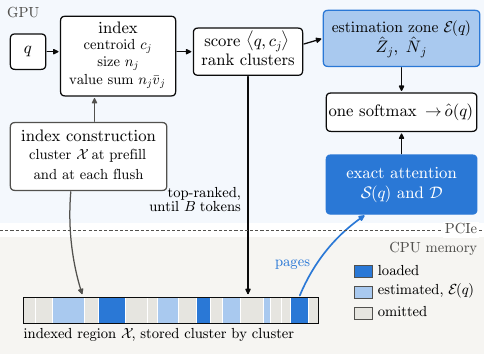}\\[-2pt]
{\small (b)}
\end{minipage}
\caption{Sparse attention with an offloaded cache. (a) Layout of the KV cache at one decoding step. The sink, the pending tokens $\mathcal{P}$ and the recent window form the steady tokens $\mathcal{D}$, which reside on the accelerator and are attended exactly, while the indexed region $\mathcal{X}$ resides in CPU memory and is divided into retrieval units. Every $n_{\mathrm{flush}}$ generated tokens, the pending tokens are indexed and appended to $\mathcal{X}$. (b) One decoding step with a cluster-based index. The query scores the clusters by their centroid logits, the top-ranked clusters are loaded until $B$ tokens are reached and attended exactly with $\mathcal{D}$, and the clusters ranked next form the estimation zone $\mathcal{E}(q)$, which contributes through the centroids, sizes, and value sums. The two parts are combined in one softmax, as in~\eqref{eq:sparse-output}.}
\label{fig:system}
\end{figure}

RetroInfer also estimates the clusters ranked next, which form the estimation zone $\mathcal{E}(q)$, without loading them~\citep{chen2025retroinfer}. Its index keeps on the accelerator the centroid, the size, and the value sum $n_j \bar{v}_j$ of every cluster, where $\bar{v}_j = \frac{1}{n_j} \sum_{i \in C_j} v_i$, and it estimates the contribution of $C_j$ to the denominator and the numerator by $\hat{Z}_j = n_j e^{\langle q, c_j \rangle}$ and $\hat{N}_j = \hat{Z}_j \bar{v}_j$. The clusters ranked below $\mathcal{E}(q)$ are omitted. Since $c_j$ is the mean of the keys, Jensen's inequality gives $\hat{Z}_j \le \sum_{i \in C_j} e^{\langle q, k_i \rangle}$, so the estimate never overestimates the mass of a cluster. The exact and estimated terms are combined in one softmax as shown in Figure~\ref{fig:system}b and the equation
\begin{equation} \label{eq:sparse-output}
\hat{o}(q) = \frac{\sum_{i \in \mathcal{D} \cup \mathcal{S}(q)} e^{\langle q, k_i \rangle} v_i + \sum_{j \in \mathcal{E}(q)} \hat{N}_j}{\sum_{i \in \mathcal{D} \cup \mathcal{S}(q)} e^{\langle q, k_i \rangle} + \sum_{j \in \mathcal{E}(q)} \hat{Z}_j}.
\end{equation}

\section{Methodology}
\label{sec:method}
 
Section~\ref{sec:method-limits} identifies three limitations of the angular clustering in the indices of Section~\ref{sec:prelim-cluster}. Section~\ref{sec:method-metric} replaces the angular distance by a robust metric in logit space. Section~\ref{sec:method-weight} reweights this metric toward the keys that the index must retrieve and derives the matching centroid update.
 
\subsection{Limitations of Angular Clustering}
\label{sec:method-limits}

The index replaces the logit $\langle q, k_i \rangle$ of every key $k_i \in C_j$ by the centroid logit $\langle q, c_j \rangle$, both to rank the clusters and to estimate them. We call the difference $x_i(q) \Let \langle q, k_i - c_j \rangle$ the \emph{residual logit} of $k_i$. Since $c_j$ is the mean of the keys, the centroid logit is the average logit of the cluster, and $x_i(q)$ is the excess of the logit of $k_i$ over this average. The replacement therefore divides the weight $e^{\langle q, k_i \rangle}$ of $k_i$ by $e^{x_i(q)}$, an effect we call \emph{dilution}, which is largest for the strongest key of a cluster. Angular clustering does not keep the residual logits small: it controls the angle between the keys, whereas $x_i(q)$ depends on the difference $k_i - c_j$ along $q$.

\textbf{Dilution in the ranking.} The index ranks clusters rather than keys, so $C_j$ falls below another cluster $C_{j'}$ whenever $\langle q, c_{j'} \rangle > \langle q, k_i \rangle - x_i(q)$, even if $k_i$ outscores every key of $C_{j'}$. The cluster is then excluded together with $k_i$, as the next example illustrates.

\begin{example}[Dilution in the ranking] \label{ex:dilution}
Take the keys $k_1 = 2\,(1, 0)$, $k_2 = (\cos 5^\circ, \sin 5^\circ)$ and $k_3 = (\cos 5^\circ, -\sin 5^\circ)$. Their pairwise cosine similarities are at least $0.985$, so angular clustering places them in one cluster $C_1$, although $k_1$ has twice the norm of the others. Their mean is $c_1 = (1.331, 0)$. At the query $q = (5, 0)$, the keys have logits $10$, $5.0$ and $5.0$, whereas the score of $C_1$ is $\langle q, c_1 \rangle = 6.65$, so $k_1$ is diluted by the factor $e^{x_1} \approx 28$. A second cluster $C_2$ of three keys with logit $7$ scores $7 > 6.65$, so under a budget of one cluster the index loads $C_2$ and excludes $k_1$. Yet the weight of $k_1$ is twenty times that of each key of $C_2$ and $6.7$ times the total mass of $C_2$. The residual $k_1 - c_1$ points along $q$, where it changes the logit most, and the angular distance ignores it because it is a difference in norm. Centering the keys, as RetroInfer does, shifts every logit by the same constant and leaves the example unchanged.
\end{example}

\textbf{Dilution in the estimate.} For a cluster $C_j$ in the estimation zone, the index replaces the true contributions
\[
Z_j = e^{\langle q, c_j \rangle} \sum_{i \in C_j} e^{x_i(q)}, \qquad N_j = e^{\langle q, c_j \rangle} \sum_{i \in C_j} e^{x_i(q)} v_i
\]
by $\hat{Z}_j = n_j e^{\langle q, c_j \rangle}$ and $\hat{N}_j = e^{\langle q, c_j \rangle} \sum_{i \in C_j} v_i$, as if all residual logits were zero. A key with a large residual logit is then misrepresented twice. The mass of its cluster is underestimated, since $\frac{Z_j}{\hat{Z}_j} \ge \frac{1}{n_j} e^{x_i(q)}$, and its value is averaged with the others, so the estimated numerator can even point opposite to the true one, as the next example illustrates.

\begin{example}[Dilution in the estimate] \label{ex:dilution-estimate}
Take the cluster $C_1$ of Example~\ref{ex:dilution} and the query $q = 5\,(\cos 45^\circ, \sin 45^\circ)$. The keys have logits $7.07$, $3.83$ and $3.21$, so $k_1$ holds $94\%$ of the mass of the cluster, whereas the centroid logit is $4.71$. Let $v_1 = u$ and $v_2 = v_3 = -u$ for a unit vector $u$. The true numerator is $N_1 = (e^{7.07} - e^{3.83} - e^{3.21})\, u \approx 1106\, u$, whereas the estimate gives each value the weight $e^{4.71} \approx 110$ and returns $\hat{N}_1 \approx -110\, u$, which points the opposite way. The estimated mass $\hat{Z}_1 \approx 332$ is also $3.8$ times smaller than $Z_1 \approx 1248$.
\end{example}

\textbf{Mismatch with the query geometry.} The residual logit depends only on the component of $k_i - c_j$ along the query. Let $Q$ denote the distribution of the queries of a head at decoding time, with second moment $\Sigma \Let \E_{q \sim Q}[q q^\top] = \sum_{l=1}^{d} \lambda_l u_l u_l^\top$. The average squared residual logit of a residual $r$ is $\E_{q \sim Q}[\langle q, r \rangle^2] = \sum_{l=1}^{d} \lambda_l \langle u_l, r \rangle^2$, which weights each direction $u_l$ by the energy $\lambda_l$ of the queries along it, whereas the cosine distance weights all directions equally. The two weightings differ sharply. On continued natural text, the leading direction of $\Sigma$ is the mean query, with $|\cos(u_1, \E q)| \ge 0.999$, and it carries $64\%$ of the trace for both models, so a residual along it costs about $80$ times more than along an average direction. As a result, the angle between a key and its centroid predicts residual logit poorly. For the partition of RetroInfer, the rank correlation between the two is only $0.37$ to $0.47$, and keys at the same angular distance have residual logits that differ by about an order of magnitude. Appendix~\ref{app:query-geometry} reports these measurements, which hold across regimes.

\subsection{Score-Space Metric}
\label{sec:method-metric}

\textbf{Robust objective.} We choose the partition so that the residual logits are small on average over the decoding queries. For a key $k_i \in C_j$, $\E_{q \sim Q}[x_i(q)^2] = \| k_i - c_j \|_{\Sigma}^2$, which depends on $Q$ only through its second moment $\Sigma$. We estimate $\Sigma$ from the queries that precede the construction of each segment of the index, namely the last prompt queries for the segments built after prefill and the last generated queries for a segment built at a flush. Appendix~\ref{app:moments} describes the estimator, and we denote the estimate by $\Sigma$ as well. In the ablation setting, Appendix~\ref{app:noquestion} shows that SIEVE keeps its gains when these moments exclude the question or come from a fixed set of unrelated documents. The estimate is built from a few hundred queries in $d$ dimensions, so it is noisy and nearly singular along the directions of low energy, where a residual costs almost nothing, as measured in Appendix~\ref{app:moments}. We therefore minimize the worst case over all second moments within spectral distance $\rho \bar{\lambda}$ of the estimate, where the mean eigenvalue $\bar{\lambda} = \frac{1}{d} \tr \Sigma$ makes $\rho$ invariant to the scale of the queries:
\begin{equation} \label{eq:robust-objective}
\min_{\mathcal{C}} \ \max_{\Sigma' \in \mathcal{U}} \ \sum_{j=1}^{m} \sum_{i \in C_j} \| k_i - c_j \|_{\Sigma'}^2, \qquad \mathcal{U} = \big\{ \Sigma' \succeq 0 : \| \Sigma' - \Sigma \|_2 \le \rho \bar{\lambda} \big\},
\end{equation}
with $c_j = \frac{1}{n_j} \sum_{i \in C_j} k_i$. The inner maximum has a closed form.

\begin{lemma}[Worst-case metric] \label{lem:worst-case}
For every positive semidefinite matrix $M \in \R^{d \times d}$,
\[
\max_{\Sigma' \in \mathcal{U}} \tr(\Sigma' M) = \tr(\Sigma_\rho M), \qquad \Sigma_\rho \Let \Sigma + \rho \bar{\lambda} I,
\]
and the maximum is attained at $\Sigma' = \Sigma_\rho$ for every $M$.
\end{lemma}

The proof is given in Appendix~\ref{app:worst-case}. Since the maximizer $\Sigma_\rho$ does not depend on the partition, problem~\eqref{eq:robust-objective} reduces to $k$-means on the whitened keys $\Sigma_\rho^{1/2} k_i$, which Lloyd's algorithm solves. This metric weights each direction $u_l$ of a residual by $\lambda_l + \rho \bar{\lambda}$, the energy of the queries along it plus a floor that keeps every direction penalized. At $\rho = 10$, the mean query direction still weighs about nine times the median direction (Appendix~\ref{app:moments}). The metric also retains the norm of the keys, so it penalizes the residual $k_1 - c_1$ behind both examples of Section~\ref{sec:method-limits}.

\textbf{Effect on the estimate.} The same objective controls both errors of the estimate, uniformly over the uncertainty set.

\begin{proposition}[Estimation error] \label{prop:estimate-error}
Let $C_j$ be a cluster whose centroid $c_j$ is the arithmetic mean of its $n_j$ keys. For a query $q$, let $\delta(q) = \max_{i \in C_j} |x_i(q)|$ and $D_j(q) = \frac{1}{n_j} \sum_{i \in C_j} x_i(q)^2$, and let $U_j = \frac{1}{n_j} \sum_{i \in C_j} \| v_i - \bar{v}_j \|_2^2$. Then
\begin{align}
\log \big( 1 + \tfrac{1}{2} e^{-\delta(q)} D_j(q) \big) \le \log \frac{Z_j}{\hat{Z}_j} &\le \tfrac{1}{2} e^{\delta(q)} D_j(q), \label{eq:mass-error} \\
N_j - \hat{Z}_j \bar{v}_j = (Z_j - \hat{Z}_j)\, \bar{v}_j + R_j, \qquad \| R_j \|_2 &\le \hat{Z}_j \, e^{\delta(q)} \sqrt{D_j(q)\, U_j}. \label{eq:value-error}
\end{align}
Moreover, for every query distribution $Q'$ whose second moment lies in $\mathcal{U}$,
\begin{equation} \label{eq:robust-dispersion}
\E_{q \sim Q'}[D_j(q)] \le \frac{1}{n_j} \sum_{i \in C_j} \| k_i - c_j \|_{\Sigma_\rho}^2 .
\end{equation}
\end{proposition}

The proof is given in Appendix~\ref{app:estimate-error}, which also extends the bounds to centroids other than the mean. Up to the factor $e^{\pm \delta(q)}$, the mass error~\eqref{eq:mass-error} is half the dispersion $D_j(q)$ of the residual logits. The error of the numerator~\eqref{eq:value-error} adds a remainder $R_j$ of at most $e^{\delta(q)} \sqrt{D_j(q) U_j}$ relative to $\hat{Z}_j$, which captures the averaging of the values and the reversal of Example~\ref{ex:dilution-estimate}. By~\eqref{eq:robust-dispersion} and Jensen's inequality, the averages of $D_j(q)$ and $\sqrt{D_j(q)}$ under every query distribution of the uncertainty set are bounded through the within-cluster term of~\eqref{eq:robust-objective}, so minimizing~\eqref{eq:robust-objective} reduces both errors. These per-cluster errors determine the error of the attention output: Lemma~\ref{lem:output-decomp} in Appendix~\ref{app:theory-ext} decomposes $\hat{o}(q) - o(q)$ exactly into the errors of the estimated clusters and the mass of the omitted tokens.

\textbf{Effect on the ranking.} The same objective also limits dilution in the ranking. Let $\theta(q)$ denote the centroid logit of the last cluster from which tokens are loaded. We say that a key $k_i \in \mathcal{X}$ is \emph{lost with margin} $t > 0$ if $k_i \notin \mathcal{S}(q)$ although $\langle q, k_i \rangle \ge \theta(q) + t$. The logit of a lost key thus exceeds by at least $t$ the score of every cluster that is not loaded in full. We have the following result.

\begin{proposition}[Ranking failure] \label{prop:ranking}
Let $k_i \in C_j$, where $c_j$ is any centroid, and let $t > 0$. For every query distribution $Q'$ whose second moment lies in $\mathcal{U}$,
\[
\Pr_{q \sim Q'} \big[ k_i \text{ is lost with margin } t \big] \le \frac{\| k_i - c_j \|_{\Sigma_\rho}^2}{t^2} .
\]
Consequently, the expected number of keys lost with margin $t$ is at most $\frac{1}{t^2} \sum_{j=1}^{m} \sum_{i \in C_j} \| k_i - c_j \|_{\Sigma_\rho}^2$.
\end{proposition}

The proof is given in Appendix~\ref{app:theory-ext}. The bound holds for every centroid, and with the mean as centroid its right-hand side is the objective~\eqref{eq:robust-objective}. Unlike the bounds of Proposition~\ref{prop:estimate-error}, it contains no exponential factor, since the ranking depends on the logits, not on their exponentials. The expected number of lost keys decreases as $1/t^2$, and minimizing~\eqref{eq:robust-objective} lowers it for every margin.

The factor $e^{\delta(q)}$, however, makes the bounds of Proposition~\ref{prop:estimate-error} loose when one key has a large residual logit, which is the dilution regime of Section~\ref{sec:method-limits}. The robust metric does not target this regime: $\Sigma$ averages over all queries, so a direction used only by the few queries that attend to a key carries little weight in it. Section~\ref{sec:method-weight} reweights the objective toward these queries.

\subsection{Weighting Toward Retrieval Targets}
\label{sec:method-weight}

\textbf{Two roles of a key.} A key reaches the output either exactly, when its cluster is retrieved, or through its centroid, when its cluster is estimated. When $\langle q, k_i \rangle$ is high, $k_i$ should be retrieved, and dilution can exclude its cluster, so its residual logit deserves a larger weight. When $\langle q, k_i \rangle$ is low, $k_i$ enters the output through the estimate, and the robust objective already keeps its residual logit small on average. We therefore add a term that targets the keys of the first kind, which requires the importance of each key as a retrieval target and the direction of the queries that attend to it.

\textbf{Importance and axis.} We compute both quantities under the Gaussian model $q \sim \mathcal{N}(\mu, \Sigma_{0,\rho})$, where $\mu$ is the mean of the queries and $\Sigma_{0,\rho} \Let \Sigma_\rho - \mu \mu^\top$, so that the model has the second moment $\Sigma_\rho$ of Section~\ref{sec:method-metric}. Softmax attention does not change when a common vector is added to every key, so we measure the importance of $k_i$ by its expected attention weight relative to the mean key $\bar{k}$ of its segment. We use this weight only relative to its median $\tau$ over the segment:
\[
\log \omega_i \Let \log \E\big[ e^{\langle q, k_i - \bar{k} \rangle} \big] = \langle \mu, k_i - \bar{k} \rangle + \tfrac{1}{2} \| k_i - \bar{k} \|_{\Sigma_{0,\rho}}^2, \qquad s_i = \max\big\{ \tanh\big( \tfrac{1}{2} (\log \omega_i - \tau) \big), \, 0 \big\}.
\]
The importance $s_i$ vanishes for the keys at or below the median and saturates at $1$. An error in the magnitude of $\omega_i$, which depends on the tail of the logit, therefore cannot raise the weight of a key above one. Reweighting the model by $e^{\langle q, k_i - \bar{k} \rangle}$ gives the distribution of the queries that attend to $k_i$, whose mean is $m_i = \mu + \Sigma_{0,\rho} (k_i - \bar{k})$. The inner product $\langle m_i, k_i - c_j \rangle$ is then the residual logit of $k_i$ at this mean query, which is the quantity that dilution measures. Appendix~\ref{app:method-details} discusses these design choices and checks them against the actual decoding queries.

\textbf{Assignment cost.} In the whitened coordinates $\tilde{k}_i = \Sigma_\rho^{1/2} (k_i - \bar{k})$ and $\tilde{c} = \Sigma_\rho^{1/2} (c - \bar{k})$, with the unit axis $\hat{m}_i = \frac{\Sigma_\rho^{-1/2} m_i}{\| \Sigma_\rho^{-1/2} m_i \|_2}$, the cost of assigning $k_i$ to the centroid $c$ is
\begin{equation} \label{eq:cost}
\mathrm{cost}(k_i, c) = \| \tilde{k}_i - \tilde{c} \|^2 + \gamma \, s_i \langle \hat{m}_i, \tilde{k}_i - \tilde{c} \rangle^2 ,
\end{equation}
where $\gamma > 0$. The first term is the robust metric $\| k_i - c \|_{\Sigma_\rho}^2$ and protects every key. The second penalizes the residual logit of important keys along the direction of the queries that attend to them. By the Cauchy--Schwarz inequality, the second term never exceeds $\gamma s_i$ times the first, so the penalty along the axis is at most $1 + \gamma$ times the penalty across it. The partition minimizes the total cost $\sum_{j} \sum_{i \in C_j} \mathrm{cost}(k_i, c_j)$ over the assignment and the centroids, which reduces to the robust objective~\eqref{eq:robust-objective} for $\gamma = 0$.

\textbf{Optimization.} We minimize the total cost by Lloyd's algorithm, with the cost~\eqref{eq:cost} in both steps. Given the assignment, the cost of a cluster is a positive definite quadratic function of its centroid, whose minimizer solves
\begin{equation} \label{eq:centroid}
G_j \tilde{c}_j = \sum_{i \in C_j} \big( \tilde{k}_i + \gamma s_i \langle \hat{m}_i, \tilde{k}_i \rangle \hat{m}_i \big), \qquad G_j = n_j I + \gamma \sum_{i \in C_j} s_i \hat{m}_i \hat{m}_i^\top .
\end{equation}
Both steps minimize the same objective, which therefore does not increase along the iterations. The centroid~\eqref{eq:centroid} is not the mean of the keys: it moves toward the important keys along their axes. Proposition~\ref{prop:centroid-bias} in Appendix~\ref{app:theory-ext} shows that this shift adds a first-order term to the error of the estimate, whose mean square is bounded by the target term of the cluster. Under the Gaussian model, the target term also bounds the probability that an important key is lost for the queries that attend to it, as shown in Corollary~\ref{cor:ranking-target}. Since $s_i \le 1$, the condition number of $G_j$ is at most $1 + \gamma$, so six iterations of conjugate gradient reduce the error of~\eqref{eq:centroid} by a factor of more than $10^3$ for $\gamma = 2$, independently of the size of the cluster. The index stores $n_j$, $c_j = \Sigma_\rho^{-1/2} \tilde{c}_j + \bar{k}$ and $n_j \bar{v}_j$ as in Section~\ref{sec:prelim-cluster}, so existing decoding kernels read it without modification. Algorithm~\ref{alg:index} in Appendix~\ref{app:method-details} gives the complete procedure.

\section{Experimental Results}
\label{sec:experiments}

Section~\ref{sec:exp-long-context} evaluates SIEVE on long-context benchmarks, and Section~\ref{sec:exp-reasoning} evaluates it on reasoning benchmarks with long generation. Section~\ref{sec:ablation} isolates the contribution of each component of SIEVE. Due to space constraints, Appendix~\ref{app:efficiency} reports the latency and memory of every method.

\textbf{Setup.} We implement our method and all baselines in a single sparse-attention harness built on the ShadowKV codebase~\citep{sun2024shadowkv}\footnote{\url{https://github.com/bytedance/ShadowKV}}. Every method shares the same model forward pass, the same KV storage, and the same decoding loop, so the methods differ only in how they index the cache and select tokens at each decoding step. For ParisKV and RetroInfer, we call the official implementations released by their authors inside this harness. None of these methods evicts tokens, and all of them share the layout of Figure~\ref{fig:system}a, with $n_{\mathrm{sink}} = 32$ and $n_{\mathrm{flush}} = 256$. The budget $B$ counts only the retrieved tokens. Appendix~\ref{app:config} gives $n_{\mathrm{win}}$ and the decoding settings of every benchmark. SIEVE uses the same hyperparameters for every model and benchmark, and its two free parameters, chosen on held-out samples, agree with a calibration on unlabeled text with a model that we do not evaluate (Appendix~\ref{app:calibration}).

\textbf{Baselines.} We compare SIEVE against four sparse-attention methods, Quest~\citep{tang2024quest}, ShadowKV~\citep{sun2024shadowkv}, RetroInfer~\citep{chen2025retroinfer}, and ParisKV~\citep{qi2026pariskv}, and against full attention over the entire cache. Every baseline runs with the same sink, recent window, indexing interval, and budget $B$ as SIEVE, and keeps the remaining hyperparameters released by its authors. ShadowKV builds its low-rank key cache from the prefill and is not designed for long generation~\citep{qi2026pariskv}, so we evaluate it on the long-context benchmarks only.

\textbf{Models.} On the long-context benchmarks, we use Llama-3.1-8B-Instruct\footnote{\url{https://huggingface.co/meta-llama/Llama-3.1-8B-Instruct}} and Qwen3-4B-Instruct-2507\footnote{\url{https://huggingface.co/Qwen/Qwen3-4B-Instruct-2507}}. The reasoning benchmarks require long chains of thought, so we replace Llama-3.1-8B-Instruct with DeepSeek-R1-Distill-Llama-8B\footnote{\url{https://huggingface.co/deepseek-ai/DeepSeek-R1-Distill-Llama-8B}}, which shares the architecture of Llama-3.1-8B and is distilled for long-form reasoning. All scores are scaled by $100$.

\subsection{Long-Context Benchmarks}
\label{sec:exp-long-context}

\textbf{Benchmarks.} RULER~\citep{hsieh2024ruler} is a synthetic suite of $13$ subtasks that retrieve, trace, or aggregate information spread over a long context. We sweep the context length over $\{16, 32, 64, 128\}$K with $100$ samples per subtask, and scale the budget with the context: $B$ is $\frac{1}{32}$ of the context on Llama-3.1-8B-Instruct and $\frac{1}{128}$ on Qwen3-4B-Instruct-2507. Qwen3-4B-Instruct-2507 receives the smaller fraction because every method matches full attention on it at $\frac{1}{32}$. LongBench~\citep{bai2024longbench} contains $16$ tasks over real documents, each scored with its official metric. Following the KV Press protocol~\citep{devoto2024simple}, we truncate each context to its first $65{,}536$ tokens and append the question. On LongBench, the budget is $B = 256$ for both models. We report the macro-average over $14$ tasks and exclude \texttt{lcc} and \texttt{multi\_news}, whose prompts are short enough for the exact regions and the budget to cover most of them.

\begin{table}[t]
\centering
\caption{Macro-average scores ($\uparrow$) on RULER and LongBench, at the budgets of Section~\ref{sec:exp-long-context}. Bold indicates the best sparse method in each column. Per-task scores are given in Appendices~\ref{app:ruler} and~\ref{app:longbench}.}
\label{tab:long-context}
\setlength{\tabcolsep}{4pt}
\renewcommand{\arraystretch}{1.15}
\footnotesize
\begin{tabular}{l ccccc ccccc}
\toprule
 & \multicolumn{5}{c}{Llama-3.1-8B-Instruct} & \multicolumn{5}{c}{Qwen3-4B-Instruct-2507} \\
\cmidrule(lr){2-6}\cmidrule(lr){7-11}
 & \multicolumn{4}{c}{RULER} & \multicolumn{1}{c}{\multirow{2}{*}{LongBench}} & \multicolumn{4}{c}{RULER} & \multicolumn{1}{c}{\multirow{2}{*}{LongBench}} \\
\cmidrule(lr){2-5}\cmidrule(lr){7-10}
Method & $16$K & $32$K & $64$K & $128$K & & $16$K & $32$K & $64$K & $128$K & \\
\midrule
Full attention & $93.0$ & $88.7$ & $86.2$ & $77.7$ & $45.7$ & $94.9$ & $94.3$ & $90.2$ & $82.2$ & $44.4$ \\
\midrule
\rowcolor{gray!10}
\textbf{SIEVE} & $\mathbf{93.0}$ & $\mathbf{88.9}$ & $\mathbf{85.9}$ & $\mathbf{77.5}$ & $\mathbf{45.8}$ & $\mathbf{94.7}$ & $\mathbf{94.2}$ & $\mathbf{90.1}$ & $\mathbf{83.0}$ & $\mathbf{44.4}$ \\
Quest & $89.1$ & $86.8$ & $83.9$ & $74.5$ & $45.4$ & $86.2$ & $87.2$ & $81.7$ & $74.0$ & $44.0$ \\
ShadowKV & $90.4$ & $87.3$ & $83.6$ & $74.1$ & $45.5$ & $91.0$ & $91.5$ & $86.1$ & $77.2$ & $44.2$ \\
RetroInfer & $91.7$ & $87.9$ & $84.8$ & $75.6$ & $45.3$ & $93.9$ & $93.2$ & $88.5$ & $81.7$ & $44.1$ \\
ParisKV & $91.4$ & $87.9$ & $84.7$ & $74.8$ & $45.2$ & $93.7$ & $93.8$ & $89.5$ & $79.7$ & $44.3$ \\
\bottomrule
\end{tabular}
\end{table}

\textbf{Results.} Table~\ref{tab:long-context} shows that SIEVE is the best sparse method in every column. On RULER, it stays within $0.3$ points of full attention for every length and model, and exceeds it at $128$K on Qwen3-4B-Instruct-2507, with $83.0$ against $82.2$. The strongest baseline, in contrast, trails full attention by $0.5$ to $2.1$ points. Since SIEVE and RetroInfer use the same retrieval and the same estimate, the gap between them isolates the effect of the partition: SIEVE improves on RetroInfer in every RULER setting, by $1.0$ to $1.9$ points on Llama-3.1-8B-Instruct and by $0.8$ to $1.6$ points on Qwen3-4B-Instruct-2507. On LongBench, every method stays within $0.5$ points of full attention at $B = 256$, and SIEVE matches it on both models, so we read this benchmark as showing parity rather than as ranking the methods. Appendix~\ref{app:mla} extends the comparison to a mixture-of-experts model with multi-head latent attention, DeepSeek-Coder-V2-Lite-Instruct, and to three further baselines, ClusterKV~\citep{liu2025clusterkv}, SnapKV~\citep{li2024snapkv}, and Expected Attention~\citep{devoto2025expected}, where SIEVE remains the best sparse method in every setting.

\begin{table}[t]
\centering
\caption{Accuracy ($\uparrow$) on three groups of RULER subtasks: \texttt{niah\_multikey\_3} (MK3), variable tracking (VT), and the average of common-word and frequent-word extraction (AGG). Bold indicates the best sparse method in each column, and is omitted when all sparse methods tie.}
\label{tab:ruler-hard}
\setlength{\tabcolsep}{3pt}
\renewcommand{\arraystretch}{1.15}
\footnotesize
\begin{tabular}{l cccc cccc cccc}
\toprule
 & \multicolumn{4}{c}{MK3} & \multicolumn{4}{c}{VT} & \multicolumn{4}{c}{AGG} \\
\cmidrule(lr){2-5}\cmidrule(lr){6-9}\cmidrule(lr){10-13}
Method & $16$K & $32$K & $64$K & $128$K & $16$K & $32$K & $64$K & $128$K & $16$K & $32$K & $64$K & $128$K \\
\midrule
\multicolumn{13}{l}{\textit{Llama-3.1-8B-Instruct}} \\
Full attention & $100.0$ & $100.0$ & $98.0$ & $63.0$ & $100.0$ & $99.0$ & $97.4$ & $69.4$ & $79.9$ & $55.7$ & $43.4$ & $35.5$ \\
\cmidrule(lr){1-13}
\rowcolor{gray!10}
\textbf{SIEVE} & $\mathbf{100.0}$ & $\mathbf{100.0}$ & $\mathbf{96.0}$ & $\mathbf{57.0}$ & $\mathbf{99.6}$ & $\mathbf{98.6}$ & $\mathbf{96.2}$ & $\mathbf{73.0}$ & $\mathbf{80.1}$ & $\mathbf{57.5}$ & $\mathbf{43.9}$ & $\mathbf{35.5}$ \\
Quest & $99.0$ & $97.0$ & $84.0$ & $34.0$ & $98.0$ & $95.4$ & $87.6$ & $70.2$ & $56.5$ & $46.5$ & $43.4$ & $31.0$ \\
ShadowKV & $\mathbf{100.0}$ & $\mathbf{100.0}$ & $\mathbf{96.0}$ & $47.0$ & $96.8$ & $90.6$ & $82.4$ & $62.2$ & $65.4$ & $52.4$ & $36.4$ & $30.5$ \\
RetroInfer & $98.0$ & $\mathbf{100.0}$ & $93.0$ & $46.0$ & $\mathbf{99.6}$ & $98.2$ & $\mathbf{96.2}$ & $67.2$ & $73.6$ & $50.8$ & $40.6$ & $35.4$ \\
ParisKV & $\mathbf{100.0}$ & $97.0$ & $94.0$ & $40.0$ & $98.0$ & $96.4$ & $89.6$ & $62.6$ & $71.5$ & $54.1$ & $42.5$ & $33.0$ \\
\midrule
\multicolumn{13}{l}{\textit{Qwen3-4B-Instruct-2507}} \\
Full attention & $98.0$ & $100.0$ & $100.0$ & $88.0$ & $100.0$ & $100.0$ & $99.0$ & $91.8$ & $95.2$ & $90.4$ & $72.1$ & $49.3$ \\
\cmidrule(lr){1-13}
\rowcolor{gray!10}
\textbf{SIEVE} & $98.0$ & $\mathbf{100.0}$ & $\mathbf{100.0}$ & $\mathbf{90.0}$ & $\mathbf{100.0}$ & $\mathbf{100.0}$ & $98.8$ & $92.2$ & $\mathbf{94.3}$ & $\mathbf{89.2}$ & $69.7$ & $\mathbf{50.4}$ \\
Quest & $38.0$ & $58.0$ & $36.0$ & $12.0$ & $99.2$ & $\mathbf{100.0}$ & $\mathbf{99.0}$ & $87.6$ & $75.2$ & $70.2$ & $50.3$ & $43.4$ \\
ShadowKV & $98.0$ & $99.0$ & $79.0$ & $32.0$ & $\mathbf{100.0}$ & $99.6$ & $96.8$ & $86.0$ & $73.8$ & $75.1$ & $57.7$ & $44.9$ \\
RetroInfer & $98.0$ & $\mathbf{100.0}$ & $\mathbf{100.0}$ & $87.0$ & $\mathbf{100.0}$ & $\mathbf{100.0}$ & $98.8$ & $\mathbf{93.6}$ & $90.0$ & $83.6$ & $60.7$ & $45.2$ \\
ParisKV & $\mathbf{99.0}$ & $\mathbf{100.0}$ & $98.0$ & $59.0$ & $\mathbf{100.0}$ & $\mathbf{100.0}$ & $98.8$ & $88.4$ & $88.4$ & $87.5$ & $\mathbf{70.5}$ & $49.3$ \\
\bottomrule
\end{tabular}
\end{table}

\textbf{Retrieval, tracing, and aggregation.} The macro-average of RULER is compressed by the subtasks on which every method is nearly exact. Table~\ref{tab:ruler-hard} therefore isolates one group of subtasks from each category of RULER, except question answering, whose scores are limited by the model rather than by the index, as discussed in Appendix~\ref{app:ruler}.

On \texttt{niah\_multikey\_3}, which hides the target among keys that resemble it, the methods separate from $64$K on. At $128$K, SIEVE is the best sparse method on both models, and it improves on RetroInfer by $11$ points on Llama-3.1-8B-Instruct and by $3$ points on Qwen3-4B-Instruct-2507, where it also exceeds full attention. This subtask is where dilution is most likely, since angular clustering can group the target with the keys that resemble it and score the cluster by their mean. The target term of Section~\ref{sec:method-weight} counters this effect, which is consistent with the ablation of Section~\ref{sec:ablation}, where it raises the accuracy on this subtask from $97$ to $100$. Variable tracking depends on a few specific tokens and behaves like retrieval. At $128$K, SIEVE is the only method at or above full attention on both models, and it improves on RetroInfer by $5.8$ points on Llama-3.1-8B-Instruct.

On aggregation, SIEVE improves on RetroInfer at every length on both models, by up to $9.0$ points, and it matches or exceeds full attention at every length on Llama-3.1-8B-Instruct. Aggregation spreads the attention mass over more tokens than retrieval, as measured on Qwen3-4B-Instruct-2507 in Appendix~\ref{app:sparsity}, so we expect a larger share of the output to pass through the estimate. Since SIEVE and RetroInfer share the estimator, the gain comes from the partition. The ablation of Section~\ref{sec:ablation} confirms that the partition of SIEVE lowers the estimation error by a third, which is consistent with Proposition~\ref{prop:estimate-error}. The only case where a baseline exceeds SIEVE on aggregation is ParisKV on Qwen3-4B-Instruct-2507 at $64$K, by $0.8$ points.

\subsection{Reasoning Benchmarks}
\label{sec:exp-reasoning}

\textbf{Benchmarks.} AIME-25 contains the $30$ problems of the American Invitational Mathematics Examination 2025. GPQA~\citep{rein2023gpqa} contains the $198$ multiple-choice questions of its Diamond split, which require graduate-level scientific reasoning. We generate up to $32{,}768$ tokens and draw $16$ samples per problem on AIME-25 and $8$ per question on GPQA Diamond, with the same seeds for every method. We report Mean@$k$, the accuracy averaged over samples, and Pass@$k$, the share of problems solved by at least one of the $k$ samples, at budgets $B=128$ and $B=256$.

\textbf{Results.} In mean accuracy, SIEVE matches full attention in every setting (Table~\ref{tab:reasoning}), with paired differences between $-1.2$ and $+2.5$ points whose $95\%$ confidence intervals contain zero (Appendix~\ref{app:reasoning-stats}). It has the highest sparse mean in six of the eight settings, and the two exceptions are within $0.4$ point. SIEVE separates from the baselines in coverage. Its Pass@$k$ is the highest among sparse methods in every setting, tied once with Quest, whereas the sparse baselines lose up to $20$ points of Pass@$16$ on AIME-25 relative to full attention. Over the four settings of AIME-25, SIEVE improves Pass@$16$ significantly over every sparse baseline, by $6.7$ to $9.2$ points. Appendix~\ref{app:drift} shows that the robust metric absorbs the drift of the query moments during long generations.

\begin{table*}[t]
\centering
\caption{Results on AIME-25 and GPQA Diamond, with $16$ and $8$ samples per problem. Mean@$k$ is the accuracy averaged over samples, and Pass@$k$ is the share of problems solved by at least one sample, with $k = 16$ on AIME-25 and $k = 8$ on GPQA Diamond. Bold indicates the highest sparse score for each benchmark, model, budget, and metric, including ties.}
\label{tab:reasoning}
\setlength{\tabcolsep}{3pt}
\renewcommand{\arraystretch}{1.1}
\footnotesize
\begin{tabular*}{\textwidth}{@{\extracolsep{\fill}}l cc cc cc cc@{}}
\toprule
 & \multicolumn{4}{c}{Qwen3-4B-Instruct-2507}
 & \multicolumn{4}{c}{DeepSeek-R1-Distill-Llama-8B} \\
\cmidrule(lr){2-5}\cmidrule(lr){6-9}
 & \multicolumn{2}{c}{AIME-25}
 & \multicolumn{2}{c}{GPQA Diamond}
 & \multicolumn{2}{c}{AIME-25}
 & \multicolumn{2}{c}{GPQA Diamond} \\
\cmidrule(lr){2-3}\cmidrule(lr){4-5}
\cmidrule(lr){6-7}\cmidrule(lr){8-9}
Method
 & $B=128$ & $B=256$ & $B=128$ & $B=256$
 & $B=128$ & $B=256$ & $B=128$ & $B=256$ \\
\midrule
\multicolumn{9}{l}{\textit{Mean@$k$}} \\
Full attention
 & \multicolumn{2}{c}{$45.2$} & \multicolumn{2}{c}{$58.0$}
 & \multicolumn{2}{c}{$34.4$} & \multicolumn{2}{c}{$49.4$} \\
\rowcolor{gray!10}
\textbf{SIEVE}
 & $\mathbf{47.1}$ & $47.1$ & $\mathbf{59.0}$ & $\mathbf{60.5}$
 & $\mathbf{33.1}$ & $\mathbf{35.4}$ & $\mathbf{49.6}$ & $50.0$ \\
Quest
 & $39.6$ & $44.4$ & $55.5$ & $57.3$
 & $29.2$ & $32.5$ & $47.5$ & $49.0$ \\
RetroInfer
 & $46.5$ & $\mathbf{47.5}$ & $58.1$ & $58.3$
 & $32.3$ & $31.0$ & $47.6$ & $49.7$ \\
ParisKV
 & $43.8$ & $46.2$ & $55.5$ & $56.7$
 & $30.4$ & $31.2$ & $47.9$ & $\mathbf{50.1}$ \\
\midrule
\multicolumn{9}{l}{\textit{Pass@$k$}} \\
Full attention
 & \multicolumn{2}{c}{$73.3$} & \multicolumn{2}{c}{$75.3$}
 & \multicolumn{2}{c}{$70.0$} & \multicolumn{2}{c}{$72.2$} \\
\rowcolor{gray!10}
\textbf{SIEVE}
 & $\mathbf{73.3}$ & $\mathbf{76.7}$ & $\mathbf{77.3}$ & $\mathbf{76.8}$
 & $\mathbf{66.7}$ & $\mathbf{56.7}$ & $\mathbf{75.8}$ & $\mathbf{75.3}$ \\
Quest
 & $56.7$ & $\mathbf{76.7}$ & $76.3$ & $73.7$
 & $63.3$ & $50.0$ & $72.2$ & $71.7$ \\
RetroInfer
 & $63.3$ & $66.7$ & $75.3$ & $73.7$
 & $60.0$ & $50.0$ & $71.7$ & $72.7$ \\
ParisKV
 & $60.0$ & $66.7$ & $75.8$ & $74.2$
 & $60.0$ & $50.0$ & $73.2$ & $72.7$ \\
\bottomrule
\end{tabular*}
\end{table*}

\subsection{Ablation Study}
\label{sec:ablation}

We ablate the components of SIEVE on Qwen3-4B-Instruct-2507 at $32$K with $B=128$, on samples generated independently of the evaluation. The query-induced metric improves index quality but requires ridge regularization to preserve retrieval accuracy. The target term yields the largest reduction in estimation error and the best macro-average accuracy. Separating its two effects shows that the centroid update accounts for most of the reduction in estimation error, while the reassignment adds a further gain, and their combination gives the lowest output error. Appendix~\ref{app:ablation} gives the details.

\section{Conclusion}
\label{sec:conclusion}

We introduced SIEVE, a query-aware clustering framework that improves sparse attention by grouping keys in the logit space induced by queries. Our analysis characterized how centroid approximation underestimates the contributions of important keys, bounded the errors of the estimate and the probability of ranking failure, and related both to the error of the attention output. These insights motivated a robust query-aware objective that emphasizes important retrieval targets. Experiments on long-context and long-reasoning benchmarks, including a model with multi-head latent attention, show that SIEVE outperforms sparse attention baselines while staying close to full attention.

\newpage

\section*{AI Use Statement}

We used generative AI tools as assistants for writing and editing, for software development and code review, and for the analysis of experimental results. The research idea is entirely the authors' own. The authors reviewed and verified all AI-assisted work and take full responsibility for the content of this paper.

\section*{Reproducibility Statement}

Appendix~\ref{app:proofs} gives the complete proofs of Lemma~\ref{lem:worst-case} and Propositions~\ref{prop:estimate-error} and~\ref{prop:ranking}, including the extension of the bounds to centroids other than the mean and their relation to the error of the attention output. Appendix~\ref{app:method-details} gives the complete clustering procedure in Algorithm~\ref{alg:index}, Appendix~\ref{app:moments} specifies how the query moments are estimated from the most recent queries, and Appendix~\ref{app:calibration} describes how the two free parameters were chosen and verified without task data. Appendix~\ref{app:config} lists the evaluation protocol of every benchmark, namely the prompts, context lengths, truncation, budgets, and decoding settings, together with the hyperparameters of SIEVE, which are shared by all models and benchmarks. All methods run in one harness with the same forward pass and decoding loop, and the baselines use the official implementations of their authors where available. Appendices~\ref{app:ruler} and~\ref{app:longbench} report the per-task results, Appendix~\ref{app:reasoning-stats} gives the per-sample reasoning results with the paired statistical tests, Appendix~\ref{app:mla} covers multi-head latent attention, Appendix~\ref{app:ablation} reports the ablation, and Appendix~\ref{app:efficiency} describes the efficiency measurements.

\section*{Ethics Statement}

This work studies the index of sparse attention for long-context inference. It introduces no new data collection, involves no human subjects, and is evaluated entirely on public benchmarks and pretrained models under their respective licenses. SIEVE requires no training and leaves the pretrained weights unchanged. It changes only how the keys of the cache are grouped, which determines the tokens that each query reads exactly. Like every sparse attention method, it approximates full attention and can therefore change the outputs of the model, in particular when a token that a query needs is not retrieved. We therefore compare every method with full attention on each task in Appendices~\ref{app:ruler} and~\ref{app:longbench}, including the settings in which SIEVE falls below it.

\bibliographystyle{plainnat}
\newpage\bibliography{iclr2027_conference}

\appendix
\newpage
\section{Proofs}
\label{app:proofs}

\subsection{Proof of Lemma~\ref{lem:worst-case}}
\label{app:worst-case}

\begin{proof}[Proof of Lemma~\ref{lem:worst-case}]
Let $\Sigma' \in \mathcal{U}$ and $E = \Sigma' - \Sigma$, so that $\| E \|_2 \le \rho \bar{\lambda}$. Since $M$ is positive semidefinite, we have $\tr(E M) = \tr(M^{1/2} E M^{1/2})$, and $M^{1/2} E M^{1/2} \preceq \| E \|_2 M$ because $E \preceq \| E \|_2 I$. Taking the trace gives $\tr(E M) \le \| E \|_2 \tr(M) \le \rho \bar{\lambda} \tr(M)$, and therefore $\tr(\Sigma' M) \le \tr(\Sigma M) + \rho \bar{\lambda} \tr(M) = \tr(\Sigma_\rho M)$. The matrix $\Sigma_\rho$ is positive semidefinite and satisfies $\| \Sigma_\rho - \Sigma \|_2 = \rho \bar{\lambda}$, so it lies in $\mathcal{U}$ and attains the bound. This completes the proof.
\end{proof}

\subsection{Proof of Proposition~\ref{prop:estimate-error}}
\label{app:estimate-error}

\begin{proof}[Proof of Proposition~\ref{prop:estimate-error}]
Write $x_i = x_i(q)$, $\delta = \delta(q)$ and $D_j = D_j(q)$. The expressions of $Z_j$ and $\hat{Z}_j$ in Section~\ref{sec:method-limits} give
\[
Z_j = e^{\langle q, c_j \rangle} \sum_{i \in C_j} e^{x_i}, \qquad \hat{Z}_j = n_j e^{\langle q, c_j \rangle}, \qquad \frac{Z_j}{\hat{Z}_j} = \frac{1}{n_j} \sum_{i \in C_j} e^{x_i} .
\]

For~\eqref{eq:mass-error}, the centroid is the mean of the keys, so $\sum_{i \in C_j} x_i = 0$ and
\[
\frac{Z_j}{\hat{Z}_j} = 1 + \frac{1}{n_j} \sum_{i \in C_j} ( e^{x_i} - 1 - x_i ) .
\] By Taylor's theorem with the Lagrange remainder, $\frac{x^2}{2} e^{-|x|} \le e^{x} - 1 - x \le \frac{x^2}{2} e^{|x|}$ for every $x$. Summing over $i \in C_j$ and using $|x_i| \le \delta$ gives $1 + \frac{1}{2} e^{-\delta} D_j \le \frac{Z_j}{\hat{Z}_j} \le 1 + \frac{1}{2} e^{\delta} D_j$. Taking logarithms yields the lower bound, and the upper bound follows from $\log(1 + u) \le u$ for $u \ge 0$.

For~\eqref{eq:value-error}, since $N_j = e^{\langle q, c_j \rangle} \sum_{i \in C_j} e^{x_i} v_i$ and $\hat{Z}_j \bar{v}_j = e^{\langle q, c_j \rangle} \sum_{i \in C_j} v_i$, we have
\[
N_j - \hat{Z}_j \bar{v}_j = e^{\langle q, c_j \rangle} \sum_{i \in C_j} (e^{x_i} - 1)(v_i - \bar{v}_j) + e^{\langle q, c_j \rangle} \sum_{i \in C_j} (e^{x_i} - 1)\, \bar{v}_j .
\]
The second term equals $(Z_j - \hat{Z}_j) \bar{v}_j$, and we let $R_j$ denote the first. Since $|e^{x} - 1| \le |x| e^{|x|}$ for every $x$, the Cauchy--Schwarz inequality gives
\begin{align*}
\| R_j \|_2 &\le e^{\langle q, c_j \rangle} e^{\delta} \sum_{i \in C_j} |x_i| \, \| v_i - \bar{v}_j \|_2 \\
&\le e^{\langle q, c_j \rangle} e^{\delta} \Big( \sum_{i \in C_j} x_i^2 \Big)^{1/2} \Big( \sum_{i \in C_j} \| v_i - \bar{v}_j \|_2^2 \Big)^{1/2} = \hat{Z}_j e^{\delta} \sqrt{D_j U_j} .
\end{align*}

Finally, for a query distribution $Q'$ with second moment $\Sigma'$, linearity of the expectation gives $\E_{q \sim Q'}[D_j(q)] = \tr(\Sigma' M_j)$ with $M_j = \frac{1}{n_j} \sum_{i \in C_j} (k_i - c_j)(k_i - c_j)^\top$. Lemma~\ref{lem:worst-case} bounds this quantity by $\tr(\Sigma_\rho M_j)$ whenever $\Sigma' \in \mathcal{U}$, which is~\eqref{eq:robust-dispersion}. This completes the proof.
\end{proof}

\textbf{Centroids other than the mean.} The proofs of~\eqref{eq:value-error} and~\eqref{eq:robust-dispersion} do not use that $c_j$ is the mean of the keys, so both bounds hold for every centroid. For~\eqref{eq:mass-error}, let $c_j$ be any centroid and let $\bar{x}_j = \frac{1}{n_j} \sum_{i \in C_j} x_i$ be the average residual logit, which vanishes only for the mean. The shifted residual logits $y_i = x_i - \bar{x}_j$ sum to zero, satisfy $|y_i| \le 2 \delta$, and have the average square $\tilde{D}_j = \frac{1}{n_j} \sum_{i \in C_j} y_i^2 = D_j - \bar{x}_j^2$, which is the variance of the residual logits. Since $\frac{Z_j}{\hat{Z}_j} = e^{\bar{x}_j} \frac{1}{n_j} \sum_{i \in C_j} e^{y_i}$, the argument for~\eqref{eq:mass-error} applied to the $y_i$ gives
\[
\log \big( 1 + \tfrac{1}{2} e^{-2 \delta} \tilde{D}_j \big) \le \log \frac{Z_j}{\hat{Z}_j} - \bar{x}_j \le \tfrac{1}{2} e^{2 \delta} \tilde{D}_j .
\]
For a centroid other than the mean, the log-ratio thus gains the first-order term $\bar{x}_j(q) = \big\langle q, \frac{1}{n_j} \sum_{i \in C_j} k_i - c_j \big\rangle$, which measures how far the centroid lies from the mean of its keys along $q$.

\subsection{Output Error, Centroid Bias, and Ranking}
\label{app:theory-ext}

This appendix connects the per-cluster bounds of Proposition~\ref{prop:estimate-error} to the attention output, characterizes the bias that the centroid of Section~\ref{sec:method-weight} adds to the estimate, and proves Proposition~\ref{prop:ranking}.

\textbf{Output error.} Fix a query $q$. Let $\mathcal{A} = \mathcal{D} \cup \mathcal{S}(q)$ denote the tokens attended exactly, and let $\mathcal{O}$ denote the tokens of $\mathcal{X}$ that are neither retrieved nor in a cluster of $\mathcal{E}(q)$. For a set of tokens $\mathcal{T}$, we write $Z_{\mathcal{T}} = \sum_{i \in \mathcal{T}} e^{\langle q, k_i \rangle}$ and $N_{\mathcal{T}} = \sum_{i \in \mathcal{T}} e^{\langle q, k_i \rangle} v_i$. For a cluster $C_j$, the remainder of~\eqref{eq:value-error} is $R_j = \sum_{i \in C_j} e^{\langle q, k_i \rangle} (v_i - \bar{v}_j)$, which does not depend on the centroid. The attention output then satisfies the following identity.

\begin{lemma}[Output error] \label{lem:output-decomp}
For every query $q$ and every choice of centroids,
\begin{equation} \label{eq:output-decomp}
\hat{o}(q) - o(q) = -\frac{1}{Z(q)} \Big[ \sum_{j \in \mathcal{E}(q)} \big( (Z_j - \hat{Z}_j)(\bar{v}_j - \hat{o}(q)) + R_j \big) + \sum_{i \in \mathcal{O}} e^{\langle q, k_i \rangle} (v_i - \hat{o}(q)) \Big].
\end{equation}
Consequently,
\[
\| \hat{o}(q) - o(q) \|_2 \le \frac{1}{Z_{\mathcal{A}}} \Big[ \sum_{j \in \mathcal{E}(q)} \big( |Z_j - \hat{Z}_j| \, \| \bar{v}_j - \hat{o}(q) \|_2 + \| R_j \|_2 \big) + Z_{\mathcal{O}} \max_{i \in \mathcal{O}} \| v_i - \hat{o}(q) \|_2 \Big].
\]
\end{lemma}

The identity~\eqref{eq:output-decomp} involves no approximation, and it shows that the output error has three sources. The mass error of an estimated cluster enters only through the distance between the mean value of the cluster and the output, so a cluster whose mean value is close to $\hat{o}(q)$ can be misestimated at little cost. The remainder $R_j$ captures the averaging of the values inside a cluster, which causes the reversal of Example~\ref{ex:dilution-estimate}. The last term is the mass of the omitted tokens, weighted by the distance of their values to the output. Proposition~\ref{prop:estimate-error} bounds the first two sources, and Proposition~\ref{prop:ranking} bounds how many keys with a large logit fall outside $\mathcal{S}(q)$. The denominator $Z_{\mathcal{A}}$ of the bound is computed exactly at every decoding step.

\begin{proof}[Proof of Lemma~\ref{lem:output-decomp}]
Write $\hat{o} = \hat{o}(q)$, $o = o(q)$ and $Z = Z(q)$. Let $\hat{Z}_{\mathcal{E}} = \sum_{j \in \mathcal{E}(q)} \hat{Z}_j$ and $\hat{N}_{\mathcal{E}} = \sum_{j \in \mathcal{E}(q)} \hat{N}_j$, and let $Z_{\mathcal{E}}$ and $N_{\mathcal{E}}$ denote their true counterparts. The set $\mathcal{A}$, the clusters of $\mathcal{E}(q)$, and the set $\mathcal{O}$ partition all tokens, so $Z = Z_{\mathcal{A}} + Z_{\mathcal{E}} + Z_{\mathcal{O}}$ and $N(q) = N_{\mathcal{A}} + N_{\mathcal{E}} + N_{\mathcal{O}}$. The definition~\eqref{eq:sparse-output} gives $\hat{o} \, (Z_{\mathcal{A}} + \hat{Z}_{\mathcal{E}}) = N_{\mathcal{A}} + \hat{N}_{\mathcal{E}}$. Substituting $\hat{o} Z_{\mathcal{A}} = N_{\mathcal{A}} + \hat{N}_{\mathcal{E}} - \hat{o} \hat{Z}_{\mathcal{E}}$ into $Z (\hat{o} - o) = \hat{o} Z - N(q)$, we obtain
\[
Z (\hat{o} - o) = (\hat{N}_{\mathcal{E}} - N_{\mathcal{E}}) - \hat{o} \, (\hat{Z}_{\mathcal{E}} - Z_{\mathcal{E}}) - (N_{\mathcal{O}} - \hat{o} Z_{\mathcal{O}}) .
\]
For each $j \in \mathcal{E}(q)$, we have $\hat{N}_j = \hat{Z}_j \bar{v}_j$ and $N_j = Z_j \bar{v}_j + R_j$, which gives
\[
(\hat{N}_j - N_j) - \hat{o} \, (\hat{Z}_j - Z_j) = -(Z_j - \hat{Z}_j)(\bar{v}_j - \hat{o}) - R_j .
\]
In addition, $N_{\mathcal{O}} - \hat{o} Z_{\mathcal{O}} = \sum_{i \in \mathcal{O}} e^{\langle q, k_i \rangle} (v_i - \hat{o})$. Summing over $j \in \mathcal{E}(q)$ and dividing by $Z$ gives~\eqref{eq:output-decomp}. The bound follows from the triangle inequality and from $Z \ge Z_{\mathcal{A}}$, which holds because every term of $Z$ is positive. This completes the proof.
\end{proof}

\textbf{Bias of the centroid.} We now characterize the centroid~\eqref{eq:centroid}. For a key $k_i \in C_j$, let $a_i = \langle \hat{m}_i, \Sigma_\rho^{1/2} (k_i - c_j) \rangle$ denote its residual along its axis, so that $\gamma s_i a_i^2$ is the second term of the cost~\eqref{eq:cost}. Let $\bar{k}_j = \frac{1}{n_j} \sum_{i \in C_j} k_i$ denote the mean of the keys of $C_j$, let $\pi_j = \frac{1}{n_j} \sum_{i \in C_j} s_i$ denote their average importance, and let $T_j = \frac{1}{n_j} \sum_{i \in C_j} \gamma s_i a_i^2$ denote the average target term of the cluster.

\begin{proposition}[Bias of the centroid] \label{prop:centroid-bias}
Let $c_j$ solve~\eqref{eq:centroid} for the keys of $C_j$. Then
\[
c_j - \bar{k}_j = \frac{\gamma}{n_j} \Sigma_\rho^{-1/2} \sum_{i \in C_j} s_i a_i \hat{m}_i, \qquad \bar{x}_j(q) = -\frac{\gamma}{n_j} \sum_{i \in C_j} s_i a_i \big\langle \hat{m}_i, \Sigma_\rho^{-1/2} q \big\rangle ,
\]
where $\bar{x}_j(q) = \langle q, \bar{k}_j - c_j \rangle$ is the average residual logit of Appendix~\ref{app:estimate-error}. Moreover, for every query distribution $Q'$ whose second moment lies in $\mathcal{U}$,
\begin{equation} \label{eq:bias-bound}
\E_{q \sim Q'} \big[ \bar{x}_j(q)^2 \big] \le \| c_j - \bar{k}_j \|_{\Sigma_\rho}^2 \le \gamma \pi_j T_j \le \frac{\gamma^2 \pi_j}{n_j} \sum_{i \in C_j} \| k_i - c_j \|_{\Sigma_\rho}^2 .
\end{equation}
\end{proposition}

The centroid of SIEVE thus moves away from the mean only along the axes of the important keys of its cluster, by an amount proportional to their residuals along these axes. It coincides with the mean when $\gamma = 0$ or when no key of the cluster is important. By Appendix~\ref{app:estimate-error}, the signed error of the estimate decomposes as $\log \frac{Z_j}{\hat{Z}_j} = \bar{x}_j(q) + \epsilon_j(q)$, where $\log(1 + \frac{1}{2} e^{-2 \delta(q)} \tilde{D}_j) \le \epsilon_j(q) \le \frac{1}{2} e^{2 \delta(q)} \tilde{D}_j$. The second-order term $\epsilon_j(q)$ is nonnegative, as for the mean centroid. The first-order term $\bar{x}_j(q)$ has a sign that depends on the query, and the bound~\eqref{eq:bias-bound} controls its mean square by the average target term of the cluster, weighted by the share $\pi_j$ of important keys. When the important keys lie above the centroid along their axes, so that $a_i > 0$, the queries aligned with these axes make $\bar{x}_j(q)$ negative. These queries thus receive a larger estimate, which counters the underestimation of the mean centroid.

\begin{proof}[Proof of Proposition~\ref{prop:centroid-bias}]
Write $\tilde{k}_i = \Sigma_\rho^{1/2} (k_i - \bar{k})$ and $\tilde{c}_j = \Sigma_\rho^{1/2} (c_j - \bar{k})$ as in Section~\ref{sec:method-weight}, so that $a_i = \langle \hat{m}_i, \tilde{k}_i - \tilde{c}_j \rangle$. Expanding $G_j \tilde{c}_j$ in~\eqref{eq:centroid} and rearranging terms, we have
\[
n_j \tilde{c}_j - \sum_{i \in C_j} \tilde{k}_i = \gamma \sum_{i \in C_j} s_i \big( \langle \hat{m}_i, \tilde{k}_i \rangle - \langle \hat{m}_i, \tilde{c}_j \rangle \big) \hat{m}_i = \gamma \sum_{i \in C_j} s_i a_i \hat{m}_i .
\]
The left-hand side equals $n_j \Sigma_\rho^{1/2} (c_j - \bar{k}_j)$, which gives the expression of $c_j - \bar{k}_j$. Writing $\bar{x}_j(q) = \langle \Sigma_\rho^{-1/2} q, \Sigma_\rho^{1/2} (\bar{k}_j - c_j) \rangle$ then gives the expression of $\bar{x}_j(q)$.

For~\eqref{eq:bias-bound}, let $r = c_j - \bar{k}_j$ and let $\Sigma'$ denote the second moment of $Q'$. Linearity of the expectation gives $\E_{q \sim Q'}[\bar{x}_j(q)^2] = \tr(\Sigma' r r^\top)$, and Lemma~\ref{lem:worst-case} with $M = r r^\top$ bounds this quantity by $\tr(\Sigma_\rho r r^\top) = \| r \|_{\Sigma_\rho}^2$. Since the axes $\hat{m}_i$ have unit norm, the triangle inequality and the Cauchy--Schwarz inequality give
\[
\| r \|_{\Sigma_\rho} = \frac{\gamma}{n_j} \Big\| \sum_{i \in C_j} s_i a_i \hat{m}_i \Big\|_2 \le \frac{\gamma}{n_j} \sum_{i \in C_j} \sqrt{s_i} \cdot \sqrt{s_i} \, |a_i| \le \frac{\gamma}{n_j} \Big( \sum_{i \in C_j} s_i \Big)^{1/2} \Big( \sum_{i \in C_j} s_i a_i^2 \Big)^{1/2} ,
\]
whose square equals $\gamma \pi_j T_j$. Finally, $s_i \le 1$, and $|a_i| \le \| \tilde{k}_i - \tilde{c}_j \|_2 = \| k_i - c_j \|_{\Sigma_\rho}$ by the Cauchy--Schwarz inequality, so $T_j \le \frac{\gamma}{n_j} \sum_{i \in C_j} \| k_i - c_j \|_{\Sigma_\rho}^2$. This completes the proof.
\end{proof}

\textbf{Ranking.} We now prove Proposition~\ref{prop:ranking}.

\begin{proof}[Proof of Proposition~\ref{prop:ranking}]
Fix a query $q$, and suppose that $k_i \in C_j$ is lost with margin $t$. The index loads the clusters in decreasing order of their centroid logits, so every cluster whose centroid logit exceeds $\theta(q)$ is loaded in full. Since $k_i \notin \mathcal{S}(q)$, the cluster $C_j$ is either not loaded or is the last cluster, loaded in part. In both cases $\langle q, c_j \rangle \le \theta(q)$, which gives
\[
x_i(q) = \langle q, k_i \rangle - \langle q, c_j \rangle \ge \theta(q) + t - \theta(q) = t .
\]
The event that $k_i$ is lost with margin $t$ is therefore contained in the event $x_i(q)^2 \ge t^2$. Markov's inequality then yields
\[
\Pr_{q \sim Q'} \big[ k_i \text{ is lost with margin } t \big] \le \frac{\E_{q \sim Q'}[x_i(q)^2]}{t^2} .
\]
As in the proof of Proposition~\ref{prop:centroid-bias}, Lemma~\ref{lem:worst-case} with $M = (k_i - c_j)(k_i - c_j)^\top$ bounds the numerator by $\| k_i - c_j \|_{\Sigma_\rho}^2$, which is the bound of Proposition~\ref{prop:ranking}. Summing over the keys and using the linearity of the expectation gives the bound on the expected number of lost keys. This completes the proof.
\end{proof}

The bound of Proposition~\ref{prop:ranking} averages over all queries, whereas the target term of Section~\ref{sec:method-weight} concerns the queries that attend to a key. Under the Gaussian model of that section, these queries follow the distribution $Q_i$ obtained by reweighting $\mathcal{N}(\mu, \Sigma_{0,\rho})$ by $e^{\langle q, k_i - \bar{k} \rangle}$. The next corollary bounds the ranking failure of $k_i$ under $Q_i$ by its assignment cost.

\begin{corollary}[Ranking failure under the attending queries] \label{cor:ranking-target}
Let $k_i \in C_j$ with $s_i > 0$, let $t > 0$, and let $L_i = \| \Sigma_\rho^{-1/2} m_i \|_2$. Then
\[
\Pr_{q \sim Q_i} \big[ k_i \text{ is lost with margin } t \big] \le \frac{L_i^2 a_i^2 + \| k_i - c_j \|_{\Sigma_\rho}^2}{t^2} \le \max\Big\{ 1, \frac{L_i^2}{\gamma s_i} \Big\} \frac{\mathrm{cost}(k_i, c_j)}{t^2} .
\]
\end{corollary}

\begin{proof}[Proof of Corollary~\ref{cor:ranking-target}]
Completing the square shows that $Q_i$ is the Gaussian distribution $\mathcal{N}(m_i, \Sigma_{0,\rho})$, with $m_i$ as in Section~\ref{sec:method-weight}. For $r = k_i - c_j$, we thus have $\E_{q \sim Q_i}[x_i(q)^2] = \langle m_i, r \rangle^2 + r^\top \Sigma_{0,\rho} r$. The first term equals $\langle \Sigma_\rho^{-1/2} m_i, \Sigma_\rho^{1/2} r \rangle^2 = L_i^2 a_i^2$ by the definition of $\hat{m}_i$. The second term is at most $\| r \|_{\Sigma_\rho}^2$, because $\Sigma_{0,\rho} = \Sigma_\rho - \mu \mu^\top \preceq \Sigma_\rho$. The containment and Markov's inequality in the proof of Proposition~\ref{prop:ranking} hold for any distribution of $q$, which gives the first inequality. For the second inequality, let $\kappa_i = \max\{1, L_i^2 / (\gamma s_i)\}$. Then $L_i^2 a_i^2 \le \kappa_i \gamma s_i a_i^2$ and $\| r \|_{\Sigma_\rho}^2 \le \kappa_i \| r \|_{\Sigma_\rho}^2$, and the sum of the two right-hand sides is $\kappa_i \, \mathrm{cost}(k_i, c_j)$ by~\eqref{eq:cost}. This completes the proof.
\end{proof}

The target term thus plays the role of the exact second moment of the residual logit under the queries that attend to $k_i$, with the weight $\gamma s_i$ in place of $L_i^2$. Appendix~\ref{app:method-details} explains why we bound this weight rather than use $L_i^2$ itself. The corollary relies on the Gaussian model, whose accuracy against the decoding queries is measured in Table~\ref{tab:app-gauss}.

\section{Details of SIEVE}
\label{app:method-details}

\textbf{Design choices of the target term.} The Gaussian model of Section~\ref{sec:method-weight} serves only to give the importance and the axis in closed form. Among the distributions with mean $\mu$ and second moment $\Sigma_\rho$, it has the largest entropy. The importance $\omega_i$ is an expectation of an exponential, so its magnitude is governed by the tail of the logit, which the Gaussian model does not capture. The queries are indeed heavier-tailed than the model: Appendix~\ref{app:moments} finds that $0.27\%$ to $0.43\%$ of the pairs of query and residual have a squared residual logit ten times larger than predicted, against $0.16\%$ for Gaussian queries. We therefore use $\omega_i$ only through its position relative to the median of the segment, and the saturation of $s_i$ at $1$ bounds the influence of any error in its magnitude. The axis $m_i$ is the gradient of $\log \omega_i$ with respect to $k_i$, and it equals $q$ itself for the single query of Example~\ref{ex:dilution}, where $\langle q, k_1 - c_1 \rangle = x_1$. We normalize the axis in the whitened space rather than weight it by $\| \Sigma_\rho^{-1/2} m_i \|_2^2$, since this length grows with $\| k_i - \bar{k} \|$ and would make the ratio between the penalties along and across the axis unbounded.

\textbf{Accuracy of the Gaussian model.} We compare the importance and the axis of the Gaussian model with their empirical counterparts over the decoding queries $q_1, \ldots, q_T$,
\[
w_i = \frac{1}{T} \sum_{t=1}^{T} e^{\langle q_t, k_i - \bar{k} \rangle}, \qquad \bar{m}_i = \frac{\sum_{t=1}^{T} e^{\langle q_t, k_i - \bar{k} \rangle} \, q_t}{\sum_{t=1}^{T} e^{\langle q_t, k_i - \bar{k} \rangle}},
\]
on the prompts of Appendix~\ref{app:moments}. Table~\ref{tab:app-gauss} reports four quantities for each prompt, layer, and key-value head. The first is the rank correlation between $\log \omega_i$ and $\log w_i$, and the second is the share of keys that fall on the same side of the segment median under both. The third is the absolute difference $|\log \omega_i - \log w_i|$, and the fourth is the cosine between the whitened axes $\Sigma_\rho^{-1/2} m_i$ and $\Sigma_\rho^{-1/2} \bar{m}_i$, averaged over the keys with $s_i > 0$ with the weights $s_i$.

\begin{table}[H]
\centering
\caption{Accuracy of the Gaussian model against the decoding queries on RULER at $32$K. The first two columns give the median and the interquartile range, the third gives the median and the $99$th percentile, and the last gives the interquartile range. MK3 is \texttt{niah\_multikey\_3}.}
\label{tab:app-gauss}
\setlength{\tabcolsep}{4pt}
\renewcommand{\arraystretch}{1.15}
\footnotesize
\resizebox{\linewidth}{!}{
\begin{tabular}{ll cccc}
\toprule
Model & Task & Rank correlation & Same side of the median & $|\log \omega_i - \log w_i|$ & Axis cosine \\
\midrule
\multirow{2}{*}{Qwen3-4B-Instruct-2507} & CWE & $0.855$ [$0.746$, $0.922$] & $0.836$ [$0.775$, $0.884$] & $0.79$ / $5.4$ & [$0.833$, $0.913$] \\
 & MK3 & $0.826$ [$0.610$, $0.919$] & $0.817$ [$0.701$, $0.882$] & $0.87$ / $6.7$ & [$0.852$, $0.912$] \\
\midrule
\multirow{2}{*}{Llama-3.1-8B-Instruct} & CWE & $0.887$ [$0.800$, $0.930$] & $0.857$ [$0.805$, $0.890$] & $0.66$ / $4.0$ & [$0.745$, $0.866$] \\
 & MK3 & $0.820$ [$0.609$, $0.901$] & $0.818$ [$0.721$, $0.869$] & $0.86$ / $6.4$ & [$0.720$, $0.838$] \\
\bottomrule
\end{tabular}}
\end{table}

The Gaussian model ranks the keys well. The rank correlation has a median of $0.82$ to $0.89$, and $82\%$ to $86\%$ of the keys fall on the same side of the median, against $50\%$ for a random ranking. Its magnitudes, in contrast, are unreliable in the tail. The difference of the log-importances has a median of $0.66$ to $0.87$, about a factor of two, but a $99$th percentile of $4.0$ to $6.7$, a factor of $55$ to $800$. The design of $s_i$ accounts for this behavior, since it uses $\omega_i$ only relative to the median and saturates above it. The axis of the model is also well aligned with the empirical axis. In three quarters of the heads, their cosine exceeds $0.83$ on Qwen3-4B-Instruct-2507 and $0.72$ on Llama-3.1-8B-Instruct, against about $\frac{1}{\sqrt{d}} \approx 0.09$ for two random directions.

\textbf{Conjugate gradient.} Forming and factoring the $d \times d$ matrix $G_j$ would cost $O(d^3)$ per cluster. Conjugate gradient only needs products with $G_j$, each of cost $O(n_j d)$. Since $s_i \le 1$, the eigenvalues of $G_j$ lie in $[n_j, (1 + \gamma) n_j]$, so its condition number satisfies $\kappa_j \le 1 + \gamma$. After $t$ iterations, the error in the norm induced by $G_j$ is reduced by at least the factor $2 \big( \frac{\sqrt{\kappa_j} - 1}{\sqrt{\kappa_j} + 1} \big)^t$~\citep[Section~5.1]{nocedal2006numerical}, which is below $10^{-3}$ for $\gamma = 2$ and $t = 6$.

\textbf{Estimate with the centroid of SIEVE.} Since the centroid~\eqref{eq:centroid} is not the mean, the residual logits of a cluster no longer sum to zero. The bound~\eqref{eq:mass-error} then holds for $\log \frac{Z_j}{\hat{Z}_j} - \bar{x}_j(q)$, where $\bar{x}_j(q)$ is the average residual logit of $C_j$, with $\delta(q)$ doubled and $D_j(q)$ replaced by the variance of the residual logits, as shown in Appendix~\ref{app:estimate-error}. The bounds~\eqref{eq:value-error} and~\eqref{eq:robust-dispersion} hold unchanged.

\textbf{Procedure.} Algorithm~\ref{alg:index} summarizes the construction of SIEVE for one segment of one attention head. The indexed region of the prompt is split into $16$ segments as in Section~\ref{sec:prelim-cluster}, each flush adds one segment of the $256$ new tokens, and each segment is clustered independently with one cluster per $16$ keys on average, and the centroids are initialized at evenly spaced keys. The per-key quantities $s_i$ and $\hat{m}_i$ are computed once before the iterations, so an assignment costs one whitened distance and one inner product per centroid. Every segment, whether built after prefill or at a flush, is clustered by Algorithm~\ref{alg:index} with the moments estimated at its construction, as described in Appendix~\ref{app:moments}. The free parameters are $\rho$ and $\gamma$, and their values, shared by all models and benchmarks, are given in Appendix~\ref{app:config}. Appendix~\ref{app:calibration} describes their calibration.

\begin{algorithm}[H]
\caption{Index construction of SIEVE for one segment of one attention head} \label{alg:index}
\begin{algorithmic}[1]
\STATE {\bfseries Input:} keys $\{k_i\}$ and values $\{v_i\}$ of the segment, query moments $\mu$ and $\Sigma$, number of clusters $m$, parameters $\rho$ and $\gamma$, number of iterations $L$
\STATE $\Sigma_\rho \leftarrow \Sigma + \frac{\rho}{d} (\tr \Sigma) I$, \quad $\Sigma_{0,\rho} \leftarrow \Sigma_\rho - \mu \mu^\top$, \quad $\bar{k} \leftarrow$ mean of $\{k_i\}$
\FOR{each key $k_i$}
\STATE $\tilde{k}_i \leftarrow \Sigma_\rho^{1/2} (k_i - \bar{k})$, \quad $\log \omega_i \leftarrow \langle \mu, k_i - \bar{k} \rangle + \frac{1}{2} \| k_i - \bar{k} \|_{\Sigma_{0,\rho}}^2$
\STATE $\tilde{m}_i \leftarrow \Sigma_\rho^{-1/2} \big( \mu + \Sigma_{0,\rho} (k_i - \bar{k}) \big)$, \quad $\hat{m}_i \leftarrow \frac{\tilde{m}_i}{\| \tilde{m}_i \|_2}$
\ENDFOR
\STATE $\tau \leftarrow$ median of $\{\log \omega_i\}$, \quad $s_i \leftarrow \max\{ \tanh(\frac{1}{2} (\log \omega_i - \tau)), 0 \}$ for all $i$
\STATE Initialize the centroids $\{\tilde{c}_j\}_{j=1}^{m}$ at evenly spaced keys
\FOR{$\ell = 1$ to $L$}
\STATE Assign each key $k_i$ to $\argmin_j \mathrm{cost}(k_i, c_j)$, with the cost~\eqref{eq:cost}
\STATE Update each $\tilde{c}_j$ by solving~\eqref{eq:centroid} with conjugate gradient
\ENDFOR
\STATE {\bfseries Output:} $n_j$, $c_j = \Sigma_\rho^{-1/2} \tilde{c}_j + \bar{k}$ and $n_j \bar{v}_j$ for $j = 1, \ldots, m$
\end{algorithmic}
\end{algorithm}

\section{Estimation of the Query Moments}
\label{app:moments}

Keys and queries are taken after the rotary position embedding. Each segment of the index is built at a position $P$, which is the length of the prompt for the segments built after prefill and the current position for a segment built at a flush, and it is read by queries issued after $P$. Let $R(p)$ denote the rotary matrix at position $p$. We keep the last $T_0$ queries of each query head before position $P$, pool the query heads that share a key-value head, and undo the rotation of each query at its own position, $\tilde{q} = R(p)^\top q_p$. Let $\tilde{\mu}$ and $\tilde{S}$ denote the mean and the second moment of these rotation-free queries. We place them at the next $W$ decoding positions by the mixture
\[
\mu = \frac{1}{W} \sum_{\delta = 1}^{W} R(P + \delta) \, \tilde{\mu}, \qquad \Sigma = \frac{1}{W} \sum_{\delta = 1}^{W} R(P + \delta) \, \tilde{S} \, R(P + \delta)^\top ,
\]
so that $r^\top \Sigma r$ is the average squared logit of a residual $r$ over the queries and the positions of the window. Both moments come from the same sample, so $\tilde{S} \succeq \tilde{\mu} \tilde{\mu}^\top$. Averaging this inequality over the positions and applying Jensen's inequality to the convex map $x \mapsto x x^\top$ gives $\Sigma \succeq \mu \mu^\top$, so the matrix $\Sigma_{0,\rho} = \Sigma - \mu \mu^\top + \rho \bar{\lambda} I$ of Section~\ref{sec:method-weight} is positive definite. We use $T_0 = 100$ and $W = 128$. Each segment keeps the moments with which it is built, and existing segments are not rebuilt when new moments are estimated.

\textbf{Quality of the estimate.} We measure how well $\Sigma_\rho$ predicts the residual logits of the queries that read the index. For a residual $r$ and a set of queries, we compare the realized and the predicted squared residual logit through the ratio
\[
R(r) = \frac{\frac{1}{T} \sum_{t=1}^{T} \langle q_t, r \rangle^2}{r^\top \Sigma_\rho r} ,
\]
where $q_1, \ldots, q_T$ are the queries of the set. We take the residuals $r = k_i - c_j$ of the partition of RetroInfer, so that the measurement does not depend on our objective. We use two sets of queries on $16$ prompts of CWE and of \texttt{niah\_multikey\_3} at $32$K: the decoding queries, and as a reference, the $100$ prefill queries that precede the estimation window, which the estimate does not use. Table~\ref{tab:app-moments} reports the share of residuals with $R(r) > 1$.

Without ridge, about half of the residuals have $R(r) > 1$, and the median of $\log_{10} R(r)$ lies between $-0.03$ and $-0.02$ in every setting, so the estimate is unbiased in the median. Decoding queries are no harder to predict than held-out prefill queries, with a share of $44\%$ to $46\%$ against $46\%$ to $54\%$. They also stay within the directions covered by the estimate. The mean of the decoding queries has a cosine of $0.92$ to $0.94$ with the estimated mean $\mu$, and only $2.3\%$ to $4.2\%$ of their energy lies in the subspace that holds the smallest $1\%$ of the trace of $\Sigma$, against $5.8\%$ to $7.2\%$ for the held-out prefill queries. The errors that matter come from a heavy tail: $0.27\%$ to $0.43\%$ of the pairs of query and residual have a squared residual logit ten times larger than predicted, against $0.16\%$ for Gaussian queries, on both sets. A small ridge removes this tail. The share of residuals with $R(r) > 1$ falls to $3\%$ to $6\%$ at $\rho = 1$, below $1\%$ at $\rho = 3$, and to zero at $\rho = 10$. Beyond this bulk, the decoding queries leave $1.2$ to $2.6$ times as many residuals with $R(r) > 1$ as the held-out prefill queries at $\rho = 1$, so their far tail is slightly heavier.

\begin{table}[H]
\centering
\caption{Quality of the estimate of the query moments on RULER at $32$K. The cosine compares the estimated mean $\mu$ with the mean $\mu_{\mathrm{dec}}$ of the decoding queries. The uncovered energy is the share of the energy of the queries, in percent, that lies in the subspace holding the smallest $1\%$ of the trace of the estimate $\Sigma$. The last five columns give the share of residuals, in percent, with $R(r) > 1$ for each value of the ridge $\rho$. MK3 is \texttt{niah\_multikey\_3}, and the held-out prefill queries are not used by the estimate.}
\label{tab:app-moments}
\setlength{\tabcolsep}{3pt}
\renewcommand{\arraystretch}{1.15}
\footnotesize
\resizebox{\linewidth}{!}{
\begin{tabular}{llcl c ccccc}
\toprule
 & & & & & \multicolumn{5}{c}{Share with $R(r) > 1$} \\
\cmidrule(lr){6-10}
Model & Task & $\cos(\mu, \mu_{\mathrm{dec}})$ & Queries & Uncovered energy & $\rho = 0$ & $\rho = 1$ & $\rho = 3$ & $\rho = 10$ & $\rho = 30$ \\
\midrule
\multirow{4}{*}{Qwen3-4B-Instruct-2507} & \multirow{2}{*}{CWE} & \multirow{2}{*}{$0.921$} & decoding & $3.7$ & $43.8$ & $3.9$ & $0.4$ & $0.0$ & $0.0$ \\
 &  &  & held-out prefill & $5.8$ & $48.3$ & $1.5$ & $0.1$ & $0.0$ & $0.0$ \\
 & \multirow{2}{*}{MK3} & \multirow{2}{*}{$0.929$} & decoding & $2.3$ & $45.8$ & $4.2$ & $0.4$ & $0.0$ & $0.0$ \\
 &  &  & held-out prefill & $6.9$ & $45.5$ & $2.3$ & $0.1$ & $0.0$ & $0.0$ \\
\midrule
\multirow{4}{*}{Llama-3.1-8B-Instruct} & \multirow{2}{*}{CWE} & \multirow{2}{*}{$0.935$} & decoding & $4.2$ & $43.7$ & $3.3$ & $0.1$ & $0.0$ & $0.0$ \\
 &  &  & held-out prefill & $7.2$ & $53.6$ & $2.8$ & $0.1$ & $0.0$ & $0.0$ \\
 & \multirow{2}{*}{MK3} & \multirow{2}{*}{$0.922$} & decoding & $2.4$ & $46.1$ & $6.0$ & $0.6$ & $0.0$ & $0.0$ \\
 &  &  & held-out prefill & $6.9$ & $46.8$ & $2.8$ & $0.1$ & $0.0$ & $0.0$ \\
\bottomrule
\end{tabular}}
\end{table}

\textbf{Distance from the Euclidean metric.} The metric of SIEVE differs from the Euclidean distance only through the spread of the eigenvalues of $\Sigma_\rho$. Table~\ref{tab:metric-spread} gives, for the offline law of Appendix~\ref{app:noquestion} computed for each model, the share of the query energy along the leading directions of $\Sigma$, and the weight of each direction in $\Sigma_\rho$ at $\rho = 10$ relative to the median direction, which is one for every direction under the Euclidean metric. The mean query carries $60\%$ to $69\%$ of the energy and keeps a weight of $8.5$ to $9.6$, three further directions keep weights between $1.2$ and $2.0$, and the ridge flattens the others. The metric is therefore the identity plus a low-rank boost, which is the shape that the concentration of the queries calls for. The difference between SIEVE and Euclidean $k$-means in Table~\ref{tab:noquestion-paired} comes mostly from the target term: the robust metric alone lowers the estimation error from $63.2$ to $59.8$, and the target term lowers it further to $43.1$ (Table~\ref{tab:ablation}).

\begin{table}[H]
\centering
\caption{Spread of the metric at $\rho = 10$, for the offline query law of each model. For each leading direction of $\Sigma$, the share is the fraction of the query energy along it, in percent, and the weight is its eigenvalue in $\Sigma_\rho$ divided by the median eigenvalue of $\Sigma_\rho$. Each entry is the median over layers and key-value heads. Only the mean query direction carries a large weight.}
\label{tab:metric-spread}
\setlength{\tabcolsep}{5pt}
\renewcommand{\arraystretch}{1.15}
\footnotesize
\begin{tabular}{l cc cc cc}
\toprule
 & \multicolumn{2}{c}{Qwen3-4B-Instruct-2507} & \multicolumn{2}{c}{Llama-3.1-8B-Instruct} & \multicolumn{2}{c}{DeepSeek-R1-Distill-Llama-8B} \\
\cmidrule(lr){2-3}\cmidrule(lr){4-5}\cmidrule(lr){6-7}
Direction & Share & Weight & Share & Weight & Share & Weight \\
\midrule
$1$, mean query & $60$ & $8.5$ & $65$ & $9.2$ & $69$ & $9.6$ \\
$2$ & $7$ & $1.9$ & $8$ & $2.0$ & $7$ & $1.9$ \\
$3$ & $4$ & $1.5$ & $5$ & $1.6$ & $4$ & $1.5$ \\
$4$ & $1.9$ & $1.2$ & $2.2$ & $1.3$ & $1.8$ & $1.2$ \\
\bottomrule
\end{tabular}
\end{table}

\section{Choice of the Hyperparameters}
\label{app:calibration}

SIEVE has two free parameters, the ridge $\rho$ and the weight $\gamma$ of the target term. This appendix reports the sweep from which we chose $\rho$ on held-out samples, and then verifies both choices with a calibration that uses no task data.

\textbf{Sweep of the ridge.} Table~\ref{tab:app-rho} reports the sweep from which we chose $\rho$, varying $\rho$ with every other component of SIEVE fixed, in the stress setting of Section~\ref{sec:ablation}. This sweep uses $100$ samples per subtask that we generate with a different seed of the RULER generator, independently of the samples of the evaluation. The ridge trades aggregation for retrieval. Without it, \texttt{niah\_multikey\_3} drops to $65.0$, although CWE reaches $78.5$. Small values recover most of this loss, with $97.0$ at $\rho = 1$ and $99.0$ at $\rho = 3$. From $\rho = 5$ on, \texttt{niah\_multikey\_3} is solved on every sample, and CWE stays between $74.4$ and $73.2$ up to $\rho = 10$ before it falls to $69.9$ at $\rho = 30$. On a failing sample at small $\rho$, the needle falls into a cluster of about $20$ unrelated keys in the head that copies it, and the score of this cluster drops below the budget. This value thus lies inside the region where \texttt{niah\_multikey\_3} is solved rather than at its boundary, and we keep it fixed across models, context lengths, and benchmarks.

\begin{table}[H]
\centering
\caption{Accuracy ($\uparrow$) of SIEVE for each value of the ridge $\rho$, on Qwen3-4B-Instruct-2507 at $32$K with $B = 128$. The shaded column is the value used in all experiments.}
\label{tab:app-rho}
\setlength{\tabcolsep}{5pt}
\renewcommand{\arraystretch}{1.15}
\footnotesize
\begin{tabular}{l ccccc>{\columncolor{gray!10}}cc}
\toprule
Task & $\rho = 0$ & $\rho = 1$ & $\rho = 3$ & $\rho = 5$ & $\rho = 7$ & $\rho = 10$ & $\rho = 30$ \\
\midrule
CWE & $78.5$ & $\mathbf{80.6}$ & $76.6$ & $74.4$ & $74.0$ & $73.2$ & $69.9$ \\
\texttt{niah\_multikey\_3} & $65.0$ & $97.0$ & $99.0$ & $\mathbf{100.0}$ & $\mathbf{100.0}$ & $\mathbf{100.0}$ & $\mathbf{100.0}$ \\
\bottomrule
\end{tabular}
\end{table}

\textbf{Ridge under drift.} The measurement of Appendix~\ref{app:moments} concerns the queries that read an index right after it is built, and at that point a ridge of $\rho = 3$ already removes almost all underestimation. An index is read for the rest of the generation, however, and the ridge must keep the metric valid while the queries drift away from the moments from which the index was built, which is the role of the uncertainty set of Lemma~\ref{lem:worst-case}. The calibration below therefore reads each index long after it is built.

\textbf{Calibration protocol.} We verify the two free parameters of SIEVE post hoc, without task data, on ten documents of $64$K tokens from ProLong~\citep{gao2025train} and with Qwen3-8B, which we do not evaluate. For each document, we build the index of a segment at its start and read it with the queries at its end, $64$K positions later. We first vary the ridge $\rho$ with $\gamma = 0$, and then vary the weight $\gamma$ of the target term with $\rho = 10$. The two parameters call for different measures. The ridge only changes the metric that forms the clusters, so we measure its effect on the ranking. The underestimation rate is the share of residuals $r = k_i - c_j$ of the partition of RetroInfer with $r^\top S r > r^\top \Sigma_\rho r$, where $S$ is the second moment of the queries that read the index. The gain is the attention mass of the segment retrieved by the top $2$ of its $16$ clusters, ranked by centroid logit, minus the same quantity for the isotropic metric $\Sigma = I$. The target term also moves the centroids and thus changes the estimate, so we measure its effect by the relative L2 error of the attention output, which accounts for both the ranking and the estimate by Lemma~\ref{lem:output-decomp}. We repeat both calibrations on the two models that we evaluate.

\begin{table}[H]
\centering
\caption{Calibration of the ridge on ten ProLong documents of $64$K tokens, for an index read $64$K positions after it is built. Qwen3-8B is not evaluated elsewhere in the paper. Bold indicates the best value of each row. The underestimation vanishes at $\rho = 10$ on every model.}
\label{tab:ridge-calib}
\setlength{\tabcolsep}{5pt}
\renewcommand{\arraystretch}{1.15}
\footnotesize
\begin{tabular}{ll ccccc}
\toprule
Model & Metric & $\rho = 1$ & $\rho = 4$ & $\rho = 7$ & $\rho = 10$ & $\rho = 13$ \\
\midrule
\multirow{2}{*}{Qwen3-8B} & Underestimation rate (\%, $\downarrow$) & $25.7$ & $4.7$ & $0.7$ & $\mathbf{0.0}$ & $\mathbf{0.0}$ \\
 & Gain over isotropic ($\uparrow$) & $0.2$ & $0.7$ & $1.2$ & $\mathbf{1.9}$ & $1.8$ \\
\midrule
\multirow{2}{*}{Qwen3-4B-Instruct-2507} & Underestimation rate (\%, $\downarrow$) & $18.9$ & $5.6$ & $0.4$ & $\mathbf{0.0}$ & $\mathbf{0.0}$ \\
 & Gain over isotropic ($\uparrow$) & $-1.2$ & $0.7$ & $1.1$ & $\mathbf{1.5}$ & $1.3$ \\
\midrule
\multirow{2}{*}{Llama-3.1-8B-Instruct} & Underestimation rate (\%, $\downarrow$) & $21.3$ & $6.2$ & $0.6$ & $\mathbf{0.0}$ & $\mathbf{0.0}$ \\
 & Gain over isotropic ($\uparrow$) & $1.0$ & $1.7$ & $\mathbf{2.1}$ & $2.0$ & $1.7$ \\
\bottomrule
\end{tabular}
\end{table}

\begin{table}[H]
\centering
\caption{Calibration of the weight $\gamma$ of the target term with $\rho = 10$, in the setting of Table~\ref{tab:ridge-calib}. Each entry is the relative L2 error of the attention output, in percent. Bold indicates the lowest error of each row. On the calibration model, the error is flat for $\gamma$ between $1$ and $4$.}
\label{tab:gamma-calib}
\setlength{\tabcolsep}{5pt}
\renewcommand{\arraystretch}{1.15}
\footnotesize
\begin{tabular}{l cccccc}
\toprule
Model & $\gamma = 0$ & $\gamma = 0.5$ & $\gamma = 1$ & $\gamma = 2$ & $\gamma = 4$ & $\gamma = 8$ \\
\midrule
Qwen3-8B & $8.1$ & $7.6$ & $\mathbf{5.6}$ & $5.7$ & $5.8$ & $6.5$ \\
Qwen3-4B-Instruct-2507 & $9.5$ & $9.2$ & $7.1$ & $6.5$ & $6.3$ & $\mathbf{6.2}$ \\
Llama-3.1-8B-Instruct & $8.7$ & $7.8$ & $\mathbf{7.2}$ & $7.4$ & $7.3$ & $8.2$ \\
\bottomrule
\end{tabular}
\end{table}

\textbf{Calibration results.} On Qwen3-8B, the underestimation rate falls from $25.7\%$ at $\rho = 1$ to zero at $\rho = 10$, and the gain over the isotropic metric is largest at $\rho = 10$ (Table~\ref{tab:ridge-calib}). With this ridge, the target term lowers the output error from $8.1\%$ at $\gamma = 0$ to between $5.6\%$ and $5.8\%$ for $\gamma$ from $1$ to $4$, before it rises again at $\gamma = 8$ (Table~\ref{tab:gamma-calib}). The value $\gamma = 2$, which we chose on held-out samples, lies in the middle of this plateau, where the differences are at most $0.2$ point. The two models that we evaluate agree with both choices. At $\rho = 10$, the underestimation vanishes, and the gain is the largest on Qwen3-4B-Instruct-2507 and within $0.1$ point of the largest on Llama-3.1-8B-Instruct. At $\gamma = 2$, the output error is within $0.3$ point of the lowest on both models, whereas the minimizer on Qwen3-8B, $\gamma = 1$, is $0.9$ point worse on Qwen3-4B-Instruct-2507. Appendix~\ref{app:drift} shows that $\rho = 10$ also keeps the metric valid over reasoning traces of up to $32$K tokens.

\section{Query Geometry Across Regimes}
\label{app:query-geometry}

\textbf{Setup.} We measure the query geometry of Section~\ref{sec:method-limits} in three regimes that differ in how the decoding queries arise. In the first, the model continues natural text from the ProLong pretraining mixture~\citep{gao2025train}, with no question anywhere. In the second, the model answers the questions of LongBench~\citep{bai2024longbench} over real documents, with the prompt templates and the middle truncation of its protocol. In the third, the model answers one prompt from each of eight RULER tasks~\citep{hsieh2024ruler}. Each regime has eight prompts of $32$K tokens. The decoding queries are generated greedily for up to $256$ tokens, and the question regimes stop at the end-of-sequence token after at least $16$ tokens. We take the queries after the rotary embedding, scale them by $\frac{1}{\sqrt{d}}$, and pool the four query heads of each key-value head. We compute one second moment $\Sigma = \E[q q^\top]$ per prompt, layer and key-value head, for layers $4$, $12$, $20$ and $28$ of Qwen3-4B-Instruct-2507 and Llama-3.1-8B-Instruct. For the partition, we run the spherical $k$-means of RetroInfer on the centered keys of each prompt, with $16$ segments, $10$ iterations and one cluster per $16$ keys.

\textbf{Quantities.} For the spectrum, we report the share $\frac{\lambda_1}{\tr \Sigma}$ of the leading direction and the number $k_{90}$ of directions that hold $90\%$ of the trace. For the partition, we report three quantities per head. The first is the rank correlation between the angular distance $1 - \cos(k_i, c_j)$ and the expected squared residual logit $\| k_i - c_j \|_\Sigma^2$. The second is the spread of the residual logit within one decile of angular distance, measured as $\log_{10}$ of the ratio between its $95$th and $5$th percentiles and averaged over the deciles by the median. The third is the share of the residual energy $\sum_i \| k_i - c_j \|^2$ that lies in the subspace holding $90\%$ of the trace of $\Sigma$, together with the value $\frac{k_{90}}{d}$ that an isotropic residual would give.

\begin{figure}[H]
\centering
\includegraphics[width=\linewidth]{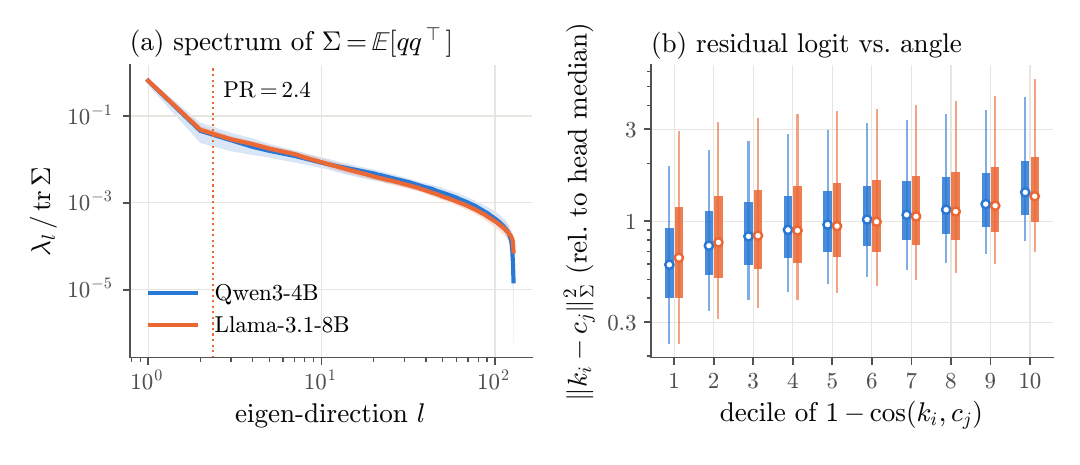}
\caption{Geometry of the decoding queries on continued natural text, for layers $4$, $12$, $20$ and $28$ of Qwen3-4B-Instruct-2507 and Llama-3.1-8B-Instruct. (a) Normalized spectrum of the query second moment $\Sigma$, with the median over heads and the interquartile range. (b) Expected squared residual logit $\| k_i - c_j \|_\Sigma^2$, relative to the median of its head, against the decile of the angular distance $1 - \cos(k_i, c_j)$, for the partition built by RetroInfer. Keys are sorted by their angular distance to their centroid and split into ten groups of equal size. The energy of the queries concentrates on the direction of the mean query, and keys at the same angular distance from their centroid have residual logits that differ by about an order of magnitude.}
\label{fig:query-geometry}
\end{figure}

\begin{table}[H]
\centering
\caption{Query geometry across models and regimes. Each entry is the median over prompts, layers and key-value heads, with the interquartile range in brackets. The spread is in orders of magnitude, and the isotropic share is $\frac{k_{90}}{d}$.}
\label{tab:query-geometry}
\setlength{\tabcolsep}{4pt}
\renewcommand{\arraystretch}{1.15}
\resizebox{\linewidth}{!}{
\begin{tabular}{llcccccc}
\toprule
Model & Regime & $\frac{\lambda_1}{\tr \Sigma}$ & $k_{90}$ & Rank corr. & Spread & Residual share & Isotropic share \\
\midrule
\multirow{3}{*}{Qwen3-4B-Instruct-2507} & ProLong & 0.64 [0.51, 0.73] & 30 [22, 39] & 0.47 [0.44, 0.54] & 0.74 [0.62, 0.86] & 0.32 [0.22, 0.41] & 0.23 [0.17, 0.30] \\
 & LongBench & 0.62 [0.53, 0.73] & 32.5 [19, 39] & 0.47 [0.42, 0.52] & 0.82 [0.68, 0.91] & 0.30 [0.19, 0.39] & 0.25 [0.15, 0.30] \\
 & RULER & 0.63 [0.54, 0.75] & 15 [10, 19] & 0.39 [0.35, 0.46] & 0.90 [0.78, 1.00] & 0.14 [0.09, 0.19] & 0.12 [0.08, 0.15] \\
\midrule
\multirow{3}{*}{Llama-3.1-8B-Instruct} & ProLong & 0.64 [0.59, 0.69] & 25 [20, 31] & 0.37 [0.33, 0.42] & 0.89 [0.75, 1.03] & 0.28 [0.20, 0.38] & 0.20 [0.16, 0.24] \\
 & LongBench & 0.65 [0.60, 0.71] & 22 [15, 28] & 0.37 [0.34, 0.41] & 0.92 [0.79, 1.07] & 0.24 [0.16, 0.33] & 0.17 [0.12, 0.22] \\
 & RULER & 0.67 [0.60, 0.73] & 12 [9, 16] & 0.34 [0.29, 0.40] & 0.95 [0.83, 1.10] & 0.12 [0.08, 0.18] & 0.09 [0.07, 0.12] \\
\bottomrule
\end{tabular}}
\end{table}

\begin{figure}[H]
\centering
\includegraphics[width=\linewidth]{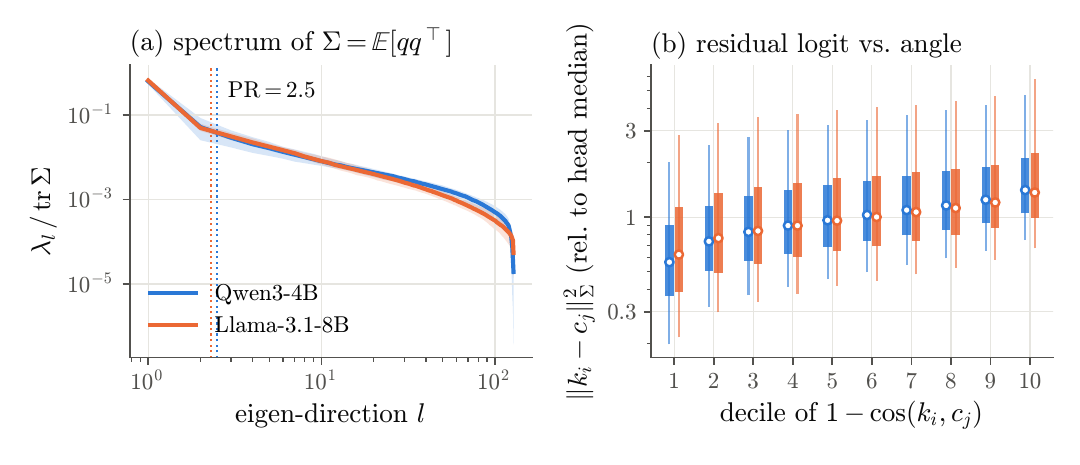}
\caption{Query geometry on LongBench, in the layout of Figure~\ref{fig:query-geometry}. (a) Normalized spectrum of $\Sigma$, with the median over heads and the interquartile range. (b) Expected squared residual logit, relative to the median of its head, against the decile of angular distance, for the partition of RetroInfer. We observe the same concentration and the same weak dependence on the angle as for continued natural text.}
\label{fig:query-geometry-longbench}
\end{figure}

\begin{figure}[H]
\centering
\includegraphics[width=\linewidth]{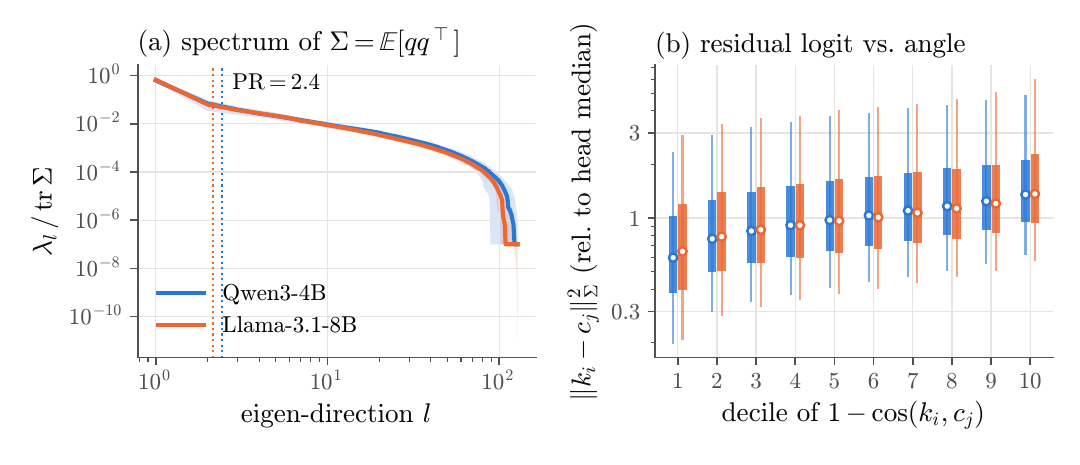}
\caption{Query geometry on RULER, in the layout of Figure~\ref{fig:query-geometry}. (a) Normalized spectrum of $\Sigma$, with the median over heads and the interquartile range. (b) Expected squared residual logit, relative to the median of its head, against the decile of angular distance, for the partition of RetroInfer. The leading direction keeps the same share as for continued natural text, while the short answers of RULER exercise fewer directions in the tail.}
\label{fig:query-geometry-ruler}
\end{figure}

\textbf{Results.} Figure~\ref{fig:query-geometry} shows the spectrum and the residual logits on continued natural text, and Table~\ref{tab:query-geometry} shows that the concentration of the spectrum is the same in all three regimes and for both models. The leading direction carries $62\%$ to $67\%$ of the trace, and its cosine with the mean query is at least $0.998$ at the median in every row. The number $k_{90}$ is smaller for RULER, whose answers are short and repetitive and therefore exercise fewer directions. The partition of RetroInfer shows the same pattern in every regime: the rank correlation stays between $0.34$ and $0.47$, the residual logits in one angular decile spread over about an order of magnitude, and the residual share exceeds the isotropic share. Figures~\ref{fig:query-geometry-longbench} and~\ref{fig:query-geometry-ruler} repeat Figure~\ref{fig:query-geometry} for the two question regimes. The concentration also varies across layers. For example, layer $20$ of Qwen3-4B-Instruct-2507 has a leading share of $0.47$ and $k_{90} = 41$ on ProLong, against $0.64$ and $30$ over all layers.

\section{On the Sparsity of Attention}
\label{app:sparsity}

Section~\ref{sec:prelim-sparse} relies on three properties of attention at decoding time: a small subset of tokens holds most of the attention mass, the attention sink and the recent window hold a large and stable share of it, and the dominant tokens change from one decoding step to the next. This appendix measures the three properties on the models of Section~\ref{sec:experiments}.

\textbf{Setup.} We use Qwen3-4B-Instruct-2507 and Llama-3.1-8B-Instruct on four regimes with contexts of $32$K tokens: continued natural text from the ProLong pretraining mixture~\citep{gao2025train}, the questions of LongBench~\citep{bai2024longbench}, and the retrieval and aggregation subtasks of RULER~\citep{hsieh2024ruler}. The decoding queries are generated greedily for up to $256$ tokens. For every decoding query and every query head, we compute the exact attention weights over the whole cache. We call the first $n_{\mathrm{sink}} = 32$ tokens the sink, the last $n_{\mathrm{win}} = 256$ tokens the recent window, and the remaining tokens the indexed region $\mathcal{X}$, as in Section~\ref{sec:experiments}. No generated token leaves the recent window within $256$ steps, so $\mathcal{P}$ stays empty.

\textbf{Quantities.} We measure three quantities per decoding query and head. The first is the share of the attention mass on the sink, the recent window, and the indexed region. The second is the concentration of the mass within the indexed region: the smallest fraction $\nu_{90}$ of the tokens of $\mathcal{X}$ that holds $90\%$ of the mass of $\mathcal{X}$, and the share of the mass of $\mathcal{X}$ held by its top tokens, for the budget fractions $\frac{1}{32}$, $\frac{1}{128}$ and $\frac{1}{256}$ of the context. The third is the stability of the dominant tokens: the fraction of the top-$B$ tokens of $\mathcal{X}$ at one decoding step that remain in the top-$B$ tokens $\Delta$ steps later.

\begin{table}[H]
\centering
\caption{Sparsity of attention at decoding time, for contexts of $32$K tokens, in percent. The three masses are shares of the total attention mass, averaged over decoding queries, layers, and query heads, so that they sum to $100$. The last two columns give the median over decoding queries, layers, and query heads, with the interquartile range in brackets, of $\nu_{90}$, the smallest fraction of the indexed region that holds $90\%$ of its mass, and of the share of the mass of the indexed region held by its top $\frac{1}{128}$ of the context.}
\label{tab:app-sparsity}
\setlength{\tabcolsep}{4pt}
\renewcommand{\arraystretch}{1.15}
\resizebox{\linewidth}{!}{
\begin{tabular}{llccccc}
\toprule
Model & Regime & Sink mass & Recent mass & Indexed mass & $\nu_{90}$ & Top-$\frac{1}{128}$ share \\
\midrule
\multirow{4}{*}{Qwen3-4B-Instruct-2507} & ProLong & $22.2$ & $34.9$ & $42.9$ & $2.69$ [$0.30$, $8.01$] & $79.2$ [$56.8$, $93.7$] \\
 & LongBench & $29.9$ & $42.2$ & $28.0$ & $2.27$ [$0.09$, $8.54$] & $82.4$ [$56.1$, $96.0$] \\
 & RULER, retrieval & $29.5$ & $38.7$ & $31.8$ & $2.74$ [$0.05$, $10.70$] & $81.9$ [$50.9$, $96.2$] \\
 & RULER, aggregation & $29.7$ & $42.3$ & $28.0$ & $4.35$ [$0.26$, $12.50$] & $74.0$ [$47.7$, $93.9$] \\
\midrule
\multirow{4}{*}{Llama-3.1-8B-Instruct} & ProLong & $53.5$ & $24.9$ & $21.6$ & $8.92$ [$4.78$, $14.30$] & $52.0$ [$41.2$, $65.6$] \\
 & LongBench & $53.0$ & $33.7$ & $13.3$ & $9.84$ [$5.33$, $15.90$] & $52.9$ [$40.8$, $67.2$] \\
 & RULER, retrieval & $53.8$ & $28.0$ & $18.2$ & $11.20$ [$5.47$, $18.50$] & $53.8$ [$38.7$, $70.8$] \\
 & RULER, aggregation & $49.2$ & $29.1$ & $21.7$ & $10.10$ [$2.48$, $20.10$] & $61.2$ [$38.4$, $84.8$] \\
\bottomrule
\end{tabular}}
\end{table}

\begin{figure}[H]
\centering
\includegraphics[width=\linewidth]{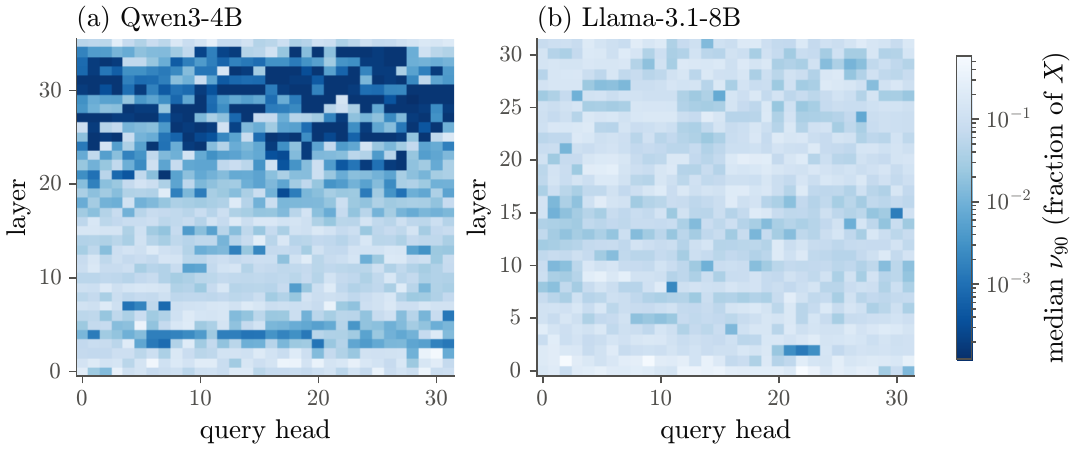}
\caption{Concentration $\nu_{90}$ of the attention mass within the indexed region, for every layer and query head, on continued natural text at $32$K tokens. (a) Qwen3-4B-Instruct-2507. (b) Llama-3.1-8B-Instruct. Each cell is the median over decoding queries, and darker cells indicate sparser heads.}
\label{fig:app-sparsity-heads}
\end{figure}

\begin{figure}[H]
\centering
\includegraphics[width=\linewidth]{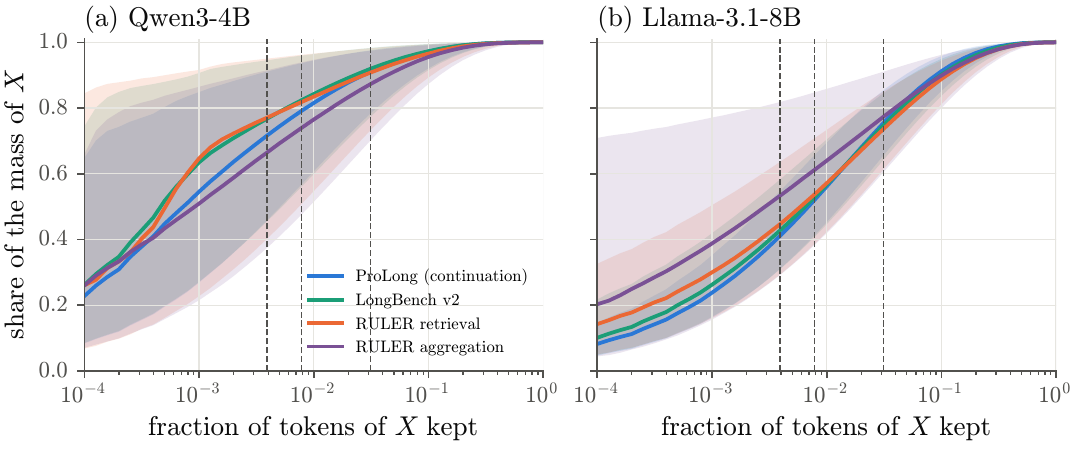}
\caption{Share of the attention mass of the indexed region held by its top tokens, against the fraction of tokens kept, for the four regimes. Each curve is the median over decoding queries, layers, and query heads, with the interquartile range shaded. The vertical lines mark the budget fractions $\frac{1}{32}$, $\frac{1}{128}$ and $\frac{1}{256}$ of the context.}
\label{fig:app-sparsity-curves}
\end{figure}

\begin{figure}[H]
\centering
\includegraphics[width=\linewidth]{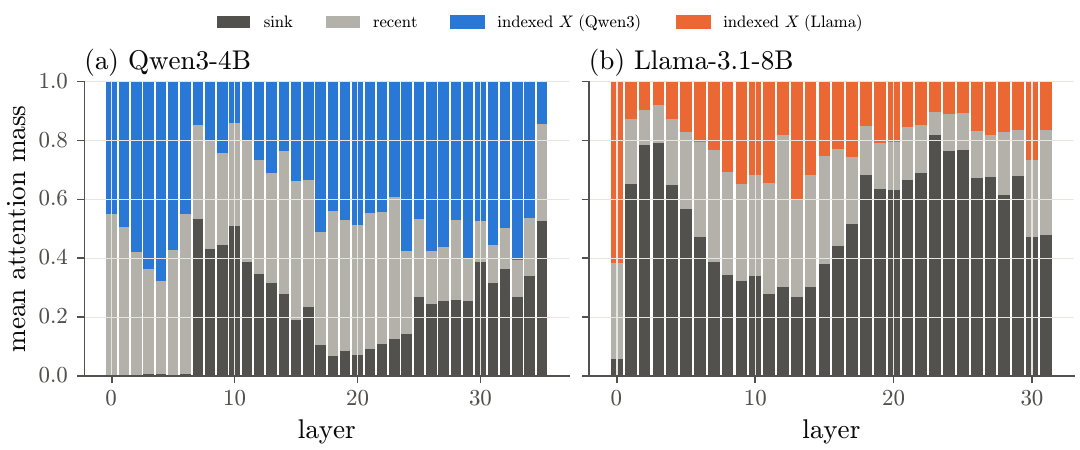}
\caption{Share of the attention mass on the sink, the recent window, and the indexed region, for every layer, on continued natural text at $32$K tokens. Each bar is the average over decoding queries and query heads, so that the three shares sum to one.}
\label{fig:app-sparsity-regions}
\end{figure}

\begin{figure}[H]
\centering
\includegraphics[width=\linewidth]{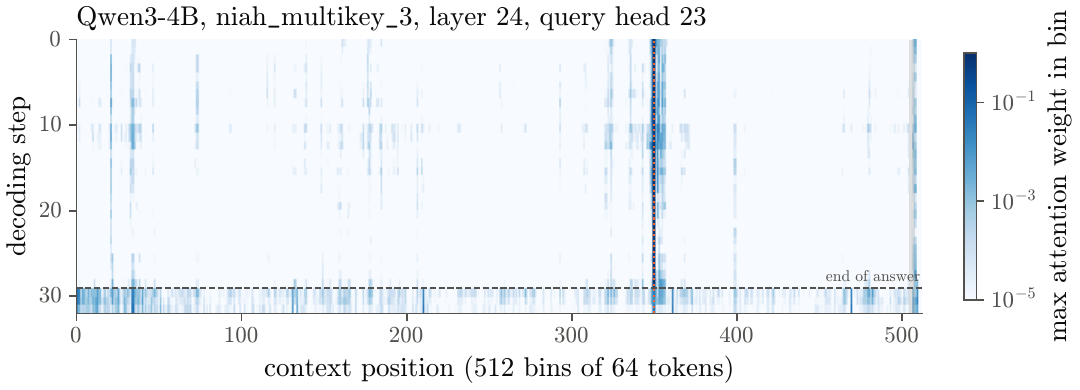}
\caption{Attention weights of one head over the positions of the context, for the first $32$ decoding steps of a \texttt{niah\_multikey\_3} prompt of $32$K tokens. The head is query head $23$ of layer $24$ of Qwen3-4B-Instruct-2507, which places the largest mass on the needle among all heads. The shaded bands mark the sink and the recent window.}
\label{fig:app-attention-map}
\end{figure}

\begin{figure}[H]
\centering
\includegraphics[width=\linewidth]{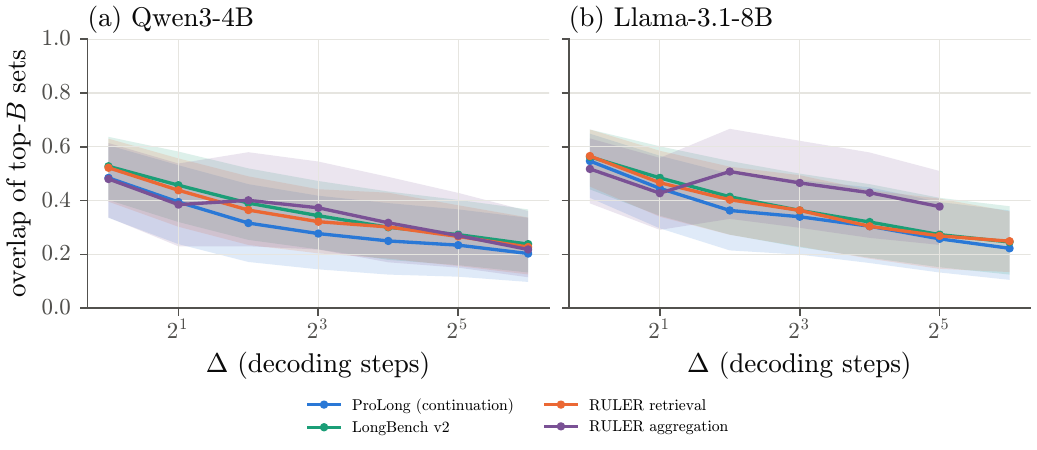}
\caption{Fraction of the top-$B$ tokens of the indexed region at one decoding step that remain in the top-$B$ tokens $\Delta$ steps later, for the budget $B = \frac{1}{128}$ of the context. Each curve is the median over decoding queries, layers, and query heads for one regime. The curves of RULER stop at $\Delta = 16$, since its answers are too short to measure longer gaps.}
\label{fig:app-sparsity-overlap}
\end{figure}

\textbf{Results.} The steady tokens hold most of the attention mass. On average over decoding queries, layers, and heads, the sink and the recent window together hold $57\%$ to $72\%$ of the mass on Qwen3-4B-Instruct-2507 and $78\%$ to $87\%$ on Llama-3.1-8B-Instruct, across the four regimes of Table~\ref{tab:app-sparsity}. The sink alone dominates many heads of Llama-3.1-8B-Instruct: its median mass exceeds one half in $49\%$ to $59\%$ of the heads, against $12\%$ to $24\%$ for Qwen3-4B-Instruct-2507. Figure~\ref{fig:app-sparsity-regions} shows how these shares vary across layers.

Within the indexed region, the mass concentrates on few tokens. The median of $\nu_{90}$ is $2.3\%$ to $4.4\%$ on Qwen3-4B-Instruct-2507 and $8.9\%$ to $11.2\%$ on Llama-3.1-8B-Instruct, and the top $\frac{1}{128}$ of the context holds $74\%$ to $82\%$ and $52\%$ to $61\%$ of the mass of the region, respectively. Qwen3-4B-Instruct-2507 is therefore markedly sparser, which is consistent with the smaller budget that it receives in Section~\ref{sec:exp-long-context}. The concentration also varies across layers and heads, as shown in Figure~\ref{fig:app-sparsity-heads}. In Qwen3-4B-Instruct-2507, it increases sharply with depth: the median of $\nu_{90}$ falls from about $10\%$ in the first layers to below $0.3\%$ between layers $25$ and $33$. In Llama-3.1-8B-Instruct, it stays between $5\%$ and $12\%$ after the first two layers. On Qwen3-4B-Instruct-2507, aggregation spreads the mass over more tokens than retrieval, with a median of $\nu_{90}$ of $4.4\%$ against $2.7\%$, whereas the two regimes are close on Llama-3.1-8B-Instruct.

The dominant tokens change during decoding. In the head of Figure~\ref{fig:app-attention-map}, the mass on the needle stays between $74\%$ and $100\%$ during the first $29$ decoding steps and falls below $3\%$ at the next three steps. Across heads, the top-$B$ tokens change quickly, as shown in Figure~\ref{fig:app-sparsity-overlap}. After one decoding step, the median overlap is $0.48$ to $0.57$ in every regime, so about half of the top-$B$ tokens are replaced at each step. After $16$ steps, it falls to $0.25$ to $0.32$, with the exception of aggregation on Llama-3.1-8B-Instruct at $0.43$. After $64$ steps, it reaches $0.20$ to $0.25$ on ProLong and LongBench, whose generations are long enough to measure this gap. The pattern is the same on both models, so the retrieved tokens must be selected anew at every step, as assumed in Section~\ref{sec:prelim-sparse}.

\section{Experimental Configuration}
\label{app:config}

This appendix lists the configuration of every model and benchmark in Section~\ref{sec:experiments}. All methods run in the same harness with the same forward pass, so the settings below apply to every method unless stated otherwise.

\textbf{Exact regions and budget.} Every method uses the layout of Section~\ref{sec:prelim-sparse}, with a sink of $n_{\mathrm{sink}} = 32$ tokens and a flush every $n_{\mathrm{flush}} = 256$ generated tokens, on every benchmark. The budget $B$ counts only the retrieved tokens, and the steady tokens are attended exactly in addition to $B$. The recent window holds $n_{\mathrm{win}} = 256$ tokens on the long-context benchmarks. The prompts of the reasoning benchmarks are only $58$ to $215$ tokens long, so such a window would cover the entire prompt and leave nothing to retrieve. We therefore set $n_{\mathrm{win}} = 32$ on these benchmarks. Table~\ref{tab:app-protocol} summarizes the protocol.

\begin{table}[H]
\centering
\caption{Protocol per benchmark and model. The budget $B$ counts retrieved tokens only, and the steady tokens are attended exactly in addition to $B$.}
\label{tab:app-protocol}
\setlength{\tabcolsep}{4pt}
\renewcommand{\arraystretch}{1.15}
\resizebox{\linewidth}{!}{
\begin{tabular}{l l l l c c c l c}
\toprule
Benchmark & Model & Context & Budget $B$ & $n_{\mathrm{sink}}$ & $n_{\mathrm{win}}$ & $n_{\mathrm{flush}}$ & Decoding & Max new tokens \\
\midrule
\multirow{2}{*}{RULER} & Llama-3.1-8B-Instruct & $16$K, $32$K, $64$K, $128$K & $512$, $1024$, $2048$, $4096$ ($\frac{1}{32}$) & $32$ & $256$ & $256$ & greedy & task default \\
 & Qwen3-4B-Instruct-2507 & $16$K, $32$K, $64$K, $128$K & $128$, $256$, $512$, $1024$ ($\frac{1}{128}$) & $32$ & $256$ & $256$ & greedy & task default \\
\midrule
\multirow{2}{*}{LongBench} & Llama-3.1-8B-Instruct & first $65{,}536$ tokens & $256$ & $32$ & $256$ & $256$ & greedy & task default \\
 & Qwen3-4B-Instruct-2507 & first $65{,}536$ tokens & $256$ & $32$ & $256$ & $256$ & greedy & task default \\
\midrule
\multirow{2}{*}{AIME-25} & DeepSeek-R1-Distill-Llama-8B & prompt $+$ generation & $128$, $256$ & $32$ & $32$ & $256$ & model card & $32{,}768$ \\
 & Qwen3-4B-Instruct-2507 & prompt $+$ generation & $128$, $256$ & $32$ & $32$ & $256$ & model card & $32{,}768$ \\
\midrule
\multirow{2}{*}{GPQA-Diamond} & DeepSeek-R1-Distill-Llama-8B & prompt $+$ generation & $128$, $256$ & $32$ & $32$ & $256$ & model card & $32{,}768$ \\
 & Qwen3-4B-Instruct-2507 & prompt $+$ generation & $128$, $256$ & $32$ & $32$ & $256$ & model card & $32{,}768$ \\
\bottomrule
\end{tabular}}
\end{table}

\textbf{Hyperparameters of SIEVE.} Table~\ref{tab:app-hparams} lists the hyperparameters of SIEVE, which are shared by all models and benchmarks. The page size and the size of the estimation zone are those of RetroInfer, so that the two methods retrieve and estimate the same number of tokens and clusters.

\begin{table}[H]
\centering
\caption{Hyperparameters of SIEVE, shared by all models and benchmarks.}
\label{tab:app-hparams}
\setlength{\tabcolsep}{4pt}
\renewcommand{\arraystretch}{1.15}
\small
\begin{tabular}{l l c}
\toprule
Component & Hyperparameter & Value \\
\midrule
\multirow{2}{*}{Query moments} & recent queries per query head $T_0$ & $100$ \\
 & decoding positions of the placement window $W$ & $128$ \\
\midrule
\multirow{2}{*}{Objective} & ridge $\rho$ & $10$ \\
 & weight of the target term $\gamma$ & $2$ \\
\midrule
\multirow{4}{*}{Clustering} & segments per indexed region & $16$ \\
 & mean number of keys per cluster & $16$ \\
 & Lloyd iterations & $10$ \\
 & conjugate-gradient iterations per centroid update & $6$ \\
\midrule
\multirow{2}{*}{Retrieval and estimate} & page size & $8$ tokens \\
 & share of clusters in the estimation zone & $0.232$ \\
\bottomrule
\end{tabular}
\end{table}

\textbf{Benchmarks and metrics.} Table~\ref{tab:app-benchmarks} lists the number of samples and the reported metric of each benchmark. All scores are scaled by $100$. On RULER, the budget is a fixed fraction of the context, so it grows with the context length. Qwen3-4B-Instruct-2507 receives $\frac{1}{128}$ instead of $\frac{1}{32}$ because every method matches full attention on it at $\frac{1}{32}$, which leaves no room to separate the methods. On LongBench and on the reasoning benchmarks, the budget is an absolute number of tokens.

\begin{table}[H]
\centering
\caption{Samples and reported metric of each benchmark.}
\label{tab:app-benchmarks}
\setlength{\tabcolsep}{4pt}
\renewcommand{\arraystretch}{1.15}
\small
\begin{tabular}{l l l l}
\toprule
Benchmark & Tasks & Samples & Reported metric \\
\midrule
RULER & $13$ subtasks & $100$ per subtask & accuracy, macro over $13$ subtasks \\
LongBench & $16$ tasks & $100$ per task & official metric, macro over $14$ tasks \\
AIME-25 & $30$ problems & $16$ per problem & Mean@$16$ and Pass@$16$ \\
GPQA-Diamond & $198$ questions & $8$ per question & Mean@$8$ and Pass@$8$ \\
\bottomrule
\end{tabular}
\end{table}

\textbf{Long-context inputs.} RULER prompts are generated with the official RULER scripts for each model tokenizer and context length. LongBench follows the KV Press protocol~\citep{devoto2024simple}: the context is truncated to its first $65{,}536$ tokens, the question is appended, and the model chat template is applied. The two tasks \texttt{lcc} and \texttt{multi\_news} have median prompts of $2{,}542$ and $1{,}846$ tokens, so a budget of $256$ tokens together with the exact regions covers a large part of each prompt. We therefore exclude them from the main average and report the average over all $16$ tasks in Table~\ref{tab:app-longbench}.

\textbf{Sampling on the reasoning benchmarks.} The reasoning benchmarks follow the sampling parameters recommended by each model card, which we verified against the \texttt{generation\_config.json} shipped with the weights. Qwen3-4B-Instruct-2507 uses temperature $0.7$, top-$p$ $0.8$, and top-$k$ $20$. DeepSeek-R1-Distill-Llama-8B uses temperature $0.6$ and top-$p$ $0.95$ without top-$k$, no system prompt, and a response that opens with the \texttt{<think>} tag, as prescribed by its chat template. Because the two models sample differently, their scores are not on a common scale, and we report each model in its own table.

\section{RULER Results per Subtask}
\label{app:ruler}

Tables~\ref{tab:app-ruler-llama} and~\ref{tab:app-ruler-qwen} report the accuracy of every method on each subtask of RULER. S1 to S3 denote the three single-needle subtasks, MK1 to MK3 the three multi-key subtasks, MV and MQ the multi-value and multi-query subtasks, VT variable tracking, CWE and FWE common-word and frequent-word extraction, and QA1 and QA2 the two question-answering subtasks.

\begin{table}[H]
\centering
\caption{Accuracy ($\uparrow$), scaled by $100$, per RULER subtask on Llama-3.1-8B-Instruct, with budget $B = \frac{1}{32}$ of the context. Avg is the macro-average over the $13$ subtasks. Bold indicates the best sparse method in each column of a context length, and is omitted when all sparse methods tie.}
\label{tab:app-ruler-llama}
\setlength{\tabcolsep}{3pt}
\renewcommand{\arraystretch}{1.15}
\resizebox{\linewidth}{!}{
\begin{tabular}{llcccccccccccccc}
\toprule
Context & Method & S1 & S2 & S3 & MK1 & MK2 & MK3 & MV & MQ & VT & CWE & FWE & QA1 & QA2 & Avg \\
\midrule
\multirow{6}{*}{$16$K} & Full attention & $100.0$ & $100.0$ & $100.0$ & $100.0$ & $100.0$ & $100.0$ & $99.8$ & $100.0$ & $100.0$ & $70.5$ & $89.3$ & $85.0$ & $65.0$ & $93.0$ \\
\rowcolor{gray!10}
 & \textbf{SIEVE} & $100.0$ & $100.0$ & $100.0$ & $\mathbf{100.0}$ & $\mathbf{100.0}$ & $\mathbf{100.0}$ & $99.0$ & $99.8$ & $\mathbf{99.6}$ & $70.8$ & $\mathbf{89.3}$ & $\mathbf{85.0}$ & $\mathbf{65.0}$ & $\mathbf{93.0}$ \\
 & Quest & $100.0$ & $100.0$ & $100.0$ & $\mathbf{100.0}$ & $\mathbf{100.0}$ & $99.0$ & $99.8$ & $\mathbf{100.0}$ & $98.0$ & $33.9$ & $79.0$ & $84.0$ & $64.0$ & $89.1$ \\
 & ShadowKV & $100.0$ & $100.0$ & $100.0$ & $\mathbf{100.0}$ & $\mathbf{100.0}$ & $\mathbf{100.0}$ & $99.3$ & $99.8$ & $96.8$ & $51.7$ & $79.0$ & $\mathbf{85.0}$ & $64.0$ & $90.4$ \\
 & RetroInfer & $100.0$ & $100.0$ & $100.0$ & $99.0$ & $99.0$ & $98.0$ & $99.0$ & $\mathbf{100.0}$ & $\mathbf{99.6}$ & $60.8$ & $86.3$ & $\mathbf{85.0}$ & $\mathbf{65.0}$ & $91.7$ \\
 & ParisKV & $100.0$ & $100.0$ & $100.0$ & $\mathbf{100.0}$ & $\mathbf{100.0}$ & $\mathbf{100.0}$ & $\mathbf{100.0}$ & $99.8$ & $98.0$ & $\mathbf{71.0}$ & $72.0$ & $84.0$ & $64.0$ & $91.4$ \\
\midrule
\multirow{6}{*}{$32$K} & Full attention & $100.0$ & $100.0$ & $100.0$ & $100.0$ & $100.0$ & $100.0$ & $98.0$ & $100.0$ & $99.0$ & $17.4$ & $94.0$ & $86.0$ & $59.0$ & $88.7$ \\
\rowcolor{gray!10}
 & \textbf{SIEVE} & $100.0$ & $100.0$ & $100.0$ & $100.0$ & $100.0$ & $\mathbf{100.0}$ & $97.0$ & $\mathbf{100.0}$ & $\mathbf{98.6}$ & $23.2$ & $\mathbf{91.7}$ & $86.0$ & $59.0$ & $\mathbf{88.9}$ \\
 & Quest & $100.0$ & $100.0$ & $100.0$ & $100.0$ & $100.0$ & $97.0$ & $\mathbf{99.0}$ & $99.5$ & $95.4$ & $12.7$ & $80.3$ & $86.0$ & $59.0$ & $86.8$ \\
 & ShadowKV & $100.0$ & $100.0$ & $100.0$ & $100.0$ & $100.0$ & $\mathbf{100.0}$ & $97.0$ & $99.8$ & $90.6$ & $19.0$ & $85.7$ & $84.0$ & $59.0$ & $87.3$ \\
 & RetroInfer & $100.0$ & $100.0$ & $100.0$ & $100.0$ & $100.0$ & $\mathbf{100.0}$ & $97.0$ & $99.8$ & $98.2$ & $11.3$ & $90.3$ & $\mathbf{87.0}$ & $59.0$ & $87.9$ \\
 & ParisKV & $100.0$ & $100.0$ & $100.0$ & $100.0$ & $100.0$ & $97.0$ & $97.0$ & $99.8$ & $96.4$ & $\mathbf{23.8}$ & $84.3$ & $85.0$ & $59.0$ & $87.9$ \\
\midrule
\multirow{6}{*}{$64$K} & Full attention & $100.0$ & $100.0$ & $100.0$ & $100.0$ & $99.0$ & $98.0$ & $97.5$ & $99.0$ & $97.4$ & $1.1$ & $85.7$ & $83.0$ & $60.0$ & $86.2$ \\
\rowcolor{gray!10}
 & \textbf{SIEVE} & $100.0$ & $100.0$ & $100.0$ & $100.0$ & $\mathbf{99.0}$ & $\mathbf{96.0}$ & $\mathbf{97.0}$ & $\mathbf{99.3}$ & $\mathbf{96.2}$ & $\mathbf{4.1}$ & $83.7$ & $83.0$ & $\mathbf{59.0}$ & $\mathbf{85.9}$ \\
 & Quest & $100.0$ & $100.0$ & $100.0$ & $100.0$ & $98.0$ & $84.0$ & $94.5$ & $99.0$ & $87.6$ & $1.5$ & $\mathbf{85.3}$ & $83.0$ & $58.0$ & $83.9$ \\
 & ShadowKV & $100.0$ & $100.0$ & $100.0$ & $100.0$ & $98.0$ & $\mathbf{96.0}$ & $\mathbf{97.0}$ & $99.0$ & $82.4$ & $1.8$ & $71.0$ & $83.0$ & $58.0$ & $83.6$ \\
 & RetroInfer & $100.0$ & $100.0$ & $100.0$ & $100.0$ & $98.0$ & $93.0$ & $94.5$ & $99.0$ & $\mathbf{96.2}$ & $2.2$ & $79.0$ & $83.0$ & $58.0$ & $84.8$ \\
 & ParisKV & $100.0$ & $100.0$ & $100.0$ & $100.0$ & $98.0$ & $94.0$ & $94.5$ & $98.8$ & $89.6$ & $2.9$ & $82.0$ & $83.0$ & $58.0$ & $84.7$ \\
\midrule
\multirow{6}{*}{$128$K} & Full attention & $100.0$ & $100.0$ & $99.0$ & $96.0$ & $88.0$ & $63.0$ & $96.0$ & $99.3$ & $69.4$ & $0.0$ & $71.0$ & $81.0$ & $48.0$ & $77.7$ \\
\rowcolor{gray!10}
 & \textbf{SIEVE} & $100.0$ & $\mathbf{100.0}$ & $99.0$ & $96.0$ & $87.0$ & $\mathbf{57.0}$ & $\mathbf{96.0}$ & $\mathbf{100.0}$ & $\mathbf{73.0}$ & $0.0$ & $\mathbf{71.0}$ & $\mathbf{81.0}$ & $\mathbf{48.0}$ & $\mathbf{77.5}$ \\
 & Quest & $100.0$ & $\mathbf{100.0}$ & $\mathbf{100.0}$ & $96.0$ & $83.0$ & $34.0$ & $95.5$ & $99.3$ & $70.2$ & $0.0$ & $62.0$ & $80.0$ & $\mathbf{48.0}$ & $74.5$ \\
 & ShadowKV & $100.0$ & $99.0$ & $99.0$ & $96.0$ & $83.0$ & $47.0$ & $93.2$ & $98.8$ & $62.2$ & $0.0$ & $61.0$ & $78.0$ & $46.0$ & $74.1$ \\
 & RetroInfer & $100.0$ & $\mathbf{100.0}$ & $99.0$ & $96.0$ & $84.0$ & $46.0$ & $94.3$ & $\mathbf{100.0}$ & $67.2$ & $0.0$ & $70.7$ & $78.0$ & $47.0$ & $75.6$ \\
 & ParisKV & $100.0$ & $\mathbf{100.0}$ & $98.0$ & $96.0$ & $\mathbf{88.0}$ & $40.0$ & $95.5$ & $99.3$ & $62.6$ & $0.0$ & $66.0$ & $79.0$ & $\mathbf{48.0}$ & $74.8$ \\
\bottomrule
\end{tabular}}
\end{table}

\begin{table}[H]
\centering
\caption{Accuracy ($\uparrow$), scaled by $100$, per RULER subtask on Qwen3-4B-Instruct-2507, with budget $B = \frac{1}{128}$ of the context. Avg is the macro-average over the $13$ subtasks. Bold indicates the best sparse method in each column of a context length, and is omitted when all sparse methods tie.}
\label{tab:app-ruler-qwen}
\setlength{\tabcolsep}{3pt}
\renewcommand{\arraystretch}{1.15}
\resizebox{\linewidth}{!}{
\begin{tabular}{llcccccccccccccc}
\toprule
Context & Method & S1 & S2 & S3 & MK1 & MK2 & MK3 & MV & MQ & VT & CWE & FWE & QA1 & QA2 & Avg \\
\midrule
\multirow{6}{*}{$16$K} & Full attention & $100.0$ & $100.0$ & $100.0$ & $100.0$ & $100.0$ & $98.0$ & $99.8$ & $100.0$ & $100.0$ & $91.6$ & $98.7$ & $85.0$ & $60.0$ & $94.9$ \\
\rowcolor{gray!10}
 & \textbf{SIEVE} & $100.0$ & $100.0$ & $\mathbf{100.0}$ & $100.0$ & $\mathbf{100.0}$ & $98.0$ & $\mathbf{99.5}$ & $100.0$ & $\mathbf{100.0}$ & $\mathbf{89.5}$ & $\mathbf{99.0}$ & $\mathbf{85.0}$ & $\mathbf{60.0}$ & $\mathbf{94.7}$ \\
 & Quest & $100.0$ & $100.0$ & $99.0$ & $100.0$ & $98.0$ & $38.0$ & $94.8$ & $100.0$ & $99.2$ & $53.3$ & $97.0$ & $83.0$ & $58.0$ & $86.2$ \\
 & ShadowKV & $100.0$ & $100.0$ & $\mathbf{100.0}$ & $100.0$ & $\mathbf{100.0}$ & $98.0$ & $98.3$ & $100.0$ & $\mathbf{100.0}$ & $49.5$ & $98.0$ & $82.0$ & $57.0$ & $91.0$ \\
 & RetroInfer & $100.0$ & $100.0$ & $99.0$ & $100.0$ & $\mathbf{100.0}$ & $98.0$ & $\mathbf{99.5}$ & $100.0$ & $\mathbf{100.0}$ & $82.0$ & $98.0$ & $84.0$ & $\mathbf{60.0}$ & $93.9$ \\
 & ParisKV & $100.0$ & $100.0$ & $\mathbf{100.0}$ & $100.0$ & $\mathbf{100.0}$ & $\mathbf{99.0}$ & $\mathbf{99.5}$ & $100.0$ & $\mathbf{100.0}$ & $81.8$ & $95.0$ & $84.0$ & $59.0$ & $93.7$ \\
\midrule
\multirow{6}{*}{$32$K} & Full attention & $100.0$ & $100.0$ & $100.0$ & $100.0$ & $100.0$ & $100.0$ & $99.8$ & $100.0$ & $100.0$ & $84.8$ & $96.0$ & $83.0$ & $62.0$ & $94.3$ \\
\rowcolor{gray!10}
 & \textbf{SIEVE} & $100.0$ & $100.0$ & $100.0$ & $100.0$ & $\mathbf{100.0}$ & $\mathbf{100.0}$ & $99.3$ & $\mathbf{100.0}$ & $\mathbf{100.0}$ & $\mathbf{83.6}$ & $94.7$ & $84.0$ & $\mathbf{63.0}$ & $\mathbf{94.2}$ \\
 & Quest & $100.0$ & $100.0$ & $100.0$ & $100.0$ & $99.0$ & $58.0$ & $95.8$ & $\mathbf{100.0}$ & $\mathbf{100.0}$ & $49.3$ & $91.0$ & $79.0$ & $61.0$ & $87.2$ \\
 & ShadowKV & $100.0$ & $100.0$ & $100.0$ & $100.0$ & $\mathbf{100.0}$ & $99.0$ & $99.5$ & $99.8$ & $99.6$ & $55.4$ & $94.7$ & $80.0$ & $62.0$ & $91.5$ \\
 & RetroInfer & $100.0$ & $100.0$ & $100.0$ & $100.0$ & $\mathbf{100.0}$ & $\mathbf{100.0}$ & $\mathbf{99.8}$ & $\mathbf{100.0}$ & $\mathbf{100.0}$ & $71.9$ & $\mathbf{95.3}$ & $\mathbf{85.0}$ & $60.0$ & $93.2$ \\
 & ParisKV & $100.0$ & $100.0$ & $100.0$ & $100.0$ & $\mathbf{100.0}$ & $\mathbf{100.0}$ & $\mathbf{99.8}$ & $\mathbf{100.0}$ & $\mathbf{100.0}$ & $79.7$ & $\mathbf{95.3}$ & $84.0$ & $61.0$ & $93.8$ \\
\midrule
\multirow{6}{*}{$64$K} & Full attention & $100.0$ & $100.0$ & $100.0$ & $99.0$ & $100.0$ & $100.0$ & $100.0$ & $100.0$ & $99.0$ & $51.5$ & $92.7$ & $72.0$ & $59.0$ & $90.2$ \\
\rowcolor{gray!10}
 & \textbf{SIEVE} & $100.0$ & $100.0$ & $100.0$ & $\mathbf{99.0}$ & $\mathbf{100.0}$ & $\mathbf{100.0}$ & $\mathbf{100.0}$ & $99.5$ & $98.8$ & $47.0$ & $\mathbf{92.3}$ & $\mathbf{76.0}$ & $59.0$ & $\mathbf{90.1}$ \\
 & Quest & $100.0$ & $100.0$ & $100.0$ & $\mathbf{99.0}$ & $98.0$ & $36.0$ & $96.5$ & $99.5$ & $\mathbf{99.0}$ & $23.3$ & $77.3$ & $73.0$ & $\mathbf{60.0}$ & $81.7$ \\
 & ShadowKV & $100.0$ & $100.0$ & $100.0$ & $98.0$ & $\mathbf{100.0}$ & $79.0$ & $99.8$ & $99.8$ & $96.8$ & $38.4$ & $77.0$ & $74.0$ & $57.0$ & $86.1$ \\
 & RetroInfer & $100.0$ & $100.0$ & $100.0$ & $\mathbf{99.0}$ & $\mathbf{100.0}$ & $\mathbf{100.0}$ & $99.8$ & $99.5$ & $98.8$ & $30.6$ & $90.7$ & $73.0$ & $59.0$ & $88.5$ \\
 & ParisKV & $100.0$ & $100.0$ & $100.0$ & $\mathbf{99.0}$ & $\mathbf{100.0}$ & $98.0$ & $99.8$ & $\mathbf{100.0}$ & $98.8$ & $\mathbf{57.9}$ & $83.0$ & $70.0$ & $57.0$ & $89.5$ \\
\midrule
\multirow{6}{*}{$128$K} & Full attention & $100.0$ & $100.0$ & $100.0$ & $99.0$ & $91.0$ & $88.0$ & $99.8$ & $97.5$ & $91.8$ & $14.8$ & $83.7$ & $58.0$ & $45.0$ & $82.2$ \\
\rowcolor{gray!10}
 & \textbf{SIEVE} & $100.0$ & $100.0$ & $100.0$ & $\mathbf{99.0}$ & $92.0$ & $\mathbf{90.0}$ & $\mathbf{99.8}$ & $97.0$ & $92.2$ & $14.1$ & $\mathbf{86.7}$ & $\mathbf{60.0}$ & $\mathbf{48.0}$ & $\mathbf{83.0}$ \\
 & Quest & $100.0$ & $100.0$ & $100.0$ & $98.0$ & $83.0$ & $12.0$ & $97.8$ & $97.5$ & $87.6$ & $10.5$ & $76.3$ & $56.0$ & $43.0$ & $74.0$ \\
 & ShadowKV & $100.0$ & $100.0$ & $100.0$ & $\mathbf{99.0}$ & $\mathbf{93.0}$ & $32.0$ & $99.5$ & $\mathbf{97.8}$ & $86.0$ & $15.8$ & $74.0$ & $58.0$ & $\mathbf{48.0}$ & $77.2$ \\
 & RetroInfer & $100.0$ & $100.0$ & $100.0$ & $98.0$ & $91.0$ & $87.0$ & $\mathbf{99.8}$ & $96.5$ & $\mathbf{93.6}$ & $7.3$ & $83.0$ & $59.0$ & $47.0$ & $81.7$ \\
 & ParisKV & $100.0$ & $100.0$ & $100.0$ & $97.0$ & $91.0$ & $59.0$ & $\mathbf{99.8}$ & $\mathbf{97.8}$ & $88.4$ & $\mathbf{21.6}$ & $77.0$ & $57.0$ & $47.0$ & $79.7$ \\
\bottomrule
\end{tabular}}
\end{table}

\textbf{Saturated subtasks.} On eight subtasks, namely S1 to S3, MK1, MV, MQ, QA1, and QA2, the sparse methods differ by at most $6$ points in every setting. The six retrieval subtasks among them are nearly saturated, with every method at $93$ or above. The two question-answering subtasks are limited by the model rather than by the index, since full attention itself scores between $45$ and $86$ on them and the sparse methods follow it closely.

\textbf{Subtasks that separate the methods.} The remaining five subtasks carry the differences in the macro-average. On MK3, Quest fails on Qwen3-4B-Instruct-2507 at every context length, with scores between $12$ and $58$, and ShadowKV and ParisKV degrade sharply at $128$K on both models. SIEVE stays within $6$ points of full attention on MK3 in every setting and exceeds it at $128$K on Qwen3-4B-Instruct-2507. MK2 separates the methods only at $128$K on Qwen3-4B-Instruct-2507, by up to $10$ points. On CWE, full attention itself fails beyond $32$K on Llama-3.1-8B-Instruct, with $1.1$ at $64$K and $0.0$ at $128$K, so this subtask measures the index only at the shorter contexts.

\textbf{Comparison with RetroInfer and full attention.} Across the $104$ combinations of subtask and setting, SIEVE scores higher than RetroInfer in $41$, lower in $6$, and ties in the remaining $57$. The largest advantage of RetroInfer is $1.4$ points, on VT at $128$K on Qwen3-4B-Instruct-2507. Against full attention, the largest loss of SIEVE is $6.0$ points, on MK3 at $128$K on Llama-3.1-8B-Instruct, followed by $4.5$ points on CWE at $64$K on Qwen3-4B-Instruct-2507, and every other loss is at most $2.3$ points. SIEVE also exceeds full attention in $16$ combinations. With $100$ samples per subtask, a difference of a few points on a single subtask is within sampling noise, so we attribute these gains to noise rather than to a systematic effect.

\section{LongBench Results per Task}
\label{app:longbench}

Table~\ref{tab:app-longbench} reports the score of every method on each task of LongBench at budget $B = 256$, together with the macro-averages over $14$ and $16$ tasks. The $14$-task average excludes \texttt{lcc} and \texttt{multi\_news}, for the reason given in Appendix~\ref{app:config}.

\begin{table}[H]
\centering
\caption{Score ($\uparrow$), scaled by $100$, per LongBench task at budget $B = 256$. Avg14 excludes \texttt{lcc} and \texttt{multi\_news}, and Avg16 averages all tasks. Bold indicates the best sparse method in each column of a model, and is omitted when all sparse methods tie.}
\label{tab:app-longbench}
\setlength{\tabcolsep}{2.5pt}
\renewcommand{\arraystretch}{1.15}
\resizebox{\linewidth}{!}{
\begin{tabular}{llcccccccccccccccccc}
\toprule
Model & Method & NQA & Qasper & MFQA & HQA & 2WQA & MSQ & GovR & QMSum & MNews & TREC & TQA & SAMSum & PCount & PRet & LCC & RB-P & Avg14 & Avg16 \\
\midrule
\multirow{6}{*}{Llama-3.1-8B-Instruct} & Full attention & $31.4$ & $46.6$ & $55.2$ & $57.9$ & $52.1$ & $34.0$ & $35.3$ & $25.4$ & $27.3$ & $20.9$ & $89.7$ & $40.2$ & $9.1$ & $100.0$ & $53.4$ & $42.1$ & $45.7$ & $45.0$ \\
\rowcolor{gray!10}
 & \textbf{SIEVE} & $\mathbf{31.6}$ & $\mathbf{47.2}$ & $\mathbf{56.6}$ & $57.9$ & $51.0$ & $34.6$ & $\mathbf{34.9}$ & $\mathbf{25.6}$ & $\mathbf{27.2}$ & $\mathbf{21.2}$ & $89.4$ & $38.7$ & $\mathbf{9.1}$ & $100.0$ & $\mathbf{54.3}$ & $43.3$ & $\mathbf{45.8}$ & $\mathbf{45.2}$ \\
 & Quest & $31.1$ & $45.5$ & $55.6$ & $\mathbf{58.3}$ & $51.1$ & $33.3$ & $33.4$ & $25.2$ & $26.9$ & $20.3$ & $89.4$ & $37.9$ & $9.0$ & $100.0$ & $51.1$ & $\mathbf{44.8}$ & $45.4$ & $44.6$ \\
 & ShadowKV & $31.5$ & $44.5$ & $55.6$ & $56.4$ & $\mathbf{52.0}$ & $\mathbf{34.9}$ & $34.3$ & $24.9$ & $\mathbf{27.2}$ & $20.6$ & $\mathbf{89.7}$ & $39.0$ & $\mathbf{9.1}$ & $100.0$ & $53.4$ & $44.3$ & $45.5$ & $44.8$ \\
 & RetroInfer & $31.5$ & $45.4$ & $56.1$ & $57.9$ & $51.1$ & $34.0$ & $34.7$ & $25.2$ & $\mathbf{27.2}$ & $20.3$ & $88.9$ & $37.9$ & $\mathbf{9.1}$ & $100.0$ & $53.4$ & $41.9$ & $45.3$ & $44.7$ \\
 & ParisKV & $30.4$ & $45.5$ & $56.0$ & $56.4$ & $51.0$ & $34.0$ & $34.7$ & $25.2$ & $\mathbf{27.2}$ & $19.6$ & $89.4$ & $\mathbf{40.2}$ & $\mathbf{9.1}$ & $100.0$ & $53.4$ & $41.9$ & $45.2$ & $44.6$ \\
\midrule
\multirow{6}{*}{Qwen3-4B-Instruct-2507} & Full attention & $30.9$ & $41.9$ & $46.6$ & $51.4$ & $35.7$ & $15.3$ & $30.9$ & $22.5$ & $24.1$ & $72.0$ & $83.4$ & $42.5$ & $2.9$ & $92.1$ & $63.2$ & $53.4$ & $44.4$ & $44.3$ \\
\rowcolor{gray!10}
 & \textbf{SIEVE} & $\mathbf{30.7}$ & $\mathbf{42.4}$ & $45.7$ & $\mathbf{53.0}$ & $36.5$ & $\mathbf{16.4}$ & $30.3$ & $\mathbf{22.8}$ & $23.7$ & $71.0$ & $83.9$ & $41.5$ & $2.2$ & $92.4$ & $\mathbf{63.6}$ & $52.5$ & $\mathbf{44.4}$ & $\mathbf{44.3}$ \\
 & Quest & $29.7$ & $41.7$ & $45.6$ & $52.8$ & $\mathbf{36.6}$ & $14.2$ & $29.1$ & $22.5$ & $23.7$ & $\mathbf{72.0}$ & $\mathbf{84.2}$ & $40.1$ & $3.0$ & $91.0$ & $61.9$ & $53.5$ & $44.0$ & $43.9$ \\
 & ShadowKV & $30.0$ & $41.5$ & $46.5$ & $52.8$ & $36.5$ & $15.0$ & $\mathbf{31.8}$ & $\mathbf{22.8}$ & $\mathbf{24.3}$ & $\mathbf{72.0}$ & $84.1$ & $\mathbf{42.1}$ & $\mathbf{3.5}$ & $\mathbf{94.0}$ & $62.3$ & $46.1$ & $44.2$ & $44.1$ \\
 & RetroInfer & $30.0$ & $41.7$ & $45.6$ & $51.4$ & $36.1$ & $\mathbf{16.4}$ & $30.3$ & $22.6$ & $24.1$ & $\mathbf{72.0}$ & $83.5$ & $41.6$ & $2.2$ & $92.7$ & $62.3$ & $51.2$ & $44.1$ & $44.0$ \\
 & ParisKV & $30.0$ & $41.5$ & $\mathbf{46.7}$ & $52.1$ & $36.5$ & $15.4$ & $31.0$ & $22.5$ & $24.2$ & $71.0$ & $83.5$ & $41.8$ & $2.4$ & $91.5$ & $61.5$ & $\mathbf{53.7}$ & $44.3$ & $44.1$ \\
\bottomrule
\end{tabular}}
\end{table}

\textbf{Per-task differences.} The sparse methods differ by at most $3.2$ points on every task, except \texttt{repobench-p} on Qwen3-4B-Instruct-2507, where ShadowKV drops to $46.1$ against $53.4$ for full attention. SIEVE differs from full attention by at most $1.6$ points on every task, in either direction. With $100$ samples per task, differences of this size on a single task are within sampling noise, which is consistent with the parity observed on the averages. The $16$-task average leads to the same conclusion as the $14$-task average: SIEVE matches or exceeds full attention and is the best sparse method on both models.

\section{Reasoning Results with Multiple Samples}
\label{app:reasoning-stats}

Every method draws the same seeds, so we pair the results of Table~\ref{tab:reasoning} by problem. For each setting, we compute the per-problem difference between SIEVE and another method, and a $95\%$ confidence interval by bootstrap over problems with $10{,}000$ resamples. To pool the four settings of a benchmark, we average the per-problem differences over the settings before resampling, since the settings share their problems. For $k$ smaller than the number $n$ of samples, Pass@$k$ uses the unbiased estimator $1 - \binom{n-c}{k} / \binom{n}{k}$, where $c$ is the number of correct samples of a problem. Table~\ref{tab:reasoning-paired} reports the differences per setting, and Table~\ref{tab:reasoning-pooled} reports the pooled differences, including Pass@$k$. Across the runs, the standard deviation of the accuracy is $1.2$ to $2.4$ points on GPQA Diamond and $3.6$ to $7.3$ points on AIME-25, for every method and setting.

\begin{table}[H]
\centering
\caption{Paired difference in Mean@$k$ between SIEVE and each method, per setting, with $95\%$ bootstrap confidence intervals over problems. No difference with full attention is significant.}
\label{tab:reasoning-paired}
\setlength{\tabcolsep}{4pt}
\renewcommand{\arraystretch}{1.15}
\footnotesize
\resizebox{\linewidth}{!}{
\begin{tabular}{lll cccc}
\toprule
Benchmark & Model & Budget & SIEVE $-$ Full attention & SIEVE $-$ Quest & SIEVE $-$ RetroInfer & SIEVE $-$ ParisKV \\
\midrule
\multirow{4}{*}{AIME-25} & \multirow{2}{*}{Qwen3-4B-Instruct-2507} & $B = 128$ & $+1.9$ [$-2.7$, $+7.1$] & $+7.5$ [$+4.2$, $+11.0$] & $+0.6$ [$-4.4$, $+5.4$] & $+3.3$ [$-1.2$, $+8.1$] \\
 & & $B = 256$ & $+1.9$ [$-3.1$, $+7.1$] & $+2.7$ [$+0.8$, $+5.0$] & $-0.4$ [$-4.6$, $+3.8$] & $+0.8$ [$-3.1$, $+5.0$] \\
 & \multirow{2}{*}{DeepSeek-R1-Distill-Llama-8B} & $B = 128$ & $-1.2$ [$-6.5$, $+3.8$] & $+4.0$ [$+1.7$, $+6.7$] & $+0.8$ [$-3.3$, $+5.0$] & $+2.7$ [$-1.9$, $+7.1$] \\
 & & $B = 256$ & $+1.0$ [$-3.3$, $+5.2$] & $+2.9$ [$+0.8$, $+5.6$] & $+4.4$ [$+0.2$, $+8.5$] & $+4.2$ [$-0.6$, $+9.4$] \\
\midrule
\multirow{4}{*}{GPQA Diamond} & \multirow{2}{*}{Qwen3-4B-Instruct-2507} & $B = 128$ & $+1.0$ [$-1.6$, $+3.7$] & $+3.5$ [$+0.0$, $+6.9$] & $+0.9$ [$-2.8$, $+4.5$] & $+3.5$ [$+0.4$, $+6.7$] \\
 & & $B = 256$ & $+2.5$ [$-0.4$, $+5.5$] & $+3.2$ [$+0.4$, $+6.1$] & $+2.2$ [$-1.4$, $+5.9$] & $+3.8$ [$+0.9$, $+6.8$] \\
 & \multirow{2}{*}{DeepSeek-R1-Distill-Llama-8B} & $B = 128$ & $+0.3$ [$-3.5$, $+3.9$] & $+2.1$ [$-1.1$, $+5.4$] & $+2.0$ [$-2.1$, $+6.2$] & $+1.7$ [$-1.3$, $+4.7$] \\
 & & $B = 256$ & $+0.6$ [$-3.1$, $+4.4$] & $+1.0$ [$-2.1$, $+4.2$] & $+0.3$ [$-3.7$, $+4.3$] & $-0.1$ [$-3.2$, $+3.1$] \\
\bottomrule
\end{tabular}}
\end{table}

\begin{table}[H]
\centering
\caption{Paired difference between SIEVE and each method, pooled over the four settings of each benchmark, with $95\%$ bootstrap confidence intervals over problems. On AIME-25, SIEVE improves significantly on every sparse baseline in Pass@$k$.}
\label{tab:reasoning-pooled}
\setlength{\tabcolsep}{4pt}
\renewcommand{\arraystretch}{1.15}
\footnotesize
\resizebox{\linewidth}{!}{
\begin{tabular}{ll cccc}
\toprule
Benchmark & Metric & SIEVE $-$ Full attention & SIEVE $-$ Quest & SIEVE $-$ RetroInfer & SIEVE $-$ ParisKV \\
\midrule
\multirow{4}{*}{AIME-25} & Mean@$16$ & $+0.9$ [$-2.2$, $+4.2$] & $+4.3$ [$+2.7$, $+5.9$] & $+1.4$ [$-0.6$, $+3.3$] & $+2.8$ [$+0.7$, $+5.0$] \\
 & Pass@$4$ & $-2.2$ [$-8.0$, $+3.9$] & $+5.5$ [$+2.5$, $+8.9$] & $+4.8$ [$+1.6$, $+8.6$] & $+5.6$ [$+2.1$, $+9.6$] \\
 & Pass@$8$ & $-3.0$ [$-11.1$, $+5.0$] & $+6.8$ [$+2.9$, $+11.0$] & $+7.1$ [$+2.5$, $+12.4$] & $+7.7$ [$+3.0$, $+13.3$] \\
 & Pass@$16$ & $-3.3$ [$-13.3$, $+6.7$] & $+6.7$ [$+2.5$, $+12.5$] & $+8.3$ [$+2.5$, $+15.8$] & $+9.2$ [$+3.3$, $+15.8$] \\
\midrule
\multirow{3}{*}{GPQA Diamond} & Mean@$8$ & $+1.1$ [$-1.0$, $+3.2$] & $+2.5$ [$+0.8$, $+4.2$] & $+1.4$ [$-0.7$, $+3.4$] & $+2.2$ [$+0.7$, $+3.8$] \\
 & Pass@$4$ & $+1.3$ [$-1.2$, $+3.9$] & $+2.2$ [$+0.1$, $+4.3$] & $+1.9$ [$-0.5$, $+4.2$] & $+1.4$ [$-1.1$, $+3.7$] \\
 & Pass@$8$ & $+2.5$ [$-0.3$, $+5.3$] & $+2.8$ [$+0.1$, $+5.4$] & $+2.9$ [$+0.4$, $+5.4$] & $+2.3$ [$-0.9$, $+5.4$] \\
\bottomrule
\end{tabular}}
\end{table}

\textbf{Results.} In mean accuracy, no difference between SIEVE and full attention is significant, in any setting or pooled. SIEVE improves significantly on Quest in every setting of AIME-25 and in both pooled means, and on ParisKV in the pooled means of both benchmarks. The advantage grows with $k$. On AIME-25, the pooled gain over RetroInfer rises from $1.4$ points in Mean@$16$ to $8.3$ points in Pass@$16$, and SIEVE improves significantly on every sparse baseline in Pass@$4$, Pass@$8$, and Pass@$16$, whereas its difference with full attention remains insignificant. This suggests that the sparse baselines lose coverage relative to full attention in long reasoning, and that SIEVE preserves most of it. A paired Wilcoxon signed-rank test against RetroInfer, the closest baseline, agrees with the intervals: on AIME-25, the pooled difference is not significant in Mean@$16$ ($p = 0.20$) but is in Pass@$4$, Pass@$8$, and Pass@$16$ ($p = 0.019$, $0.011$, and $0.031$), and on GPQA Diamond it is significant in Pass@$8$ ($p = 0.024$) but not in Mean@$8$ ($p = 0.27$).

\section{Multi-Head Latent Attention and Additional Baselines}
\label{app:mla}

\textbf{Model.} We evaluate DeepSeek-Coder-V2-Lite-Instruct\footnote{\url{https://huggingface.co/deepseek-ai/DeepSeek-Coder-V2-Lite-Instruct}}~\citep{zhu2024deepseek}, a mixture-of-experts model with $27$ layers and $16$ attention heads that uses multi-head latent attention (MLA)~\citep{liu2024deepseek}. The cache of each token holds a compressed latent $c \in \R^{512}$ and a rotary key $k_{\mathrm{pe}} \in \R^{64}$ shared by all heads. Absorbing the up-projection of the keys into the queries turns MLA into multi-query attention over the single vector $K = V = [k_{\mathrm{pe}}; c] \in \R^{576}$, shared by the $16$ query heads. The query of head $h$ becomes $q_h = [q_{\mathrm{pe}, h}; W_{\mathrm{UK}, h}^\top q_{\mathrm{nope}, h}]$, so $\langle q_h, K \rangle$ is exactly the logit of the model. Every method in this appendix therefore indexes and retrieves the same object, the latent key $K$.

\textbf{Setup.} We use the layout and the protocol of Section~\ref{sec:experiments}. On RULER, the budget is $\frac{1}{16}$ of the context, that is, $B = 1024$, $2048$, $4096$ and $8192$ at $16$K, $32$K, $64$K and $128$K. On LongBench, the budget is $B = 256$. SIEVE uses the hyperparameters of Table~\ref{tab:app-hparams} without any retuning. The kernels of RetroInfer are specific to a head dimension of $128$, so we replace them with equivalent PyTorch implementations, on which both SIEVE and RetroInfer run.

\textbf{Baselines.} RetroInfer and Quest keep the configurations of Section~\ref{sec:experiments}, and Quest computes its page bounds on the latent key. ClusterKV uses the cluster selection of its authors, with $16$ keys per cluster on average, as for SIEVE and RetroInfer, so that the three cluster-based methods have the same index capacity. SnapKV and Expected Attention follow their implementations in KV Press~\citep{devoto2024simple}, applied to the latent key. Unlike the retrieval methods, they select $B$ tokens of the indexed region once after prefill and attend to the same tokens at every decoding step. KV Press selects tokens separately for each head of the decompressed cache. MLA, in contrast, caches a single latent per token for all heads, so discarding a token for some heads only would save no memory. We therefore select one set of tokens for all heads by averaging the scores over the heads, as KV Press does for the heads that share a key-value head under grouped-query attention. For Expected Attention, the rotary averaging acts only on the $64$ rotary dimensions of the key, and the value norm is the norm of the latent $c$.

\textbf{Methods not compared.} We do not report ParisKV~\citep{qi2026pariskv} and ShadowKV~\citep{sun2024shadowkv} on this model, because neither transfers to the MLA cache without changing the algorithm of its authors. ParisKV rotates each key with a single randomized Hadamard transform of the full head, which requires a power-of-two dimension, and its fused kernels are defined only for a head dimension of $128$. Running it on the $576$-dimensional latent would require a block-diagonal rotation over zero-padded slices and an aggregation of its estimates across slices, which changes both its filter and its estimator. ShadowKV stores the pre-RoPE keys as a rank-$160$ factorization. MLA already caches a learned low-rank projection of the keys, and a rank-$160$ truncated SVD retains between $99.66\%$ and $100\%$ of the energy of the latent in every layer, so this compression is nearly the identity on this cache. What remains of ShadowKV is a page-level selection rule of the same family as Quest, which we report.

\textbf{Results.} Table~\ref{tab:mla} reports the macro-averages. SIEVE is the best sparse method in every column and trails full attention by $0.5$ to $2.1$ points. It improves on RetroInfer by $6.3$, $4.5$, $2.7$ and $1.7$ points on RULER from $16$K to $128$K, and by $1.4$ points on LongBench. The margins are larger than on the models of Section~\ref{sec:exp-long-context}, and LongBench separates the methods on this model. SnapKV and Expected Attention score their tokens with the prompt queries, which include the question, yet they trail every retrieval method on RULER. We attribute this gap to their selection, which is fixed after prefill, whereas the tokens that a query needs change from one decoding step to the next, as measured in Appendix~\ref{app:sparsity}. At $128$K, full attention itself scores only $25.0$, so all methods are close to the floor of the model and their differences are small.

\begin{table}[H]
\centering
\caption{Macro-average scores ($\uparrow$) on DeepSeek-Coder-V2-Lite-Instruct, with $B = \frac{1}{16}$ of the context on RULER and $B = 256$ on LongBench. LongBench is averaged over $14$ and over all $16$ tasks as in Appendix~\ref{app:longbench}. Bold indicates the best sparse method in each column. SIEVE is the best sparse method in every column and stays within $2.1$ points of full attention.}
\label{tab:mla}
\setlength{\tabcolsep}{5pt}
\renewcommand{\arraystretch}{1.15}
\footnotesize
\begin{tabular}{l cccc cc}
\toprule
 & \multicolumn{4}{c}{RULER} & \multicolumn{2}{c}{LongBench} \\
\cmidrule(lr){2-5}\cmidrule(lr){6-7}
Method & $16$K & $32$K & $64$K & $128$K & $14$ tasks & $16$ tasks \\
\midrule
Full attention & $86.7$ & $76.5$ & $55.6$ & $25.0$ & $42.5$ & $43.2$ \\
\midrule
\rowcolor{gray!10}
\textbf{SIEVE} & $\mathbf{85.9}$ & $\mathbf{74.4}$ & $\mathbf{54.1}$ & $\mathbf{23.9}$ & $\mathbf{42.0}$ & $\mathbf{42.7}$ \\
RetroInfer & $79.6$ & $69.9$ & $51.4$ & $22.2$ & $40.6$ & $41.3$ \\
ClusterKV & $71.4$ & $63.9$ & $45.7$ & $22.0$ & $40.9$ & $41.6$ \\
Quest & $72.3$ & $61.0$ & $44.8$ & $23.7$ & $40.5$ & $41.2$ \\
SnapKV & $58.5$ & $52.1$ & $39.9$ & $21.7$ & $39.0$ & $39.9$ \\
Expected Attention & $25.1$ & $18.9$ & $15.1$ & $8.7$ & $31.5$ & $33.3$ \\
\bottomrule
\end{tabular}
\end{table}

\section{Ablation Study}
\label{app:ablation}

\subsection{Ablation setting}

\textbf{Variants.} The variants of Table~\ref{tab:ablation} differ only in how the partition and the centroids are built. The first is the spherical $k$-means of RetroInfer on the centered keys. The second replaces the angular distance by the Euclidean distance between the centered keys, with the mean as centroid. The third replaces the Euclidean distance by $\| k_i - c_j \|_\Sigma$, that is, the metric of Section~\ref{sec:method-metric} with $\rho = 0$, and the fourth uses $\Sigma_\rho$ with the value of $\rho$ in Table~\ref{tab:app-hparams}. The first four variants use the mean of the keys as the centroid. The target term of Section~\ref{sec:method-weight} changes both the assignment of the keys and the centroids, and two further variants separate these effects. The fifth keeps the partition of the fourth and replaces each mean centroid by the solution of~\eqref{eq:centroid} for the same keys. The sixth runs Lloyd's algorithm with the full cost~\eqref{eq:cost} in the assignment step and the mean of the keys in the centroid step. The last variant uses the cost~\eqref{eq:cost} in both steps, which gives SIEVE. All variants use $16$ segments, $16$ keys per cluster on average, and the retrieval and estimate of Section~\ref{sec:prelim-cluster}.

\textbf{Index quality.} The \emph{mass recall} is the share of the attention mass of the indexed region that falls on the retrieved tokens,
\[
\frac{\sum_{i \in \mathcal{S}(q)} e^{\langle q, k_i \rangle}}{\sum_{i \in \mathcal{X}} e^{\langle q, k_i \rangle}} ,
\]
and the \emph{estimation error} is the relative error of the contribution of the estimation zone to the numerator of~\eqref{eq:sparse-output},
\[
\frac{\big\| \sum_{j \in \mathcal{E}(q)} ( \hat{N}_j - N_j ) \big\|_2}{\big\| \sum_{j \in \mathcal{E}(q)} N_j \big\|_2} .
\]
We also report three quantities that characterize the estimate itself. The \emph{signed mass error} is the relative error of the estimated mass of the estimation zone,
\[
\frac{\sum_{j \in \mathcal{E}(q)} \hat{Z}_j - \sum_{j \in \mathcal{E}(q)} Z_j}{\sum_{j \in \mathcal{E}(q)} Z_j} ,
\]
which is negative when the estimate underestimates the mass. The \emph{overestimation rate} is the share of the pairs of query head and cluster of $\mathcal{E}(q)$ with $\hat{Z}_j > Z_j$. The \emph{output error} is the relative error $\| \hat{o}(q) - o(q) \|_2 / \| o(q) \|_2$ of the attention output~\eqref{eq:sparse-output}, which accounts for the exact tokens, the estimation zone, and the omitted clusters. To compare the variants on identical queries and KV states, we compute these index-quality metrics along the continuation generated by full attention, which every variant reads, whereas the accuracy is measured with each variant decoding freely. We average every index-quality metric over the decoding steps, layers, and key-value heads of every prompt, and then over the $13$ subtasks for Table~\ref{tab:ablation}. Tables~\ref{tab:app-ablation-acc}, \ref{tab:app-ablation-recall} and~\ref{tab:app-ablation-error} report the accuracy, the mass recall, and the four other index-quality metrics on every subtask.

\subsection{Ablation results} 
We run the study on Qwen3-4B-Instruct-2507 at $32$K with $B = 128$, that is, $\frac{1}{256}$ of the context, where the budget is small enough for each component to matter. Like the sweep of Table~\ref{tab:app-rho}, it uses $100$ samples per subtask generated independently of the samples of the evaluation. Table~\ref{tab:ablation} reports the accuracy together with the mass recall and the estimation error defined above.

\begin{table}[t]
\centering
\caption{Ablation of the components of SIEVE, in the setting of Section~\ref{sec:ablation}. MV is \texttt{niah\_multivalue}, and the other accuracy columns are as in Table~\ref{tab:ruler-hard}. The index-quality columns average the $13$ subtasks and are computed on identical queries and KV states. A negative signed mass error indicates an underestimate. Bold indicates the best variant in each column, where the best signed mass error is the one closest to zero, and is omitted for the overestimation rate.}
\label{tab:ablation}
\setlength{\tabcolsep}{4pt}
\renewcommand{\arraystretch}{1.15}
\footnotesize
\resizebox{\linewidth}{!}{
\begin{tabular}{l cccc ccccc}
\toprule
 & \multicolumn{4}{c}{Accuracy ($\uparrow$)} & \multicolumn{5}{c}{Index quality} \\
\cmidrule(lr){2-5}\cmidrule(lr){6-10}
Variant & Macro & MK3 & MV & AGG & Mass recall ($\uparrow$) & Estimation error ($\downarrow$) & Signed mass error & Overestimation rate & Output error ($\downarrow$) \\
\midrule
Angular distance & $92.2$ & $\mathbf{100.0}$ & $97.8$ & $78.8$ & $45.5$ & $64.5$ & $-60.5$ & $0.0$ & $17.3$ \\
$+$ Euclidean distance & $92.4$ & $96.0$ & $98.3$ & $82.4$ & $46.4$ & $63.2$ & $-59.3$ & $0.0$ & $16.8$ \\
$+$ query-induced metric $\Sigma$ & $88.9$ & $52.0$ & $95.3$ & $\mathbf{86.3}$ & $\mathbf{51.1}$ & $54.3$ & $-49.2$ & $0.0$ & $14.0$ \\
$+$ robust metric $\Sigma_\rho$ & $92.8$ & $97.0$ & $98.3$ & $83.8$ & $49.6$ & $59.8$ & $-55.3$ & $0.0$ & $15.0$ \\
\midrule
$+$ centroid~\eqref{eq:centroid} only & $93.0$ & $\mathbf{100.0}$ & $99.2$ & $83.6$ & $50.6$ & $48.2$ & $-6.8$ & $27.2$ & $9.7$ \\
$+$ assignment~\eqref{eq:cost} only & $93.1$ & $99.0$ & $97.5$ & $84.3$ & $47.1$ & $55.0$ & $-25.2$ & $0.0$ & $13.7$ \\
\rowcolor{gray!10}
$+$ target term, \textbf{SIEVE} & $\mathbf{93.5}$ & $\mathbf{100.0}$ & $\mathbf{99.8}$ & $85.3$ & $50.7$ & $\mathbf{43.1}$ & $\mathbf{-4.2}$ & $27.9$ & $\mathbf{8.8}$ \\
\bottomrule
\end{tabular}}
\end{table}

\textbf{Results.} Table~\ref{tab:ablation} shows that every component contributes. The Euclidean distance raises the accuracy on aggregation from $78.8$ to $82.4$, which isolates the effect of the norm of the keys, but lowers it on \texttt{niah\_multikey\_3} from $100$ to $96$. The metric $\Sigma$ raises the mass recall from $46.4$ to $51.1$, lowers the estimation error from $63.2$ to $54.3$, and raises the accuracy on aggregation to $86.3$. Without ridge, however, it loses accuracy on retrieval, down to $52$ on \texttt{niah\_multikey\_3} and $95.3$ on \texttt{niah\_multivalue}, and brings the macro-average below that of angular clustering. The robust metric $\Sigma_\rho$ recovers most of this loss, with $97$ on \texttt{niah\_multikey\_3}, at the cost of part of the gains in index quality. This is the trade-off of the ridge: it keeps penalized the directions where the estimate has little energy, and spends some resolution on them. The target term then brings both retrieval subtasks to their best values, $100$ and $99.8$, lowers the estimation error from $59.8$ to $43.1$, the largest reduction in the table, and gives the best macro-average, $93.5$. It thus reduces the dilution of Section~\ref{sec:method-limits} both in the ranking and in the estimate, since it moves each centroid toward the keys that carry most of the mass of its cluster.

\textbf{Assignment and centroid.} The rows below the rule in Table~\ref{tab:ablation} separate the two effects of the target term. The centroid update accounts for most of the gain in the estimate: with the partition of $\Sigma_\rho$ unchanged, it lowers the estimation error from $59.8$ to $48.2$ and the output error from $15.0$ to $9.7$. The reassignment alone lowers the estimation error only to $55.0$, and it reduces the mass recall from $49.6$ to $47.1$. The two effects are complementary. SIEVE combines them and gives the lowest estimation error, $43.1$, the lowest output error, $8.8$, and the best macro-average accuracy, $93.5$, above both partial variants, at $93.0$ and $93.1$.

\textbf{Signed bias.} With mean centroids, Jensen's inequality makes every estimate a lower bound on the mass of its cluster. The first four variants and the reassignment-only variant therefore never overestimate, and they underestimate the mass of the estimation zone by $25.2\%$ to $60.5\%$ on average. The centroid~\eqref{eq:centroid} removes most of this bias. SIEVE underestimates the mass by only $4.2\%$ on average, at the price of an overestimate for $27.9\%$ of the pairs of query head and cluster. This trade is the one described by Proposition~\ref{prop:centroid-bias}: the centroid moves toward the important keys, which raises the estimate for the queries that attend to them. The lower output error of SIEVE shows that the occasional overestimate costs less than the systematic underestimate that it removes.

\begin{table}[H]
\centering
\caption{Accuracy ($\uparrow$), scaled by $100$, per RULER subtask for the variants of Table~\ref{tab:ablation}, on Qwen3-4B-Instruct-2507 at $32$K with $B = 128$. Bold indicates the best variant in each column, and is omitted when all variants tie.}
\label{tab:app-ablation-acc}
\setlength{\tabcolsep}{3pt}
\renewcommand{\arraystretch}{1.15}
\resizebox{\linewidth}{!}{
\begin{tabular}{lcccccccccccccc}
\toprule
Variant & S1 & S2 & S3 & MK1 & MK2 & MK3 & MV & MQ & VT & CWE & FWE & QA1 & QA2 & Macro \\
\midrule
Angular distance & $100.0$ & $\mathbf{100.0}$ & $\mathbf{100.0}$ & $100.0$ & $\mathbf{100.0}$ & $\mathbf{100.0}$ & $97.8$ & $\mathbf{100.0}$ & $\mathbf{100.0}$ & $63.0$ & $94.7$ & $82.0$ & $61.0$ & $92.2$ \\
$+$ Euclidean distance & $100.0$ & $\mathbf{100.0}$ & $\mathbf{100.0}$ & $100.0$ & $\mathbf{100.0}$ & $96.0$ & $98.3$ & $\mathbf{100.0}$ & $\mathbf{100.0}$ & $69.1$ & $95.7$ & $82.0$ & $60.0$ & $92.4$ \\
$+$ query-induced metric $\Sigma$ & $100.0$ & $99.0$ & $99.0$ & $100.0$ & $99.0$ & $52.0$ & $95.3$ & $99.3$ & $\mathbf{100.0}$ & $\mathbf{77.2}$ & $95.3$ & $79.0$ & $60.0$ & $88.9$ \\
$+$ robust metric $\Sigma_\rho$ & $100.0$ & $\mathbf{100.0}$ & $\mathbf{100.0}$ & $100.0$ & $\mathbf{100.0}$ & $97.0$ & $98.3$ & $\mathbf{100.0}$ & $99.6$ & $72.2$ & $95.3$ & $82.0$ & $62.0$ & $92.8$ \\
\midrule
$+$ centroid~\eqref{eq:centroid} only & $100.0$ & $\mathbf{100.0}$ & $\mathbf{100.0}$ & $100.0$ & $99.0$ & $\mathbf{100.0}$ & $99.2$ & $\mathbf{100.0}$ & $\mathbf{100.0}$ & $73.8$ & $93.3$ & $81.0$ & $\mathbf{63.0}$ & $93.0$ \\
$+$ assignment~\eqref{eq:cost} only & $100.0$ & $\mathbf{100.0}$ & $\mathbf{100.0}$ & $100.0$ & $\mathbf{100.0}$ & $99.0$ & $97.5$ & $\mathbf{100.0}$ & $99.8$ & $73.2$ & $95.3$ & $\mathbf{85.0}$ & $61.0$ & $93.1$ \\
\rowcolor{gray!10}
$+$ target term, \textbf{SIEVE} & $100.0$ & $\mathbf{100.0}$ & $\mathbf{100.0}$ & $100.0$ & $\mathbf{100.0}$ & $\mathbf{100.0}$ & $\mathbf{99.8}$ & $\mathbf{100.0}$ & $\mathbf{100.0}$ & $73.2$ & $\mathbf{97.3}$ & $82.0$ & $\mathbf{63.0}$ & $\mathbf{93.5}$ \\
\bottomrule
\end{tabular}}
\end{table}

\begin{table}[H]
\centering
\caption{Mass recall ($\uparrow$), scaled by $100$, per RULER subtask for the variants of Table~\ref{tab:ablation}. Bold indicates the best variant in each column.}
\label{tab:app-ablation-recall}
\setlength{\tabcolsep}{3pt}
\renewcommand{\arraystretch}{1.15}
\resizebox{\linewidth}{!}{
\begin{tabular}{lcccccccccccccc}
\toprule
Variant & S1 & S2 & S3 & MK1 & MK2 & MK3 & MV & MQ & VT & CWE & FWE & QA1 & QA2 & Macro \\
\midrule
Angular distance & $51.0$ & $49.9$ & $49.9$ & $49.0$ & $40.7$ & $39.9$ & $48.5$ & $48.4$ & $50.0$ & $38.7$ & $37.2$ & $42.6$ & $45.4$ & $45.5$ \\
$+$ Euclidean distance & $53.1$ & $49.4$ & $49.2$ & $49.1$ & $41.5$ & $41.4$ & $48.5$ & $48.6$ & $54.0$ & $40.7$ & $38.9$ & $42.6$ & $45.7$ & $46.4$ \\
$+$ query-induced metric $\Sigma$ & $\mathbf{57.9}$ & $53.5$ & $55.3$ & $\mathbf{55.2}$ & $44.1$ & $\mathbf{47.0}$ & $53.0$ & $\mathbf{54.4}$ & $\mathbf{57.7}$ & $\mathbf{46.0}$ & $\mathbf{41.7}$ & $\mathbf{48.0}$ & $\mathbf{50.1}$ & $\mathbf{51.1}$ \\
$+$ robust metric $\Sigma_\rho$ & $55.7$ & $52.6$ & $53.7$ & $53.2$ & $43.2$ & $44.8$ & $52.3$ & $53.0$ & $57.1$ & $44.6$ & $40.7$ & $45.7$ & $48.5$ & $49.6$ \\
\midrule
$+$ centroid~\eqref{eq:centroid} only & $56.0$ & $54.0$ & $55.1$ & $54.4$ & $\mathbf{44.2}$ & $45.1$ & $53.9$ & $54.1$ & $57.4$ & $45.6$ & $40.9$ & $46.9$ & $49.7$ & $50.6$ \\
$+$ assignment~\eqref{eq:cost} only & $53.3$ & $51.8$ & $51.5$ & $51.3$ & $42.0$ & $41.8$ & $50.3$ & $50.7$ & $49.7$ & $40.4$ & $36.8$ & $44.7$ & $47.8$ & $47.1$ \\
\rowcolor{gray!10}
$+$ target term, \textbf{SIEVE} & $56.7$ & $\mathbf{54.3}$ & $\mathbf{55.4}$ & $54.8$ & $44.0$ & $45.9$ & $\mathbf{54.2}$ & $53.7$ & $57.5$ & $45.0$ & $40.8$ & $47.4$ & $49.8$ & $50.7$ \\
\bottomrule
\end{tabular}}
\end{table}

\begin{table}[H]
\centering
\caption{Index quality, scaled by $100$, per RULER subtask for the variants of Table~\ref{tab:ablation}, computed on identical queries and KV states. Each block reports one metric of Appendix~\ref{app:ablation}. Bold indicates the best variant in each column of a block, where the best signed mass error is the one closest to zero, and is omitted for the overestimation rate.}
\label{tab:app-ablation-error}
\setlength{\tabcolsep}{3pt}
\renewcommand{\arraystretch}{1.15}
\resizebox{\linewidth}{!}{
\begin{tabular}{lcccccccccccccc}
\toprule
Variant & S1 & S2 & S3 & MK1 & MK2 & MK3 & MV & MQ & VT & CWE & FWE & QA1 & QA2 & Macro \\
\midrule
\multicolumn{15}{l}{\textit{Estimation error ($\downarrow$)}} \\
Angular distance & $49.2$ & $69.5$ & $69.1$ & $70.4$ & $60.7$ & $61.3$ & $69.7$ & $70.0$ & $62.6$ & $62.0$ & $56.2$ & $69.4$ & $68.9$ & $64.5$ \\
$+$ Euclidean distance & $47.3$ & $68.7$ & $68.6$ & $69.4$ & $59.5$ & $59.7$ & $68.9$ & $68.9$ & $59.6$ & $60.3$ & $54.6$ & $68.6$ & $68.0$ & $63.2$ \\
$+$ query-induced metric $\Sigma$ & $38.8$ & $59.5$ & $61.4$ & $60.0$ & $50.2$ & $51.3$ & $61.1$ & $58.0$ & $52.4$ & $50.1$ & $44.8$ & $59.9$ & $58.5$ & $54.3$ \\
$+$ robust metric $\Sigma_\rho$ & $43.3$ & $65.5$ & $65.2$ & $65.9$ & $56.4$ & $56.6$ & $65.6$ & $64.8$ & $55.7$ & $56.4$ & $50.8$ & $65.7$ & $65.1$ & $59.8$ \\
\cmidrule(lr){1-15}
$+$ centroid~\eqref{eq:centroid} only & $30.1$ & $49.8$ & $49.5$ & $50.4$ & $52.7$ & $46.1$ & $52.0$ & $56.2$ & $49.0$ & $52.2$ & $46.4$ & $\mathbf{45.6}$ & $46.9$ & $48.2$ \\
$+$ assignment~\eqref{eq:cost} only & $41.6$ & $62.8$ & $62.9$ & $61.7$ & $52.0$ & $52.9$ & $60.3$ & $61.9$ & $54.5$ & $52.1$ & $43.6$ & $57.0$ & $52.0$ & $55.0$ \\
\rowcolor{gray!10}
$+$ target term, \textbf{SIEVE} & $\mathbf{29.2}$ & $\mathbf{46.9}$ & $\mathbf{47.8}$ & $\mathbf{47.6}$ & $\mathbf{41.1}$ & $\mathbf{40.6}$ & $\mathbf{46.6}$ & $\mathbf{47.4}$ & $\mathbf{38.6}$ & $\mathbf{43.3}$ & $\mathbf{38.1}$ & $46.8$ & $\mathbf{46.0}$ & $\mathbf{43.1}$ \\
\midrule
\multicolumn{15}{l}{\textit{Signed mass error, closest to zero is best}} \\
Angular distance & $-47.2$ & $-64.1$ & $-64.3$ & $-65.2$ & $-57.1$ & $-58.9$ & $-64.8$ & $-64.8$ & $-59.8$ & $-58.8$ & $-53.9$ & $-64.2$ & $-63.7$ & $-60.5$ \\
$+$ Euclidean distance & $-45.2$ & $-63.7$ & $-64.0$ & $-64.6$ & $-56.1$ & $-57.4$ & $-64.2$ & $-64.0$ & $-56.5$ & $-56.6$ & $-52.2$ & $-63.8$ & $-63.1$ & $-59.3$ \\
$+$ query-induced metric $\Sigma$ & $-35.8$ & $-53.2$ & $-55.5$ & $-53.6$ & $-46.6$ & $-48.1$ & $-54.7$ & $-51.4$ & $-47.5$ & $-45.8$ & $-41.6$ & $-53.5$ & $-52.2$ & $-49.2$ \\
$+$ robust metric $\Sigma_\rho$ & $-40.9$ & $-59.8$ & $-60.0$ & $-60.4$ & $-52.7$ & $-53.8$ & $-60.1$ & $-59.0$ & $-51.7$ & $-52.4$ & $-48.0$ & $-60.3$ & $-59.5$ & $-55.3$ \\
\cmidrule(lr){1-15}
$+$ centroid~\eqref{eq:centroid} only & $-5.4$ & $-7.6$ & $-6.8$ & $-7.2$ & $-5.2$ & $-5.3$ & $-6.2$ & $-12.4$ & $-5.0$ & $\mathbf{2.0}$ & $\mathbf{2.1}$ & $-15.0$ & $-16.1$ & $-6.8$ \\
$+$ assignment~\eqref{eq:cost} only & $-22.4$ & $-21.2$ & $-21.9$ & $-32.2$ & $-44.3$ & $-36.2$ & $-31.8$ & $-21.3$ & $-17.0$ & $-25.6$ & $-21.3$ & $-11.5$ & $-20.7$ & $-25.2$ \\
\rowcolor{gray!10}
$+$ target term, \textbf{SIEVE} & $\mathbf{0.9}$ & $\mathbf{-4.2}$ & $\mathbf{-3.9}$ & $\mathbf{-3.6}$ & $\mathbf{-4.3}$ & $\mathbf{-4.9}$ & $\mathbf{-5.3}$ & $\mathbf{-10.2}$ & $\mathbf{-4.4}$ & $3.7$ & $3.7$ & $\mathbf{-10.5}$ & $\mathbf{-11.5}$ & $\mathbf{-4.2}$ \\
\midrule
\multicolumn{15}{l}{\textit{Overestimation rate}} \\
Angular distance & $0.0$ & $0.0$ & $0.0$ & $0.0$ & $0.0$ & $0.0$ & $0.0$ & $0.0$ & $0.0$ & $0.0$ & $0.0$ & $0.0$ & $0.0$ & $0.0$ \\
$+$ Euclidean distance & $0.0$ & $0.0$ & $0.0$ & $0.0$ & $0.0$ & $0.0$ & $0.0$ & $0.0$ & $0.0$ & $0.0$ & $0.0$ & $0.0$ & $0.0$ & $0.0$ \\
$+$ query-induced metric $\Sigma$ & $0.0$ & $0.0$ & $0.0$ & $0.0$ & $0.0$ & $0.0$ & $0.0$ & $0.0$ & $0.0$ & $0.0$ & $0.0$ & $0.0$ & $0.0$ & $0.0$ \\
$+$ robust metric $\Sigma_\rho$ & $0.0$ & $0.0$ & $0.0$ & $0.0$ & $0.0$ & $0.0$ & $0.0$ & $0.0$ & $0.0$ & $0.0$ & $0.0$ & $0.0$ & $0.0$ & $0.0$ \\
\cmidrule(lr){1-15}
$+$ centroid~\eqref{eq:centroid} only & $33.5$ & $26.0$ & $27.5$ & $26.3$ & $26.3$ & $27.0$ & $25.4$ & $24.4$ & $32.8$ & $31.0$ & $29.0$ & $22.5$ & $22.1$ & $27.2$ \\
$+$ assignment~\eqref{eq:cost} only & $0.0$ & $0.0$ & $0.0$ & $0.0$ & $0.0$ & $0.0$ & $0.0$ & $0.0$ & $0.0$ & $0.0$ & $0.0$ & $0.0$ & $0.0$ & $0.0$ \\
\rowcolor{gray!10}
$+$ target term, \textbf{SIEVE} & $33.8$ & $26.9$ & $28.4$ & $27.2$ & $26.8$ & $27.6$ & $26.3$ & $25.0$ & $33.2$ & $31.8$ & $29.6$ & $23.3$ & $22.8$ & $27.9$ \\
\midrule
\multicolumn{15}{l}{\textit{Output error ($\downarrow$)}} \\
Angular distance & $11.9$ & $19.1$ & $19.0$ & $19.4$ & $17.1$ & $15.9$ & $19.2$ & $17.2$ & $14.0$ & $16.9$ & $15.6$ & $20.9$ & $18.6$ & $17.3$ \\
$+$ Euclidean distance & $11.4$ & $18.9$ & $19.2$ & $18.9$ & $16.7$ & $15.3$ & $18.9$ & $17.0$ & $12.6$ & $16.0$ & $15.1$ & $20.3$ & $18.0$ & $16.8$ \\
$+$ query-induced metric $\Sigma$ & $9.6$ & $16.1$ & $15.8$ & $15.1$ & $14.3$ & $12.6$ & $16.0$ & $12.9$ & $10.9$ & $13.4$ & $12.8$ & $17.5$ & $15.4$ & $14.0$ \\
$+$ robust metric $\Sigma_\rho$ & $9.2$ & $17.2$ & $16.7$ & $16.7$ & $15.6$ & $13.7$ & $16.7$ & $14.5$ & $11.1$ & $14.7$ & $14.0$ & $18.8$ & $16.7$ & $15.0$ \\
\cmidrule(lr){1-15}
$+$ centroid~\eqref{eq:centroid} only & $7.1$ & $10.2$ & $10.2$ & $10.2$ & $10.2$ & $9.9$ & $9.9$ & $8.7$ & $7.7$ & $10.2$ & $9.3$ & $12.1$ & $\mathbf{10.5}$ & $9.7$ \\
$+$ assignment~\eqref{eq:cost} only & $9.2$ & $15.7$ & $14.8$ & $15.8$ & $16.1$ & $14.8$ & $13.6$ & $14.6$ & $12.2$ & $11.7$ & $10.9$ & $13.2$ & $16.1$ & $13.7$ \\
\rowcolor{gray!10}
$+$ target term, \textbf{SIEVE} & $\mathbf{6.0}$ & $\mathbf{9.1}$ & $\mathbf{9.0}$ & $\mathbf{9.2}$ & $\mathbf{9.4}$ & $\mathbf{7.2}$ & $\mathbf{9.0}$ & $\mathbf{8.0}$ & $\mathbf{6.6}$ & $\mathbf{9.4}$ & $\mathbf{8.5}$ & $\mathbf{11.9}$ & $\mathbf{10.5}$ & $\mathbf{8.8}$ \\
\bottomrule
\end{tabular}}
\end{table}

\textbf{Results per subtask.} Without ridge, the metric $\Sigma$ loses accuracy on most retrieval subtasks, not only on \texttt{niah\_multikey\_3}, whereas its gains in index quality are spread over all subtasks. The reduction of the estimation error by the target term is also spread over all subtasks, from $59.8$ to $43.1$ on average. Each partial variant lowers the estimation error of $\Sigma_\rho$ on every subtask, and SIEVE gives the lowest error on $12$ of the $13$ subtasks. SIEVE also gives the lowest output error on every subtask, tied with the centroid-only variant on QA2, and the signed mass error closest to zero on $11$ of the $13$ subtasks.

\section{Query Moments Without the Question}
\label{app:noquestion}

On RULER and LongBench, the question follows the document at the end of the prompt, so the last $T_0$ prefill queries from which SIEVE estimates its moments can include it. On RULER at $32$K, the question and the end of the chat template span $33$ to $101$ tokens, so they make up $33\%$ to $100\%$ of these queries, and about $95\%$ on \texttt{niah\_multikey\_3}. We test whether the gains of SIEVE depend on this information by changing only the source of the moments. The \emph{document} variant estimates them from the $T_0$ queries that end before the first token of the question. The \emph{offline} variant uses one fixed law per layer and key-value head, estimated once from the last $100$ positions of $20$ ProLong documents~\citep{gao2025train}. Eight of these documents contain code, and the other twelve come from question-answering forums, scientific articles, encyclopedic text, instruction data, mathematical web text, and textbooks. This law contains no RULER text and is placed at the decoding positions by the rotary averaging of Appendix~\ref{app:moments}. Every other setting is that of Section~\ref{sec:ablation}, on samples generated independently of the evaluation. The index-quality metrics follow Appendix~\ref{app:ablation}, and the accuracy is measured with free decoding.

\begin{table}[H]
\centering
\caption{SIEVE with moments estimated without the question, on Qwen3-4B-Instruct-2507 at $32$K with $B = 128$. Index-quality metrics are scaled by $100$ and averaged over the $13$ subtasks, and a negative signed mass error indicates an underestimate. Both variants without the question stay close to SIEVE and far from Euclidean $k$-means.}
\label{tab:noquestion}
\setlength{\tabcolsep}{4pt}
\renewcommand{\arraystretch}{1.15}
\footnotesize
\resizebox{\linewidth}{!}{
\begin{tabular}{l ccccc}
\toprule
Partition & Mass recall ($\uparrow$) & Estimation error ($\downarrow$) & Signed mass error & Output error ($\downarrow$) & Accuracy ($\uparrow$) \\
\midrule
Euclidean $k$-means & $46.4$ & $63.2$ & $-59.3$ & $16.8$ & $92.4$ \\
\midrule
SIEVE, end of the prompt & $50.7$ & $43.1$ & $-4.2$ & $8.8$ & $93.5$ \\
SIEVE, document only & $50.9$ & $44.7$ & $-1.8$ & $9.0$ & $93.6$ \\
SIEVE, offline & $50.8$ & $43.4$ & $-3.8$ & $9.1$ & $93.3$ \\
\bottomrule
\end{tabular}}
\end{table}

\begin{table}[H]
\centering
\caption{Paired differences with SIEVE as in the paper, whose moments come from the end of the prompt. Brackets give $95\%$ bootstrap confidence intervals, over prompts for the index-quality metrics and over samples for the accuracy. The variants without the question differ from SIEVE by at most $1.6$ points on every metric.}
\label{tab:noquestion-paired}
\setlength{\tabcolsep}{4pt}
\renewcommand{\arraystretch}{1.15}
\footnotesize
\resizebox{\linewidth}{!}{
\begin{tabular}{l cccc}
\toprule
Difference & Mass recall & Estimation error & Output error & Accuracy \\
\midrule
Euclidean $k$-means & $-4.3$ $[-4.8, -3.9]$ & $+20.1$ $[+18.7, +21.4]$ & $+8.0$ $[+7.3, +8.7]$ & $-1.1$ $[-2.2, -0.2]$ \\
Document only & $+0.2$ $[-0.2, +0.6]$ & $+1.6$ $[+0.1, +2.9]$ & $+0.2$ $[-0.3, +0.7]$ & $+0.1$ $[-0.4, +0.6]$ \\
Offline & $+0.1$ $[-0.3, +0.5]$ & $+0.3$ $[-0.4, +0.8]$ & $+0.3$ $[-0.1, +0.7]$ & $-0.2$ $[-0.8, +0.3]$ \\
\bottomrule
\end{tabular}}
\end{table}

\textbf{Results.} Removing the question from the moments leaves SIEVE nearly unchanged (Tables~\ref{tab:noquestion} and~\ref{tab:noquestion-paired}). With the offline law, no metric differs significantly from SIEVE as in the paper. With the moments of the document, the estimation error rises by $1.6$ points, a small but significant change, while the output error and the accuracy do not differ significantly. Both variants remain far from Euclidean $k$-means, which is significantly worse than SIEVE on every metric, including the accuracy. This suggests that the gains of SIEVE come from the geometry of the queries of each head rather than from the question.

\textbf{Consequence for serving.} With the offline law or the moments of the document, the index depends on the document alone. A long context indexed once can therefore serve every later question without being rebuilt, at the construction cost reported in Appendix~\ref{app:efficiency}.

\section{Drift of the Query Moments}
\label{app:drift}

An index is built once from the query moments observed before its construction and is then read by every later query. This appendix measures how far the later queries drift from the moments of an index and what this drift costs.

\textbf{Drift over long generations.} For each reasoning model of Section~\ref{sec:exp-reasoning}, we decode $50$ traces drawn from AIME-25 and GPQA Diamond with full attention, which gives traces of $19$K to $33$K tokens for DeepSeek-R1-Distill-Llama-8B and of $4.6$K to $33$K tokens for Qwen3-4B-Instruct-2507. The \emph{age} of an index is the number of decoding steps between its construction and the query that reads it. For the prompt segment, which is built at prefill, the age is the position in the generation, so its ages from $0$ to $1$K, from $1$K to $8$K, and from $8$K to $32$K form the early, middle, and late stages. For each pair of a segment and a chunk of $256$ decoding steps that reads it, we measure the cosine between the estimated mean $\mu$ and the mean of the queries of the chunk, the relative change $\| S - \hat{S} \|_F / \| \hat{S} \|_F$ of the second moment, and the underestimation rate at $\rho = 1$ and $\rho = 10$. The relative change is already $0.3$ to $0.5$ at the youngest age because the chunk holds only $256$ queries, so only its increase reflects drift. We take medians over layers and key-value heads, then over traces, and pool the underestimation rates over residuals. Table~\ref{tab:drift} reports these quantities.

\begin{table}[H]
\centering
\caption{Drift of the query moments with the age of an index, on the reasoning traces. Underestimation rates are in percent. At $\rho = 10$, the underestimation rate stays below $0.2\%$ at every age.}
\label{tab:drift}
\setlength{\tabcolsep}{3pt}
\renewcommand{\arraystretch}{1.15}
\footnotesize
\resizebox{\linewidth}{!}{
\begin{tabular}{ll cccc cccc}
\toprule
 & & \multicolumn{4}{c}{DeepSeek-R1-Distill-Llama-8B} & \multicolumn{4}{c}{Qwen3-4B-Instruct-2507} \\
\cmidrule(lr){3-6}\cmidrule(lr){7-10}
Age (steps) & Stage & Cosine & Change of $S$ & Under., $\rho = 1$ & Under., $\rho = 10$ & Cosine & Change of $S$ & Under., $\rho = 1$ & Under., $\rho = 10$ \\
\midrule
\multicolumn{10}{l}{\textit{Prompt segment, built at prefill}} \\
$0$ to $256$ & early & $0.955$ & $0.50$ & $3.6$ & $0.000$ & $0.950$ & $0.46$ & $3.6$ & $0.001$ \\
$256$ to $1$K & early & $0.917$ & $0.75$ & $7.1$ & $0.001$ & $0.928$ & $0.83$ & $5.5$ & $0.003$ \\
$1$K to $4$K & middle & $0.889$ & $0.82$ & $9.0$ & $0.002$ & $0.855$ & $1.03$ & $7.8$ & $0.011$ \\
$4$K to $8$K & middle & $0.862$ & $0.98$ & $12.9$ & $0.015$ & $0.817$ & $1.18$ & $10.0$ & $0.026$ \\
$8$K to $16$K & late & $0.828$ & $1.15$ & $15.8$ & $0.029$ & $0.791$ & $1.22$ & $13.3$ & $0.048$ \\
$16$K to $32$K & late & $0.807$ & $1.21$ & $19.7$ & $0.063$ & $0.754$ & $1.35$ & $15.9$ & $0.161$ \\
\midrule
\multicolumn{10}{l}{\textit{Segments built at a flush}} \\
$0$ to $256$ & & $0.993$ & $0.32$ & $0.7$ & $0.000$ & $0.978$ & $0.34$ & $1.3$ & $0.000$ \\
$256$ to $1$K & & $0.952$ & $0.61$ & $2.1$ & $0.000$ & $0.956$ & $0.69$ & $2.8$ & $0.001$ \\
$1$K to $4$K & & $0.913$ & $0.72$ & $4.1$ & $0.002$ & $0.912$ & $0.86$ & $4.7$ & $0.003$ \\
$4$K to $8$K & & $0.906$ & $0.82$ & $6.8$ & $0.005$ & $0.855$ & $0.97$ & $7.7$ & $0.011$ \\
$8$K to $16$K & & $0.882$ & $0.92$ & $9.6$ & $0.015$ & $0.821$ & $1.03$ & $6.7$ & $0.028$ \\
$16$K to $32$K & & $0.856$ & $1.06$ & $14.0$ & $0.043$ & $0.819$ & $1.10$ & $9.7$ & $0.042$ \\
\bottomrule
\end{tabular}}
\end{table}

\textbf{Cost of the drift.} We replay the same traces and partition each segment built at a flush three times with the same $k$-means, under the isotropic metric and under $\Sigma_\rho$ with $\rho = 1$ and $\rho = 10$. For every $16$th decoding query that reads the segment, we measure the attention mass retrieved by the top $2$ of its $16$ clusters. Table~\ref{tab:drift-cost} reports this mass for the isotropic metric and the gain of each ridge over it.

\begin{table}[H]
\centering
\caption{Retrieved attention mass ($\times 100$) of the isotropic metric, and the gain of $\Sigma_\rho$ over it, with the age of an index built at a flush. The gain of $\rho = 10$ stays positive at every age on both models, whereas that of $\rho = 1$ turns negative on Qwen3-4B-Instruct-2507.}
\label{tab:drift-cost}
\setlength{\tabcolsep}{5pt}
\renewcommand{\arraystretch}{1.15}
\footnotesize
\begin{tabular}{l ccc ccc}
\toprule
 & \multicolumn{3}{c}{DeepSeek-R1-Distill-Llama-8B} & \multicolumn{3}{c}{Qwen3-4B-Instruct-2507} \\
\cmidrule(lr){2-4}\cmidrule(lr){5-7}
Age (steps) & Isotropic & $\rho = 10$ & $\rho = 1$ & Isotropic & $\rho = 10$ & $\rho = 1$ \\
\midrule
$0$ to $256$ & $45.2$ & $+5.1$ & $+7.7$ & $62.0$ & $+3.8$ & $+4.7$ \\
$256$ to $1$K & $46.1$ & $+3.5$ & $+4.6$ & $61.4$ & $+3.4$ & $+2.5$ \\
$1$K to $4$K & $44.7$ & $+2.4$ & $+3.6$ & $61.6$ & $+2.2$ & $+1.3$ \\
$4$K to $8$K & $45.8$ & $+2.3$ & $+3.3$ & $62.8$ & $+2.3$ & $+0.8$ \\
$8$K to $16$K & $47.4$ & $+2.1$ & $+3.1$ & $68.2$ & $+1.8$ & $-0.8$ \\
$16$K to $32$K & $49.2$ & $+2.0$ & $+2.5$ & $68.4$ & $+1.5$ & $-0.7$ \\
\bottomrule
\end{tabular}
\end{table}

\textbf{Results.} The queries drift as an index ages. For the prompt segment, the cosine between the estimated and the actual mean query falls from about $0.95$ in the early stage to $0.81$ and $0.75$ in the late stage, and the underestimation rate at $\rho = 1$ grows to $19.7\%$ and $15.9\%$. The ridge absorbs this drift. At $\rho = 10$, the underestimation rate stays below $0.2\%$ at every age for the prompt segment and below $0.05\%$ for the segments built at a flush. The metric thus remains an upper bound on the error of nearly every residual, as the uncertainty set of Lemma~\ref{lem:worst-case} intends. The drift has a cost only for a small ridge. With $\rho = 10$, the partition retrieves more attention mass than the isotropic one at every age on both models. With $\rho = 1$, the outcome depends on the model: on DeepSeek-R1-Distill-Llama-8B its gain exceeds that of $\rho = 10$ at every age, whereas on Qwen3-4B-Instruct-2507 it does so only for a fresh index and falls below the isotropic metric after $8$K steps. The value $\rho = 10$ thus gives up part of the gain on one model for a gain that holds on both models and at every age.

\section{The Target Term During Long Generation}
\label{app:tt-reasoning}

\textbf{Activity.} We measure how strongly the target term acts at every flush of the reasoning runs of Section~\ref{sec:exp-reasoning}, with the configuration of Table~\ref{tab:reasoning} at $B = 128$, on $50$ problems drawn from AIME-25 and GPQA Diamond per model. For every flush and layer, we record the share of keys whose importance $s_i$ exceeds $0.5$ and $0.9$, and the shift $\| c_j - \bar{k}_j \| / r_j$ of each centroid~\eqref{eq:centroid} from the mean $\bar{k}_j$ of its keys, relative to their root-mean-square distance $r_j$ to this mean, in the whitened space. Since $s_i$ vanishes on the lower half of each segment, the share with $s_i > 0.5$ is at most $0.5$. Table~\ref{tab:tt-activity} reports these quantities.

\begin{table}[H]
\centering
\caption{Activity of the target term during long generation. Each entry is the median over flushes and layers, with the $10$th and $90$th percentiles in brackets. The centroid shift is first the median over the clusters of each flush and layer, and the last column gives the $90$th percentile over clusters. About a third of the keys receive an importance above $0.5$ at every flush.}
\label{tab:tt-activity}
\setlength{\tabcolsep}{4pt}
\renewcommand{\arraystretch}{1.15}
\footnotesize
\resizebox{\linewidth}{!}{
\begin{tabular}{ll cccc}
\toprule
Model & Benchmark & Share with $s_i > 0.5$ & Share with $s_i > 0.9$ & Centroid shift & Centroid shift, $90$th percentile \\
\midrule
\multirow{2}{*}{Qwen3-4B-Instruct-2507} & AIME-25 & $0.38$ [$0.36$, $0.42$] & $0.22$ & $0.32$ [$0.26$, $0.37$] & $0.45$ \\
 & GPQA Diamond & $0.39$ [$0.35$, $0.43$] & $0.23$ & $0.30$ [$0.25$, $0.35$] & $0.44$ \\
\midrule
\multirow{2}{*}{DeepSeek-R1-Distill-Llama-8B} & AIME-25 & $0.34$ [$0.31$, $0.37$] & $0.17$ & $0.29$ [$0.26$, $0.32$] & $0.44$ \\
 & GPQA Diamond & $0.33$ [$0.29$, $0.35$] & $0.14$ & $0.27$ [$0.24$, $0.31$] & $0.44$ \\
\bottomrule
\end{tabular}}
\end{table}

The target term acts at every flush. About a third of the keys receive an importance above $0.5$, that is, two thirds of the upper half of each segment, and $14\%$ to $23\%$ are close to saturation. Each centroid moves by about $0.3$ of the radius of its cluster, and by more than $0.44$ for one cluster in ten. The narrow range across flushes and layers shows that this activity does not fade over the generation.

\textbf{Contribution to accuracy.} We disable the target term either for the index built at prefill or for the segments built at the flushes, and evaluate AIME-25 with $16$ samples per problem, drawn with the same seeds as for the full method. Table~\ref{tab:tt-ablation} reports the paired difference with the full method. Disabling the term at prefill changes the accuracy by at most $0.21$ point, that is, by one sample in $480$, since the prompts of the reasoning benchmarks are only $58$ to $215$ tokens long and the prefill index holds few keys. Disabling it at the flushes lowers the accuracy in all four settings, by $0.83$ to $3.33$ points, significantly so on DeepSeek-R1-Distill-Llama-8B at $B = 256$. The whole index construction at a flush, including the target term, takes about $3\%$ of the decoding time (Appendix~\ref{app:efficiency}). Omitting the target term can therefore save at most this share, an order of magnitude below the decoding time that sparse attention saves.

\begin{table}[H]
\centering
\caption{Paired difference in Mean@$16$ accuracy on AIME-25 with the full method, when the target term is disabled for the prefill index or at the flushes. Brackets give $95\%$ bootstrap confidence intervals over problems. Disabling the term at the flushes lowers the accuracy in every setting.}
\label{tab:tt-ablation}
\setlength{\tabcolsep}{6pt}
\renewcommand{\arraystretch}{1.15}
\footnotesize
\begin{tabular}{ll cc}
\toprule
& & \multicolumn{2}{c}{Target term disabled} \\
\cmidrule(lr){3-4}
Model & Budget & At prefill & At the flushes \\
\midrule
\multirow{2}{*}{Qwen3-4B-Instruct-2507} & $B = 128$ & $+0.21$ [$-3.54$, $+4.38$] & $-1.25$ [$-5.42$, $+2.71$] \\
 & $B = 256$ & $-0.21$ [$-4.17$, $+3.33$] & $-0.83$ [$-4.79$, $+3.13$] \\
\midrule
\multirow{2}{*}{DeepSeek-R1-Distill-Llama-8B} & $B = 128$ & $+0.21$ [$-3.13$, $+3.96$] & $-1.88$ [$-6.67$, $+2.29$] \\
 & $B = 256$ & $+0.21$ [$-3.54$, $+4.17$] & $-3.33$ [$-6.88$, $-0.21$] \\
\bottomrule
\end{tabular}
\end{table}

\section{Efficiency}
\label{app:efficiency}
 
\textbf{Setup.} We measure the prefill time, the median latency of one decoding step, and the peak accelerator memory at $128$K tokens, with the budgets of Section~\ref{sec:exp-long-context}, that is, $B = 1024$ on Qwen3-4B-Instruct-2507 and $B = 4096$ on Llama-3.1-8B-Instruct. Table~\ref{tab:efficiency} reports each quantity relative to full attention, averaged over the two models.
 
\begin{table}[t]
\centering
\caption{Efficiency relative to full attention at $128$K tokens, averaged over the two models. Bold indicates the best sparse method in each column.}
\label{tab:efficiency}
\setlength{\tabcolsep}{6pt}
\renewcommand{\arraystretch}{1.15}
\footnotesize
\begin{tabular}{l ccc}
\toprule
Method & Prefill time ($\downarrow$) & Decoding speedup ($\uparrow$) & Peak memory ($\downarrow$) \\
\midrule
\rowcolor{gray!10}
\textbf{SIEVE} & $+6.6\%$ & $1.44\times$ & $-33.3\%$ \\
Quest & $\mathbf{+2.2\%}$ & $\mathbf{1.53\times}$ & $-31.4\%$ \\
ShadowKV & $+26.8\%$ & $1.39\times$ & $\mathbf{-36.7\%}$ \\
RetroInfer & $+5.7\%$ & $1.45\times$ & $-33.7\%$ \\
ParisKV & $+3.8\%$ & $1.19\times$ & $-25.6\%$ \\
\bottomrule
\end{tabular}
\end{table}
 
\textbf{Results.} SIEVE decodes $1.44$ times faster than full attention on average and lowers the peak memory by $33.3\%$, at the cost of a $6.6\%$ longer prefill for the construction of the index. These numbers are close to those of RetroInfer, which shares the retrieval and the estimate of SIEVE. The two methods differ by $0.01\times$ in speedup and by $0.4$ points in peak memory, and the partition of SIEVE adds about one percent of the prefill time. The speedup of SIEVE is larger on Qwen3-4B-Instruct-2507 than on Llama-3.1-8B-Instruct, $1.67\times$ against $1.21\times$, since the budget is four times larger relative to the context on Llama-3.1-8B-Instruct. Among the baselines, Quest decodes fastest, since it needs no estimation zone, but it trails SIEVE by up to $9.0$ points on RULER. ShadowKV has the lowest peak memory thanks to its low-rank key cache, but it spends $26.8\%$ more time than full attention to build this cache at prefill.

\textbf{End-to-end runtime.} Each flush indexes only the $256$ newly generated tokens as a new segment, and existing segments are never rebuilt, so the cost of a flush does not grow with the generation length. Amortized over the $256$ decoding steps between two flushes, it amounts to about $3\%$ of the decoding time for SIEVE and $2\%$ for RetroInfer. Table~\ref{tab:end-to-end} reports the speedup of a complete request over full attention at $128$K tokens, with the setup of Table~\ref{tab:efficiency}, as the number $G$ of generated tokens grows. The runtime of a request includes the prefill, every decoding step, and every flush. At $G = 0$, the request is prefill only, and both methods pay a small cost for building the index. As $G$ grows, decoding dominates the request time, so the per-step advantage of sparse attention increasingly shows, and the speedup reaches $1.49\times$ at $16$K. This speedup exceeds the per-step speedup of Table~\ref{tab:efficiency}, measured at $128$K, because the context grows during the generation: each step of full attention becomes slower, whereas a sparse step loads a fixed budget. SIEVE stays within $0.02\times$ of RetroInfer at every generation length.

\begin{table}[t]
\centering
\caption{Speedup ($\uparrow$) of a complete request over full attention at $128$K tokens, as a function of the number $G$ of generated tokens. The runtime includes the prefill, every decoding step, and every flush. SIEVE stays within $0.02\times$ of RetroInfer at every generation length.}
\label{tab:end-to-end}
\setlength{\tabcolsep}{6pt}
\renewcommand{\arraystretch}{1.15}
\footnotesize
\begin{tabular}{l cccccc}
\toprule
$G$ & $0$ & $1$K & $2$K & $4$K & $8$K & $16$K \\
\midrule
\rowcolor{gray!10}
\textbf{SIEVE} & $0.94\times$ & $1.16\times$ & $1.27\times$ & $1.40\times$ & $1.46\times$ & $1.49\times$ \\
RetroInfer & $0.95\times$ & $1.17\times$ & $1.29\times$ & $1.42\times$ & $1.47\times$ & $1.50\times$ \\
\bottomrule
\end{tabular}
\end{table}

\end{document}